\documentclass{article}

\usepackage{iclr2027_conference,times}

\usepackage{amsmath,amsfonts,bm}

\def\eqref#1{equation~\ref{#1}}

\def\1{\bm{1}}

\DeclareMathAlphabet{\mathsfit}{\encodingdefault}{\sfdefault}{m}{sl}
\SetMathAlphabet{\mathsfit}{bold}{\encodingdefault}{\sfdefault}{bx}{n}

\usepackage[hyperfootnotes=false]{hyperref}
\usepackage{url}
\usepackage{booktabs}
\usepackage{graphicx}
\usepackage{amsmath}
\usepackage{amssymb}
\usepackage{xspace}
\usepackage{multirow}
\usepackage{xcolor}
\usepackage{makecell}
\usepackage{placeins}
\usepackage{wrapfig}
\usepackage{titletoc}

\newcommand{\amhslab}{\textsc{AMHSTrafficLab}\xspace}

\hypersetup{
  hidelinks,
  pdftitle={AMHSTrafficLab: An Industrial Benchmark for Routing and Regional Traffic Control in Large-Scale Resource-Competitive Transport Networks},
  pdfauthor={Wenyu He, Qiusheng Zhao, Tiancheng Cai, Cheng Gu, Jiyuan Li, Anbang Liu, Shaochong Lin, Zuo-Jun Max Shen}
}

\title{AMHSTrafficLab: An Industrial Benchmark\\for Routing and Regional Traffic Control\\in Large-Scale Resource-Competitive\\Transport Networks}

\author{\textbf{Wenyu He, Qiusheng Zhao, Tiancheng Cai, Cheng Gu, Jiyuan Li,} \\
\textbf{Anbang Liu, Shaochong Lin, Zuo-Jun Max Shen}\\
The University of Hong Kong}

\iclrfinalcopy

\begin{document}

\maketitle
\pagestyle{fancy}
\thispagestyle{fancy}
\fancyhead{}
\renewcommand{\headrulewidth}{0.4pt}

\begingroup
\renewcommand{\thefootnote}{}
\footnotetext{%
  \begin{tabular}[t]{@{}l@{\quad}l@{}}
    \textbf{Project page:} &
    \href{https://amhstrafficlab.github.io/}
    {\texttt{amhstrafficlab.github.io}} \\
    \textbf{GitHub:} &
    \href{https://github.com/AMHSTrafficLab/AMHSTrafficLab}
    {\texttt{github.com/AMHSTrafficLab/AMHSTrafficLab}}
  \end{tabular}%
}
\endgroup

\begin{abstract}
In industrial transport networks, such as automated material handling systems (AMHS) in modern semiconductor manufacturing, large vehicle fleets must serve uneven, continuously arriving demand while sharing limited track space. In this joint-action Markov decision process (MDP), routing decisions interact with vehicle-following rules, right-of-way mechanisms, and regional admission control. These interactions affect the risk of congestion, deadlock, and throughput collapse. However, comparisons across industrial routing studies are difficult to reproduce when simulator implementations and accompanying control policies are incompletely documented. We introduce AMHSTrafficLab, an industrial benchmark for reproducibly evaluating routing and regional traffic control in large-scale AMHS. It provides industrially grounded vehicle dynamics, track layouts, workloads, and standardized interfaces for classical, heuristic, and learning-based policies. We evaluate 13 routing methods across 7 fleet-workload scenarios and 3 regional control settings. Without regional control, all 13 methods experience frequent deadlocks, while our regional-admission control baseline reduces the number of runs with throughput collapse from 265 of 910 to 9 of 910 and substantially suppresses local deadlocks. Under regional control, learning-based routing methods do not consistently outperform simple routing heuristics that use traversal history and share edge costs across the fleet. These findings highlight the importance and the benchmark's value for joint-evaluating routing and traffic control, as well as motivate machine learning methods in large-scale traffic MDPs to consider, exploit or improve traffic memory and scalable, structured value representations.
\end{abstract}

\section{Introduction}
\label{sec:introduction}

\begin{wrapfigure}{r}{0.46\linewidth}
    \centering
    \includegraphics[width=\linewidth]{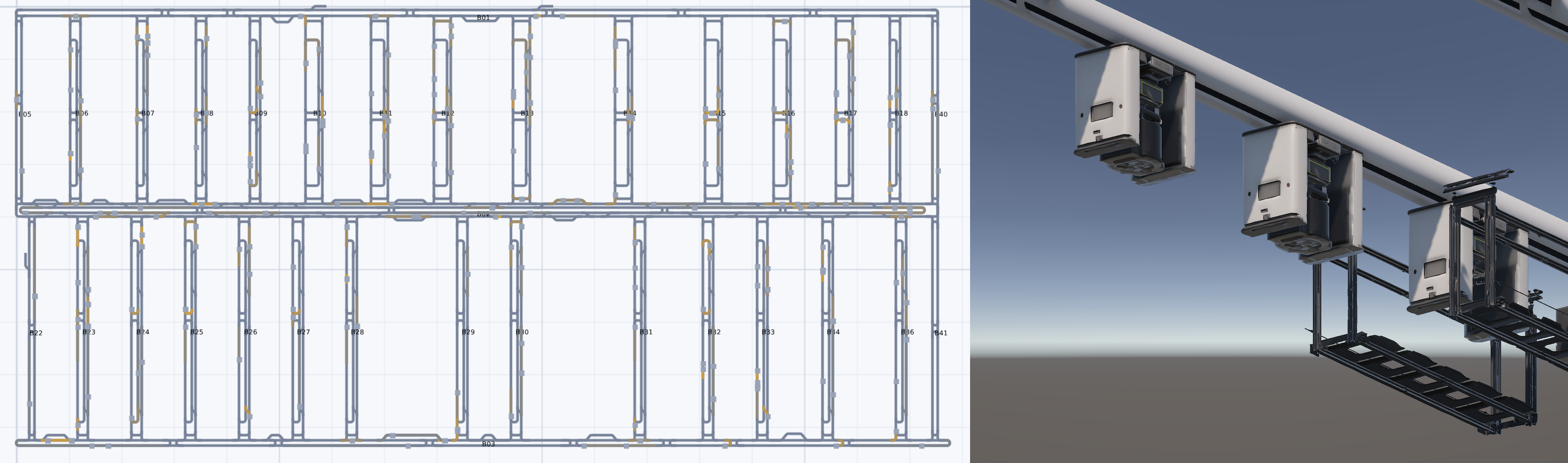}
    \caption{AMHS track network and OHTs.}
    \label{fig:oht}
\end{wrapfigure}
Automated material-handling systems (AMHS) are essential to the modern semiconductor manufacturing industry. Figure~\ref{fig:oht} shows an example AMHS track network and overhead hoist transport (OHT) vehicles. In such a system, hundreds of OHTs must execute dynamically, unevenly arriving pickup-and-delivery tasks on large directed track networks. Vehicles compete for track space, merge permissions, and service resources. Waiting vehicles can obstruct upstream traffic, which allows local congestion to propagate across the network or even form circular deadlock waits.

Two key components integrated in the system are decisive in reducing these congestions or failures: \emph{routing policies}, which shapes the spatial distribution of traffic; and \emph{traffic control}, which determines how vehicles process through contested resources, including merge nodes and regional control zones. Therefore, the performance of routing and control algorithms should be evaluated together under a common and controlled operating environment. 

These interacting decisions make AMHS traffic management a complex joint-action Markov decision process (MDP), with routers and controllers as agents. Even with control logic fixed, the need of performing executable routing under the large-scale, time-varying AMHS traffic poses a challenging question: what information should a well-performing router observe or remember, and how should it structure its cost, value or policy?

Reproducibly evaluating policies for similar traffic decision processes also remains a research gap. AMHS studies often rely on case-specific or incompletely documented simulators, layouts, workloads, accompanying control mechanisms, or customizable interface. On the other hand, other existing transportation benchmarks have enabled substantial progress, but they often omit one or more characteristics essential to the industrial AMHS traffic system, including large directed networks, persistent and uneven transport demand, shared-resource competition, industrially grounded workloads, and explicit collision-avoidance and deadlock-control mechanisms.

\paragraph{Contributions.}
Our main contributions are:
\begin{itemize}
    \item \textbf{A reproducible benchmark exposing a complex industrial traffic problem as a publicly learnable and fairly evaluable MDP.}
    We introduce \amhslab, which combines industrially grounded AMHS
    dynamics, large directed layouts, uneven workloads, and standardized
    interfaces for classical, heuristic, and learning-based routing and
    regional-control policies. 

    \item \textbf{A control-aware evaluation framework and a control baseline.}
    We show that without a regional-control policy, the system deadlocks frequently across all 13 tested classical, heuristic, and learning-based routing methods. This formalizes routing evaluation as conditional on the accompanying traffic-control setting. We provide a regional admission baseline that substantially reduces system collapses and suppresses small-scale local deadlocks.

    \item \textbf{A scenario-wide comparison of routing performance highlighting importance of traffic memory and scalable graph value representations.}
    Under the regional admission baseline with regional empty-vehicle rebalancing on or off, we compare 13 routing methods across 7 scenarios. In terms of transport efficiency, congestion, and system collapses, learning methods do not consistently outperform heuristics which make use of explicit traffic memory and scalable, shared graph values (costs), especially the online travel-time estimator (EDR) with the best average performance. These results motivate learning methods to acquire, exploit, or improve the two aspects above.
\end{itemize}

\section{Related Work}
\label{sec:related_work}

In this section, we survey existing work in two sectors. We first compare related benchmarks and simulators in Table~\ref{tab:benchmark_comparison}, then review relevant routing and traffic-control methods. 

\subsection{Benchmarks and Simulators}
\label{sec:related_benchmarks}

\paragraph{Traffic and railway benchmarks.}
Flow benchmarks mixed-autonomy vehicle and signal control
\citep{vinitsky2018benchmarks,wu2022flow}.
CityFlow simulates large-scale microscopic traffic simulation
\citep{zhang2019cityflow}, while RESCO standardizes signal-control evaluation
\citep{ault2021resco}.
IntersectionZoo benchmarks cooperative driving at signals with data-informed traffic demand, continuous vehicle
dynamics, and generalization protocols \citep{jayawardana2025intersectionzoo}.
Flatland studies large-scale railway coordination with track transitions, occupancy constraints, and deadlocks \citep{mohanty2020flatland, laurent2021}.

\paragraph{Warehouse benchmarks.}
Lifelong multi-agent pickup and delivery studies recurring tasks for a
persistent robot fleet, including robot kinematics \citep{ma2017,ma2019}.
RWARE and Jumanji's RobotWarehouse provide repeated shelf-delivery tasks
on discrete grid \citep{papoudakis2021,bonnet2024jumanji}.

\paragraph{Benchmarks on safety and sustained operation.}
Safety Gym and Safety-Gymnasium combine physical simulation with explicit
constraint costs \citep{ray2019safetygym,ji2023safetygymnasium}.
Safe-control-gym compares classical and learned controllers
under constraints and disturbances
\citep{yuan2022safecontrolgym}.
These environments motivate safety evaluation. In industrial transport however, safety means more than avoiding collision: persistent mutual blocking and task throughput collapse must also be considered.
\paragraph{AMHS Simulators.}
SMAT2022 targets production control by supplying industrially calibrated semiconductor production and
large-scale vehicle-simulation data \citep{lee2022smat2022}; \citet{sung2025oht}
study OHT operation, dispatching, and routing in a small-scale discrete-event
setting. However, a public, large-scale AMHS benchmark with customizable routing and
regional control remains unavailable in these studies.

\begin{table}[t]
    \caption{Representative benchmarks. $\checkmark$: documented support;
    $\circ$: partial support or limited evidence; $\times$: absent.}
    \label{tab:benchmark_comparison}
    \centering
    \footnotesize
    \setlength{\tabcolsep}{1.5pt}
    \renewcommand{\arraystretch}{1.02}
    \begin{tabular*}{\linewidth}{@{\extracolsep{\fill}}lcccccccc@{}}
        \toprule
        Benchmark & \makecell{Customizable\\move} & \makecell{Large\\scale} & \makecell{Directed\\network} &
        \makecell{Lifelong\\closed\\fleet} & \makecell{Realistic\\demand} &
        \makecell{Realistic\\motion} & \makecell{Collision\\safety} &
        \makecell{Deadlock\\and\\liveness} \\
        \midrule
        Flow benchmarks (2018) & $\checkmark$ & $\checkmark$ & $\checkmark$ & $\times$ & $\circ$ & $\checkmark$ & $\checkmark$ & $\checkmark$ \\
        CityFlow & $\checkmark$ & $\checkmark$ & $\checkmark$ & $\times$ & $\circ$ & $\checkmark$ & $\checkmark$ & $\checkmark$ \\
        RESCO & $\checkmark$ & $\checkmark$ & $\checkmark$ & $\times$ & $\checkmark$ & $\checkmark$ & $\checkmark$ & $\checkmark$ \\
        IntersectionZoo & $\checkmark$ & $\times$ & $\checkmark$ & $\times$ & $\checkmark$ & $\checkmark$ & $\checkmark$ & $\checkmark$ \\
        Flatland & $\checkmark$ & $\checkmark$ & $\checkmark$ & $\times$ & $\circ$ & $\times$ & $\checkmark$ & $\checkmark$ \\
        \makecell[l]{RWARE /\\RobotWarehouse} & $\checkmark$ & $\times$ & $\times$ & $\checkmark$ & $\circ$ & $\times$ & $\checkmark$ & $\times$ \\
        \makecell[l]{Safety Gym /\\Safety-Gymnasium} & $\checkmark$ & $\times$ & $\times$ & $\circ$ & $\times$ & $\checkmark$ & $\checkmark$ & $\times$ \\
        Safe-control-gym & $\checkmark$ & $\times$ & $\times$ & $\times$ & $\times$ & $\checkmark$ & $\checkmark$ & $\times$ \\
        SMAT2022 & $\times$ & $\checkmark$ & $\checkmark$ & $\checkmark$ & $\checkmark$ & $\checkmark$ & $\checkmark$ & $\circ$ \\
        Sung et al. (2025) & $\checkmark$ & $\times$ & $\circ$ & $\checkmark$ & $\checkmark$ & $\times$ & $\checkmark$ & $\checkmark$ \\
        \midrule
        \amhslab & $\checkmark$ & $\checkmark$ & $\checkmark$ & $\checkmark$ & $\checkmark$ & $\checkmark$ & $\checkmark$ & $\checkmark$ \\
        \bottomrule
    \end{tabular*}
    \par\vspace{2pt}
    \begin{minipage}{\linewidth}
    \footnotesize
    \textit{Criteria.} Customizable move: user-defined movement, action selection,
    or routing; large scale: at least 100 vehicles or robots in one network
    (not batches);
    directed network: direction-dependent movement or service graph; lifelong
    closed fleet: successive tasks, including completion-triggered requests,
    for the same fleet; realistic demand: empirically calibrated or informed
    by operational temporal or spatial patterns; realistic motion:
    continuous-position kinematics or physics; collision safety:
    contact, occupancy-conflict, or avoidance checks; deadlock and liveness:
    detection, prevention, or resolution of persistent blocking.
    \end{minipage}
\end{table}

\subsection{Routing and Control in Related Transport Settings}

\paragraph{General routing policies.}
Classical shortest-distance routing uses Dijkstra’s algorithm \citep{dijkstra1959note}. Direct variants include selecting among $k>1$ shortest paths, or assigning higher heuristic costs to busy tracks. Q-routing learns packet-delivery times
from local feedback \citep{boyan1993}.
DQN approximates action values
with neural networks \citep{mnih2015}.
MAPPO trains decentralized cooperative policies using centralized value
estimation \citep{yu2022mappo}.

\paragraph{Local intersection and regional gating control.}
In road networks, max-pressure selects
signal stages from upstream and downstream queues
\citep{varaiya2013}. Accumulation-based gating regulates regional inflow \citep{keyvanekbatani2012}, while perimeter and
boundary control extends to heterogeneous multi-region networks
\citep{aboudolas2013}.

\paragraph{Routing and traffic control specific to the AMHS area.}
AMHS routing studies update costs from observed traversal times \citet{bartlett2014}, congestion monitoring \citet{lee2018cbr}, Q($\lambda$) feedback \citet{hwang2020}, traffic-aware state \citet{kang2022qecv}, or learning based cost adjustment \citep{kang2019}. Traffic-control work addresses deadlock detection and resolution \citep{im2010}; \citet{park2025} combine routing-cost updates with merge sequencing for
urgent lots. In \amhslab, we make both routing and regional control available
for comparison within the same fixed simulator.

\section{AMHSTrafficLab}

\label{sec:platform}

\begin{figure}[htbp]
    \centering
    \includegraphics[width=\linewidth]{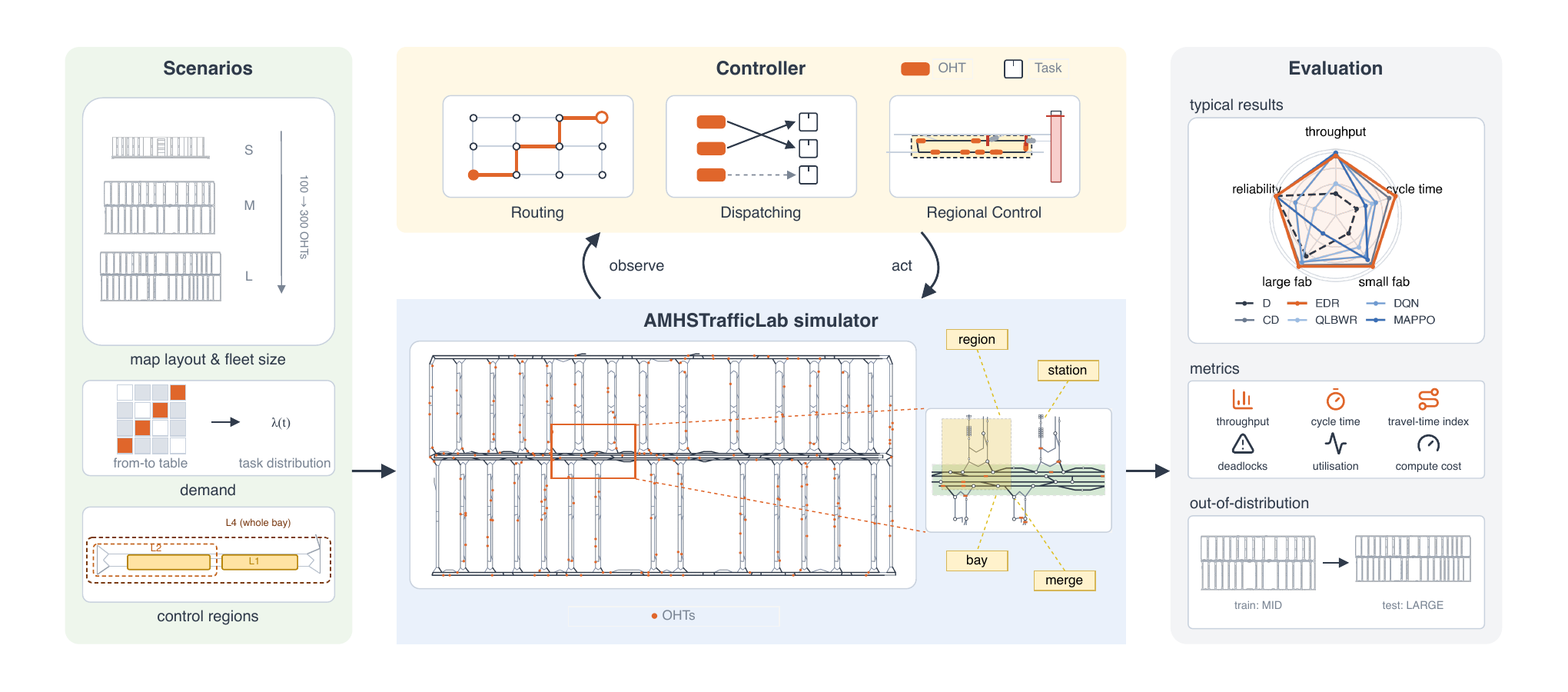}
    \caption{Architecture of \amhslab.}
    \label{fig:platform_architecture}
\end{figure}

AMHSTrafficLab provides a unified environment for developing and
evaluating routing and regional traffic control in industrial AMHS.
Figure~\ref{fig:platform_architecture} summarizes our architecture.

\subsection{Simulation Environment}
\label{sec:simulation_environment}

Our simulator models a directed network of tracks, intersections, and
service stations, where a fixed OHT fleet serves continuously arriving
pickup-and-delivery tasks for FOUPs (wafer carriers). Each scenario
specifies the network layout, fleet size, transport demand, and
control regions.

In a full lifecycle of a transport demand, a dispatcher assigns each task to an available vehicle, and the routing policy plans its trips to the target stations. During the trip, regional control policies are used to avoid severe local deadlocks. The simulator executes these processes concurrently across the fleet, updates vehicle states and resource occupancy, and records task
completion and operational metrics.

In a lifelong simulation, these mechanisms operate concurrently across multiple vehicles and tasks. The entire system can be represented by a joint-action MDP $$\mathcal{M}=(\mathcal{S},\mathcal{A},P,R,\mu_0),$$ with $\mathcal{S}$ the full system-state space, $\mathcal{A}(s)$ the feasible joint actions at state $s$, $P$ the transition law, $R$ a chosen system reward, and $\mu_0$ the initial-state distribution.
\begin{itemize}
    \item \textbf{State $\mathcal{S}$.} The state $s_n$ at simulation tick $n$ records vehicle motion and task status, remaining routes, resource queues and grants, controller modes, and event clocks. A complete list of observable states supported by the platform is provided in Appendix \ref{app:state_and_action}.
    \item \textbf{Agents and actions $\mathcal{A}$.} This covers all decision units in the system introduced above. As will be discussed in later sections, our platform mainly focuses on routing actions and regional controller actions; the other components of the system use fixed decision logics for each simulation, and thus can be regarded as part of the transition law $P$ of the platform.
    \item \textbf{Transition law $P$.} Given the current state $s_n$ and all current actions, the simulator evolves the system to the next state $s_{n+1}$ by the provided task execution settings, vehicle motion laws, and their dynamic interactions.
    \item \textbf{Rewards $R$.} Observable rewards of the system include edge traversal times, task completion times, completed task counts, deadlock reports, and other operational metrics. The routing policies tested in this paper use observed traversal times as learning feedback, with their specific targets defined in Appendix~\ref{app:baselines}.
\end{itemize}

\subsection{Routing and Regional Control Policies}
\label{sec:routing_area_control}

In \amhslab, we evaluate and provide customizing interface for two key control components: routing and regional control.

\begin{figure}[!htbp]
    \centering
    \includegraphics[width=0.85\linewidth]{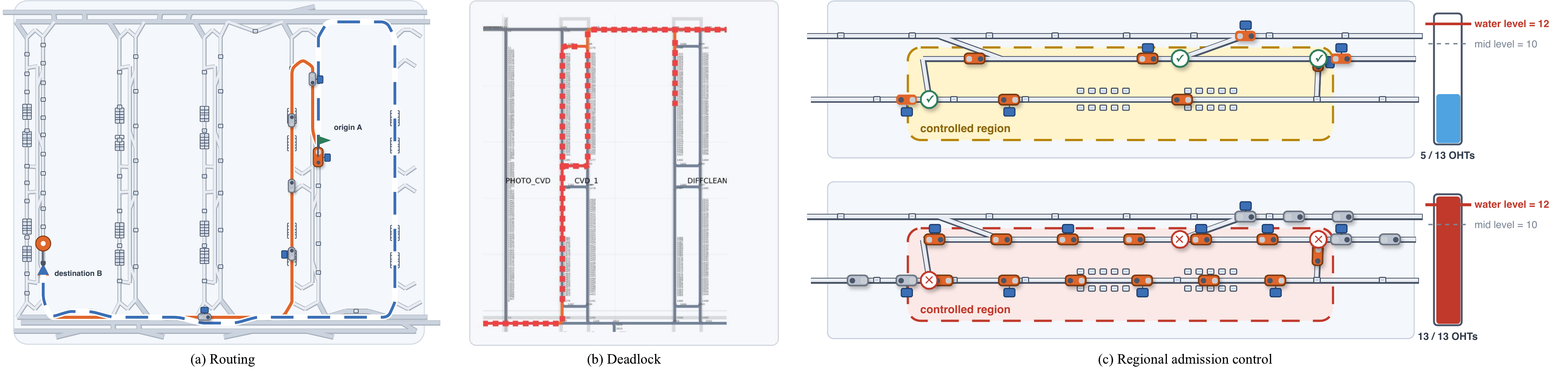}
    \footnotesize
    \caption{(a) Different routing policies select alternative paths. (b) Circular vehicle waiting dependencies. (c) Regional admission control. }
    \label{fig:policies}
\end{figure}

\paragraph{Routing.}
Routing determines how a vehicle travels through the track network to its current destination. Figure~\ref{fig:policies}(a) illustrates how different policies can select different paths for the same origin and destination.

The routing interface allows users to design and integrate their own policies. It provides the planning origin and destination, together with network connectivity, track status, and vehicle states. Users can select the information relevant to their policies and define how it is used to choose a path. A custom policy returns a complete route as an ordered sequence of nodes. The simulator then guides the vehicle along this route.

\paragraph{Regional control.}
When moving, vehicles may enter a circular wait, leaving the involved vehicles unable to advance. Such deadlocks can arise when queues propagate upstream until vehicles block one another around a closed loop, or when inappropriate access orders create circular waiting dependencies. The latter can occur even at relatively low overall traffic loads. Figure~\ref{fig:policies}(b) illustrates deadlocks.

The platform therefore complements routing with regional control to coordinate vehicle entry and reduce the risk of deadlock. It also supports empty-vehicle rebalancing to adjust idle vehicle distribution, helping the system continue serving tasks.

For admission control, the interface provides regional capacity and occupancy, waiting vehicles, and existing entry permissions. A policy uses this information to adjust the admission mode, including whether new entry permissions should be issued. The simulator manages entry queues, permissions, and vehicle entry under the shared access rules. Figure~\ref{fig:policies}(c) illustrates admission decisions at low and high occupancy.

For empty-vehicle rebalancing, the interface provides information on each region's outstanding pickup tasks, idle vehicles, loaded vehicles destined for that region, and target vehicle reserve. Users can define custom policies that output how many empty vehicles each region needs to receive or can supply. The simulator uses these decisions to arrange transfers.

Interface definitions, accessible state fields, input and output formats, and integration procedures are described in Appendix~\ref{app:state_and_action}. Fixing the map, demand pattern, motion logic, task dispatcher and merge controller logic, the action space $\mathcal A$ of the system's MDP formulation now includes the routing decision for each vehicle, and the admission or rebalancing decision for each regional controller.

\subsection{Complexity of the AMHS MDP}
\label{sec:mdp_complexity}

The MDP addressed by this large-scale, resource-competitive traffic benchmark is especially complex due to intertwined effects of agents' actions. Even with a fixed regional policy, two route options for each of $m$ vehicles give $2^m$ candidate route assignments. The travel time of a vehicle on its route depends on the routes other vehicles take and the entry permissions they receive. For example, vehicles waiting to enter a region can form a queue that extends back through a merge, possibly blocking other vehicles whose routes never enter that region.

As the travel time of a vehicle depends on traffic across the fleet, a router agent must decide what information about the rest of the network to use for each decision. We represent each router as a sequential decision maker with memory,
\begin{equation*}
    h_{k+1}=F_\eta(h_k,x_{k+1}),\qquad
    a_k=\pi_\theta(o_k,h_k).
\end{equation*}
Here $k$ indexes router events. The update rule $F_\eta$ incorporates a new observation or traversal feedback $x_{k+1}$ into the retained information $h_k$. When event $k$ is a route request, $\pi_\theta$ selects the action $a_k$ using $h_k$ and an observation $o_k$ selected from the current system state. Each rule may be specified directly or learned from data.

For example, $o_k$ may summarize current traffic through track occupancies and queue lengths, while $h_k$ may pool past observations from multiple vehicles into graph-structured costs or values shared across destinations. A model that adapts during operation can also retain its current parameters in $h_k$ and update them from new traffic feedback. 

A central learning question for this benchmark is how these choices of state abstraction, traffic memory, and value representation affect fleet performance under a given regional-control policy.

\section{Evaluation Settings and Protocol}
\label{sec:benchmark_design}

Using the simulation environment described above, we construct evaluation scenarios with different track layouts, fleet sizes, and transport demands.

\subsection{Scenarios Setting}
\label{sec:scenario_design}

The benchmark comprises seven scenarios based on three track layouts simplified from real AMHS maps, covering fleet sizes from 100 to 300 OHTs and transport demand from 2,400 to 7,350 tasks/hour. Each scenario is defined by its track network, fleet size, bay-to-bay transport demand, and regional configuration. Transport demand is specified through a From--To table, where each entry gives the task arrival rate for an origin--destination bay pair. Details of the scenes are provided in Appendix~\ref{app:environment}. The industrial basis of our scenarios are provided in Appendix~\ref{app:industrial_grounding}.

\subsection{Routing and Regional Control Baselines}
\label{sec:baselines}

\paragraph{Routing baselines.}
We compare 13 routing methods through a unified interface. Classical and online adaptive methods include Dijkstra routing (D, \cite{dijkstra1959note}), a $k$-shortest-path method using multiple candidate paths (KD), congestion-weighted routing that prices each track by its current occupancy and downstream queue (CD), and predictive-flow routing that estimates traffic flow from the From--To demand table (PFD). In addition, EDR selects paths using travel-time estimates updated online \citep{bartlett2014}, while CBR performs segment-level routing using moving-average congestion information \citep{lee2018cbr}. These methods are either static methods, or use explicitly represented, shared edge values (costs) $t_{e,k} = F_{e}(o_k, h_k)$ for each graph edge $e$, combined with lowest-cost path search to determine the decided route $a_k$.

Learning-based methods include QLBWR \citep{hwang2020}, QECV \citep{kang2022qecv}, and BRQ, our upstream-residual variant of Q-routing \citep{boyan1993}. These methods live-update destination-conditioned values (costs) in tables. Neural methods include NQ and MLP DQN, using DQN value learning \citep{mnih2015}, GDQN with GraphSAGE-inspired neighborhood features \citep{hamilton2017}, and MAPPO with behavior-cloning initialization \citep{yu2022mappo}. NQ, DQN, and GDQN learn destination-conditioned next-hop values, while MAPPO directly predicts next-hop probabilities. 

We adapt these methods to OHT route selection through the common interface. Each of them compresses the joint state into traffic features, stored estimates, or learned values, and selects routes or next hops at its own decision points. Appendix~\ref{app:memory_values} details these representations. Detailed implementations, learning procedures, and parameter settings are provided in Appendix~\ref{app:baselines}. 

\paragraph{Regional control baselines.}
We adopt a water-level regional admission-control policy motivated by accumulation-based gating \citep{keyvanekbatani2012,aboudolas2013}. The policy operates in three modes---\textit{open}, \textit{quota}, and \textit{hold}---and switches among them according to regional vehicle occupancy and engineered predefined thresholds. We additionally implement a simple empty-vehicle rebalancing baseline that computes supply--demand imbalance for a region uses pending pickup tasks, idle vehicles, destined loaded vehicles and target empty-vehicle reserves, and cooperate inter-regional repositioning. The corresponding decision rules and parameter settings for both control mechanisms are provided in Appendix~\ref{app:baselines}.

We evaluate three regional-control configurations: (i) no admission control or empty-vehicle rebalancing, (ii) water-level admission control only, and (iii) water-level admission control combined with empty-vehicle rebalancing. This experimental design isolates the effects of inflow admission control and empty-vehicle redistribution on AMHS performance.

\subsection{Evaluation Metrics}
\label{sec:metrics}

The evaluation focuses on transport efficiency, congestion, and liveness. Transport efficiency is measured by completed tasks, throughput, pickup, delivery, and total task cycle times, and OHT utilization. For time-based metrics, we report the mean, P50, and P95 to capture both typical and tail performance.

Traffic conditions are characterized by the travel time index (TTI) and two run-level liveness indicators: confirmed persistent circular waits (DE) and throughput collapse (DL), with their classification detailed in Appendix~\ref{app:failure_classification}. Both are retained because local circular waits need not cause system-wide collapse, while throughput can collapse without a confirmed circular wait. Detailed metric definitions and calculation procedures are provided in Appendix~\ref{app:metrics}.

\subsection{Experimental Setup}
\label{sec:experimental_setup}

Each policy configuration is run for $20{,}000$ simulation seconds in every scenario, with ten repetitions using random seeds $0,1,\ldots,9$. For a given scenario and seed, all configurations use the same task stream and initial vehicle states.

\section{Results and Analysis}
\label{sec:results}
We discuss the main experimental findings in this section; complete results are reported in Appendix~\ref{app:complete_results}.

\subsection{Effects of Regional Control}
\label{sec:regional_control_results}

We compare three configurations: no regional control ($C_0$), admission control only ($C_A$), and admission control with empty-vehicle rebalancing ($C_{AR}$). The results exhibit the indispensable role of regional control policies in routing comparison and in sustained system operation.
\begin{table}[h]
    \centering
    \small
    \setlength{\tabcolsep}{3.2pt}
    \caption{Runs that lose service, out of the 70 scenario--seed runs of each routing method.}
    \label{tab:collapse_by_method}
    \begin{tabular}{ccccccc@{\hskip 14pt}ccccccc}
        \toprule
        & \multicolumn{2}{c}{$C_0$} & \multicolumn{2}{c}{$C_A$} & \multicolumn{2}{c}{$C_{AR}$} & & \multicolumn{2}{c}{$C_0$} & \multicolumn{2}{c}{$C_A$} & \multicolumn{2}{c}{$C_{AR}$} \\
        \cmidrule(lr){2-3}\cmidrule(lr){4-5}\cmidrule(lr){6-7}\cmidrule(lr){9-10}\cmidrule(lr){11-12}\cmidrule(lr){13-14}
        Method & DL & DE & DL & DE & DL & DE & Method & DL & DE & DL & DE & DL & DE \\
        \midrule
        D     & 25 & 25 & 1 & 1 & 0 & 0 & QECV  & 17 & 23 & 2 & 0 & 0 & 1 \\
        KD    & 20 & 20 & 0 & 0 & 0 & 0 & BRQ   & 25 & 22 & 0 & 2 & 0 & 2 \\
        CD    & 17 & 16 & 0 & 0 & 0 & 0 & NQ    & 22 & 24 & 0 & 0 & 0 & 0 \\
        PFD   & 22 & 26 & 0 & 0 & 0 & 0 & DQN   & 21 & 24 & 0 & 0 & 0 & 0 \\
        EDR   & 12 & 16 & 0 & 0 & 0 & 0 & GDQN  & 21 & 30 & 0 & 0 & 1 & 3 \\
        CBR   & 21 & 20 & 1 & 1 & 0 & 1 & MAPPO & 24 & 25 & 2 & 1 & 0 & 0 \\
        QLBWR & 18 & 24 & 3 & 1 & 2 & 0 & \textbf{Total} & \textbf{265} & \textbf{295} & \textbf{9} & \textbf{6} & \textbf{3} & \textbf{7} \\
        \bottomrule
    \end{tabular}
\end{table}

\paragraph{Regional admission control.}
Table~\ref{tab:collapse_by_method} shows that, without regional control ($C_0$), all 13 routing methods experience frequent throughput collapse and circular waits (at least 12/70 and 16/70 runs, respectively). Admission control reduces total collapses from 265/910 to 9/910 and circular waits from 295/910 to 6/910, while adding rebalancing yields 3/910 and 7/910, respectively. This confirms that regional control, rather than routing alone, is the decisive factor in sustaining system operation. 

\begin{figure}[h]
    \centering
    \includegraphics[width=0.8\linewidth]{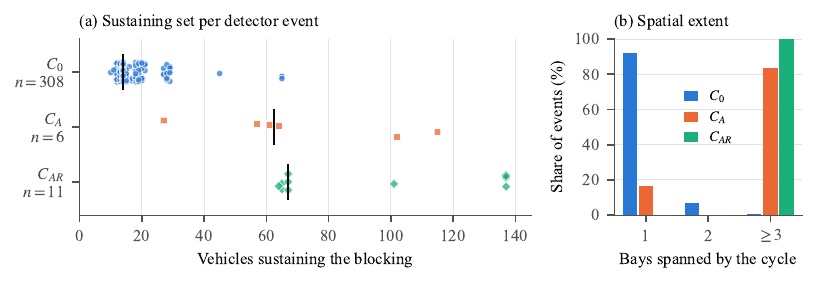}
    \caption{Scale of confirmed circular waits under the three control settings, over all 13 routing methods, seven scenarios, and seeds 0--9. (a) Vehicles sustaining each blocking, counted as in Appendix~\ref{app:deadlock_size}; $n$ is the number of events and vertical bars mark medians. (b) Share of events by the number of bays the waiting set spans.}
    \label{fig:deadlock_scale}
\end{figure}

Admission control also changes deadlock scale. Without it, 92\% of confirmed events are confined to one bay with tens or twenties of vehicles, whereas the rare events under regional control are predominantly network-scale with at least 57 vehicles (the only exception with 27 vehicles in a single bay). Thus, regional admission control nearly eliminates local bay-level deadlocks (Figure~\ref{fig:deadlock_scale}). Appendix~\ref{app:deadlock_size} provides the counting rule and representative snapshots.

Appendix~\ref{app:h_region_sensitivity} reports a sensitivity analysis of regional coverage and water-level thresholds in LARGE~300.

\begin{figure*}[!htbp]
    \centering
    \includegraphics[width=0.8\textwidth]
    {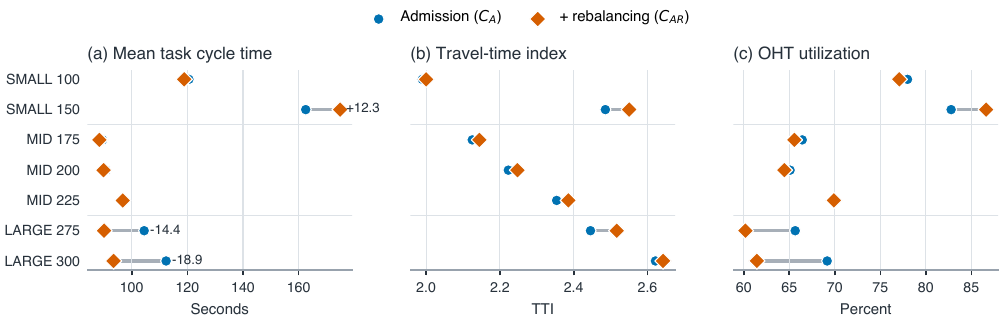}
    \caption{Effects of empty-vehicle rebalancing under Dijkstra routing. Each line connects the conditional mean under admission control ($C_A$) and admission with rebalancing ($C_{AR}$) for the same scenario. Throughput-collapse runs are excluded. Values in panel (a) report $C_{AR}-C_A$ in seconds for the three cases discussed in the text.}
    \label{fig:rebalancing_results}
\end{figure*}

\paragraph{Empty-vehicle rebalancing.}
Under the Dijkstra routing policy, throughput remains essentially unchanged across scenarios, while empty-vehicle rebalancing substantially reduces mean cycle time in the high-load LARGE configurations, by roughly 14--17\% in LARGE 275 and LARGE 300. In both cases, OHT utilization decreases despite a slight increase in TTI, suggesting that the improvement is driven by better vehicle availability rather than faster individual trips (Figure~\ref{fig:rebalancing_results}). In contrast, rebalancing degrades performance in SMALL 150. Overall, its benefit is most pronounced under high-load conditions and is not uniform across scenarios.
Detailed numerical results are provided in Appendix~\ref{app:complete_results}.

\FloatBarrier

\subsection{Routing Performance across Scenarios}
\label{sec:routing_results}

Common indicators for routing performance, including average cycle time, may be fairly compared only after excluding collapsed runs; thus, without regional control policy ($C_0$), frequently collapsed runs make such comparisons incomplete and less representative. Therefore we compare routing efficiency under the admission-control setting $C_A$, which suppresses collapse without adding empty-vehicle repositioning traffic. Table~\ref{tab:routing_by_scenario} reports throughput and mean cycle time over non-collapse runs; superscripts give the number of excluded collapse runs. 

\begin{table}[htbp]
    \centering
    \scriptsize
    \setlength{\tabcolsep}{2.4pt}
    \renewcommand{\arraystretch}{1.08}
    \caption{Routing performance under admission control ($C_A$) over 20,000 simulated seconds and seeds 0--9. Each cell is throughput (tasks/h) / mean cycle time (s), averaged over non-collapse runs. $^{\dagger d}$ denotes $d$ throughput-collapse runs out of the 10 seeds run.}
    \label{tab:routing_by_scenario}
    \resizebox{\linewidth}{!}{%
    \begin{tabular}{cccccccc}
        \toprule
        & \multicolumn{2}{c}{SMALL} & \multicolumn{3}{c}{MID} & \multicolumn{2}{c}{LARGE} \\
        \cmidrule(lr){2-3}\cmidrule(lr){4-6}\cmidrule(lr){7-8}
        Method & 100 & 150 & 175 & 200 & 225 & 275 & 300 \\
        \midrule
        D & 2393/120.5 & 3086/162.5 & 4789/89.5 & 5291/90.7 & 6011/96.5 & 6772/104.5 & 7232/112.4$^{\dagger 1}$ \\
        KD & 2392/135.7 & 3093/151.3 & 4788/94.7 & 5290/95.3 & 6006/106.9 & 6766/107.6 & 6983/161.2 \\
        CD & 2394/118.7 & 3100/120.3 & 4789/90.4 & 5290/91.2 & 6010/95.5 & 6774/94.4 & 7265/97.1 \\
        PFD & 2394/118.8 & 3100/117.7 & 4790/90.7 & 5291/91.4 & 6011/95.3 & 6775/94.3 & 7265/96.5 \\
        EDR & 2394/115.7 & 3100/117.5 & 4790/88.6 & 5291/89.4 & 6011/92.7 & 6776/92.2 & 7266/94.4 \\
        CBR & 2394/117.3 & 3100/119.8 & 4789/96.0 & 5289/96.0 & 6007/103.9 & 6773/103.4 & 7252/120.9$^{\dagger 1}$ \\
        \addlinespace[2pt]
        QLBWR & 2393/121.4 & 3098/135.8 & 4790/88.7 & 5290/90.0$^{\dagger 1}$ & 6011/94.1 & 6649/94.0$^{\dagger 1}$ & 7122/96.1$^{\dagger 1}$ \\
        QECV & 2393/121.3 & 3091/154.3 & 4789/88.5$^{\dagger 2}$ & 5291/89.7 & 6011/94.2 & 6775/92.6 & 7260/99.2 \\
        BRQ & 2393/120.6 & 3061/170.2 & 4789/93.2 & 5290/94.1 & 6005/103.0 & 6774/103.9 & 6961/133.6 \\
        NQ & 2393/119.6 & 3099/126.0 & 4789/94.0 & 5290/91.9 & 6010/96.6 & 6775/93.5 & 7264/100.0 \\
        DQN & 2394/118.9 & 3097/128.1 & 4789/91.3 & 5290/91.8 & 6010/96.5 & 6775/94.5 & 7265/97.4 \\
        GDQN & 2393/120.4 & 3094/134.2 & 4789/91.6 & 5290/91.8 & 6010/96.5 & 6776/94.8 & 7265/96.7 \\
        MAPPO & 2393/120.7 & 3099/124.4 & 4790/90.1 & 5290/91.8 & 6011/96.4 & 6776/93.7 & 7219/109.4$^{\dagger 2}$ \\
        \bottomrule
    \end{tabular}}
\end{table}

At SMALL and MID loads, nearly all methods serve the offered demand, so cycle time is the main discriminator. Among methods without a collapse, EDR records the lowest mean cycle time in all five scenarios; QECV is 0.1~s lower in MID 175 only after two collapsed runs are excluded.

At LARGE loads, routing also affects stability and throughput. EDR remains collapse-free, with mean cycle times of 92.2 and 94.4~s in LARGE 275 and LARGE 300. In LARGE 300, KD and BRQ fall to 6983 tasks/h and 161.2~s, and 6961 tasks/h and 133.6~s, respectively, while D, CBR, QLBWR, and MAPPO have collapse runs. NQ, DQN, and GDQN remain stable and close to EDR in both LARGE scenarios, but no learned method consistently outperforms the strongest congestion-aware heuristic across all seven scenarios.

Detailed pickup and delivery times, congestion measures, deadlock counts, and OHT utilization are provided in Appendix~\ref{app:complete_results}; so are full test results under the other two control baselines.

\paragraph{Traffic history and value representation.}
EDR and DQN both avoid throughput collapse in the seven $C_A$ scenarios in Table~\ref{tab:routing_by_scenario}, with EDR's mean task cycle time 2.3--10.6\,s lower. EDR uses traversal feedback in two steps.
\begin{itemize}
    \setlength{\itemsep}{2pt}
    \item \textbf{Explicit edge traversal history.} Each time any vehicle completes edge $e$, EDR updates an exponential moving average $\hat t_e$ of the observed traversal time, including delays from following, merges, and regional admission.
    \item \textbf{Shared, scalable edge costs.} EDR periodically publishes these averages as edge costs. At node $i$ with destination $t$, it chooses a successor $j$ minimizing $\widetilde Q_{\mathrm{EDR}}(i,t,j)$, the shortest-path cost from $i$ to $t$ via $j$ under the published costs (Eq.~\ref{eq:edr_value}). A single set of $|E|$ costs, one per track edge, thus serves all vehicles and destinations.
\end{itemize}

Section~\ref{sec:mdp_complexity} asks what traffic history a router should retain and how it should represent that history to improve fleet performance under a fixed controller. We train and evaluate DQN with and without $\widetilde Q_{\mathrm{EDR}}$ as an extra feature, as well as both with frozen weights and with weights updated online from new traversal times (Table~\ref{tab:dqn_edr_factorial}). 

\begin{table}[!htb]
    \centering
    \small
    \setlength{\tabcolsep}{4.5pt}
    \renewcommand{\arraystretch}{1.08}
    \caption{Matched $2\times2$ DQN comparison under admission control $C_A$. Entries are ten-seed means (0--9) over 20,000 simulated seconds. All 120 runs were collapse-free.}
    \label{tab:dqn_edr_factorial}
    \begin{tabular}{@{}cc rr rr rr@{}}
        \toprule
        \multicolumn{2}{c}{DQN configuration} &
        \multicolumn{2}{c}{SMALL 150} &
        \multicolumn{2}{c}{MID 225} &
        \multicolumn{2}{c}{LARGE 300} \\
        \cmidrule(lr){1-2}\cmidrule(lr){3-4}\cmidrule(lr){5-6}\cmidrule(l){7-8}
        EDR feature & Online updates & Tasks/h & Cycle (s) & Tasks/h & Cycle (s) & Tasks/h & Cycle (s) \\
        \midrule
        Off & Off & 3039.9 & 126.46 & 6010.5 & 96.29 & 7265.2 & 96.92 \\
        Off & On  & 3098.4 & 125.18 & 6010.1 & 96.36 & 7264.7 & 97.07 \\
        On  & Off & 3099.3 & \textbf{122.83} & 6010.5 & 95.63 & 7265.8 & 96.30 \\
        On  & On  & 3097.9 & 123.60 & 6010.8 & \textbf{95.57} & 7265.2 & \textbf{95.94} \\
        \bottomrule
    \end{tabular}
\end{table}
\FloatBarrier

Without (with) online weight updates for DQN, adding the EDR feature reduces mean cycle time by 3.63 (1.58), 0.66 (0.79), and 0.62 (1.13)\,s in SMALL~150, MID~225, and LARGE~300, respectively. The improvement from updating the weights is less uniform across settings. Under the same admission policy, DQN therefore achieves shorter task cycles in all six comparisons when it can use the fleet's traversal history as a cost-to-go for each candidate action.

\FloatBarrier

\section{Conclusion}
\label{sec:discussion_conclusion}

In this work, we introduce AMHSTrafficLab, an industrially grounded benchmark for routing and regional traffic control in large-scale AMHS. Combining AMHS simulation with unified policy interfaces, the platform exhibits the underlying complex joint-action MDP of the AMHS traffic system and enables publicly learning and fairly comparing routing and regional-control algorithms. We provide a regional admission-control baseline and compare 13 routing methods across 7 fleet--workload scenarios and 3 control settings. Our results show that admission control substantially reduces throughput collapse and suppresses small-scale local deadlocks, and that routing performance should be interpreted together with the accompanying control policy. Under admission control, the EDR heuristic, which uses explicit history traversal time updates and shared edge costs (values), exhibits 0/70 throughput collapses and shortest cycle time in most scenarios; this motivates learning methods in large traffic networks to utilize or exploit traffic history updates and shared scalable graph values.

One limitation of the current benchmark is that our task generation process uses fixed From--To tables. In real production environments, while the From--To table is statistically accurate, actual demand arrivals may vary over time based on the production status. In addition, the current region selection and rebalancing choices might not be fully engineered or optimally designed to output the best performance; clever customized policies might work better. Future work will extend the benchmark to support time-varying demand and investigate more effective region selection and control mechanisms. Overall, AMHSTrafficLab provides a common experimental foundation for comparing existing methods and developing new routing and regional-control strategies for industrial transport systems.

\subsection*{AI Use Statement}
We used generative AI tools to assist with coding during development of the simulation platform and implementation of the baselines, to draft sections of the paper, to assist with writing and language editing, and to support literature searches and the identification of relevant prior work. The authors reviewed and take responsibility for the final content of this work.

\subsection*{Ethics Statement}
The benchmark maps used in this work are derived from real-world industrial material-handling systems and are anonymized and abstracted before publication. Information that could identify specific companies, factories, or production facilities, as well as other commercially sensitive information, is removed from the released materials. The public benchmark scenarios retain only the structural and operational characteristics required for research on routing and traffic control.

\subsection*{Reproducibility Statement}
We have publicly released the packaged AMHSTrafficLab simulation platform, all benchmark maps used in this work, implementations of the evaluated algorithms, and the corresponding experimental configurations and execution scripts. The paper and supplementary material further document the simulation mechanisms, algorithm settings, hyperparameters, evaluation metrics, and statistical procedures. These materials will enable other researchers to independently run the benchmark and reproduce the reported experiments under the documented experimental settings.

\bibliography{references}
\bibliographystyle{iclr2027_conference}

\newpage
\appendix
\startcontents[appendices]
\section*{Appendix}
\printcontents[appendices]{}{1}[2]{}

\clearpage
\section{System Architecture and Simulation Mechanics}
\label{app:simulator}

\amhslab{} models AMHS operation in semiconductor fabs while abstracting facility-specific details. This appendix describes the main objects, their relationships, and their execution mechanisms across five core modules: simulation orchestration, traffic modeling, policy decisions, resource coordination, and runtime monitoring. The platform executes different policies through common vehicle-motion, task-service, and resource-interaction mechanisms, providing a consistent simulation basis for algorithm comparison.

This section explains the simulation mechanisms used in the experiments. The four code blocks below are pseudocode: they show the order of operations and selected internal data fields of the source code, but are not commands to run or modules to import. In these blocks, \texttt{...} means that details have been omitted. The user distribution contains a compiled wheel and usage documentation; to write a policy using the wheel, follow the public interfaces and runnable examples in Appendix~\ref{app:state_and_action}.

\subsection{Overall Architecture and Module Interactions}
\label{app:a_architecture}

\paragraph{Core objects and modules.}
The platform uses \texttt{AMHSSimulation} to orchestrate simulation and \texttt{AMHS} to aggregate traffic-system state. \texttt{AMHSSimulation} handles scenario initialization, time advancement, and the order of module calls. \texttt{AMHS} stores the network, vehicles, tasks, and shared resources, and maintains their relationships. Table~\ref{tab:app_a_modules} groups the main modules by function and lists their core classes or interfaces.

\begin{table}[htbp]
    \centering
    \caption{Core simulation modules, main implementations, and responsibilities.}
    \label{tab:app_a_modules}
    \small
    \renewcommand{\arraystretch}{1.15}
    \begin{tabular}{@{}>{\raggedright\arraybackslash}p{0.16\linewidth}>{\raggedright\arraybackslash}p{0.35\linewidth}>{\raggedright\arraybackslash}p{0.43\linewidth}@{}}
        \toprule
        Module & Main classes or interfaces & Responsibilities \\
        \midrule
        Simulation orchestration and state management &
        \texttt{AMHSSimulation}, \texttt{EventEngine}, \texttt{AMHS} &
        Scenario assembly, state aggregation, event scheduling, and time advancement. \\
        Traffic entities and demand modeling &
        \texttt{ControlNode}, \texttt{RailPath}, \texttt{OHT}, \texttt{TransportationTask}, \texttt{FromToTableGenerator} &
        Network, vehicles, transport tasks, and task arrivals. \\
        Policy decisions and dispatch &
        \texttt{RoutingStrategy}, \texttt{AreaRebalanceController}, and dispatch and yielding functions &
        Task assignment, route planning, regional repositioning, and local yielding. \\
        Shared resources and access coordination &
        \texttt{Resource}, \texttt{MergeResource}, \texttt{MergeClaim}, \texttt{WaterLevelArea} &
        Requests, queues, grants, and releases at merges and regional entrances. \\
        Runtime monitoring and statistics &
        \texttt{DeadlockMonitor}, detection and statistics methods in \texttt{AMHS}, and execution records in \texttt{TransportationTask} &
        Persistent-wait detection, task execution records, metric aggregation, and event tracking. \\
        \bottomrule
    \end{tabular}
\end{table}

\paragraph{Module interactions.}
At initialization, \texttt{AMHSSimulation} assembles the network, fleet, and control regions from the scenario configuration. During operation, task generators release transport demand, and policy modules use the current state to assign tasks, plan routes, and reposition vehicles. Vehicle objects, \texttt{OHT}, carry out these decisions and interact with resource objects at merges and regional entrances. The main loop updates vehicle, task, and resource states in a defined order, while the monitoring module records execution and outcomes. The updated state also becomes the input to subsequent decisions.

\paragraph{Common execution mechanisms.}
Policy outputs affect traffic through these objects and their interactions. For example, replacing a routing policy leaves vehicles governed by the same \texttt{OHT} motion and state-transition logic and the same request and grant procedures for shared resources. Policy performance can therefore be compared under common following, service, and access rules.

\begin{figure}[htbp]
    \centering
    \includegraphics[width=.8\linewidth]{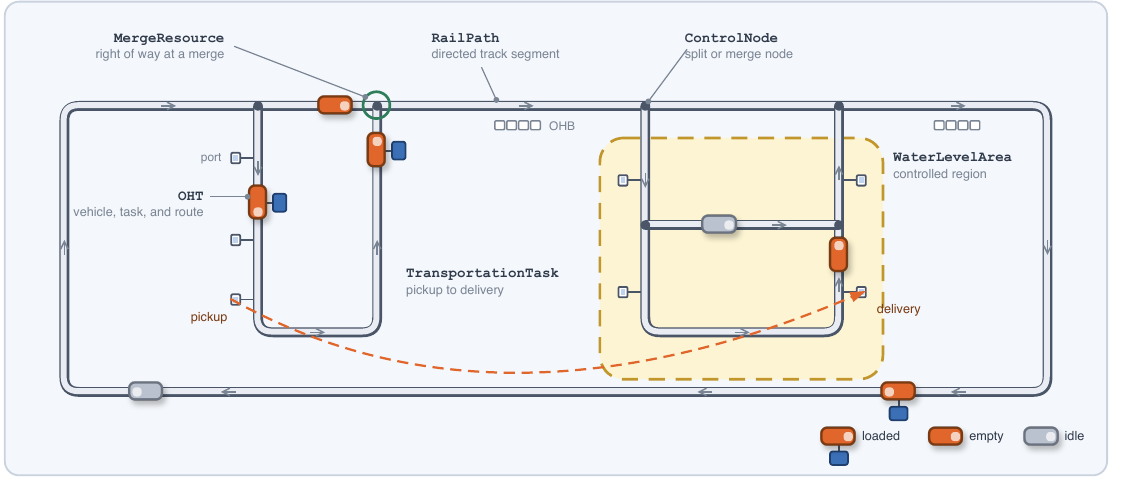}
    \caption{Simulation scenario and core objects. Vehicles execute transport tasks on a directed track network. A \texttt{ControlNode} marks a split or merge, a MergeResource arbitrates right of way at a merge, and a WaterLevelArea controls admission to a region. The dashed arrow shows one TransportationTask from a pickup port to a delivery port.}
    \label{fig:app_a_overview}
\end{figure}

\subsection{Traffic Entities and Demand Modeling}
\label{app:a_entities}

\paragraph{Scenario configuration and assembly.}
Scenario configurations specify the track network, fleet size, transport demand, and execution parameters. Scenario files, workload construction, and static statistics are described in Appendix~\ref{app:environment}. \texttt{AMHSSimulation} invokes \texttt{AMHSSampleGenerator} to read scenario data and create traffic entities, then passes these objects and policy parameters to \texttt{AMHS}, establishing the environment for task generation and vehicle operation.

\paragraph{Track network and service locations.}
The track network is represented as a directed graph that provides the spatial structure for vehicle movement and task pickup and delivery. Nodes and tracks are represented by \texttt{ControlNode} and \texttt{RailPath}, respectively. \texttt{ControlNode} stores node position, type, incoming and outgoing edges, and service-location information. \texttt{RailPath} stores track length, speed limit, geometry, and the vehicles on the track.

\paragraph{Vehicle parameters and motion state.}
Each vehicle is represented by an \texttt{OHT} object with default or scenario-specific motion and service parameters. \texttt{OHT} records motion state through its current track \texttt{path}, distance along the track \texttt{x}, speed \texttt{v}, and acceleration \texttt{a}. The motion model and shared parameter settings are described in Section~\ref{app:a_execution}.

\paragraph{Transport tasks and demand generation.}
Transport demand enters the simulation through individually released tasks. Each \texttt{TransportationTask} object records the pickup and delivery locations, task status, and stage timestamps for one task. For \texttt{FromToTableGenerator}, let $\lambda_{ij}$ denote the arrival rate for the origin--destination partition pair $(i,j)$ in the From--To table, measured in tasks per hour. Within a generation window $[t_0,t_0+\Delta T)$, the number of candidate tasks is sampled as
\begin{equation}
    N_{ij}\sim\operatorname{Poisson}
    \left(\lambda_{ij}\frac{\Delta T}{3600}\right),
    \label{eq:app_a_task_counts}
\end{equation}
where $t_0$ is the window start time and $\Delta T$ is its duration, both measured in seconds. For candidate tasks that pass endpoint-validity checks, the generator samples scheduled release times independently and uniformly within the window:
\begin{equation}
    t_{ij,n}=t_0+U_{ij,n},
    \qquad
    U_{ij,n}\overset{\mathrm{i.i.d.}}{\sim}
    \operatorname{Uniform}(0,\Delta T).
    \label{eq:app_a_release_times}
\end{equation}
Here, $n$ indexes candidate tasks that pass the checks, and $U_{ij,n}$ is the release offset in seconds. The corresponding release events are added to the event queue at their scheduled times. Task generation and routing use separately managed random streams, preventing a policy's internal random sampling from changing the task sequence for a given scenario and seed.

\paragraph{Vehicle--task relationships.}
After assignment, \texttt{OHT} refers to its task through \texttt{current\_task} and stores its path in \texttt{routing}. The task object records transport progress, while the vehicle object records its current activity: traveling to pickup, loading, traveling to delivery, or unloading, represented by \texttt{MOVING\_TO\_PICKUP}, \texttt{LOADING}, \texttt{MOVING\_TO\_DELIVERY}, and \texttt{UNLOADING}, respectively. On task completion, the vehicle returns to \texttt{IDLE} and can receive a new task or perform an empty-vehicle movement. Task and vehicle states are maintained separately; their update timing is described in Section~\ref{app:a_execution}.

\subsection{Vehicle Motion and Simulation Execution}
\label{app:a_execution}

The platform executes policy decisions through common vehicle-motion and service mechanisms. OHTs travel along directed tracks, with their motion determined jointly by vehicle capabilities, track speed limits, surrounding traffic, and access permissions. Within the following range, the platform uses an Intelligent Driver Model (IDM) formulation~\citep{treiber2000idm} to adjust acceleration according to spacing and relative speed.

\begin{figure}[htbp]
    \centering
    \includegraphics[width=0.95\linewidth]{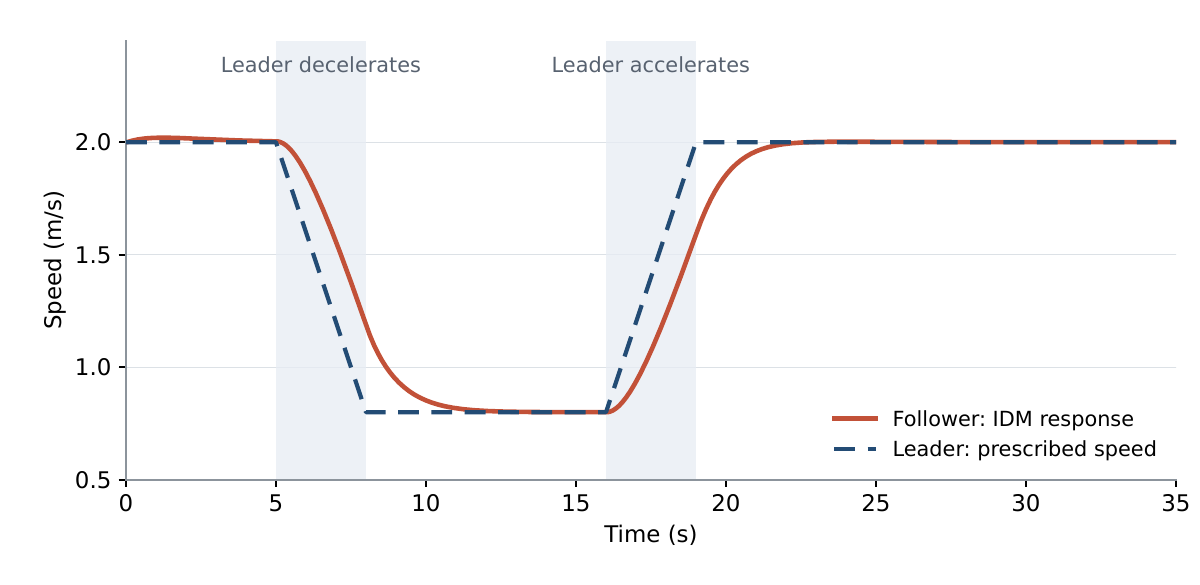}
    \caption{IDM following response. The leader decelerates from $2$ to $0.8\,\mathrm{m/s}$ during $5$--$8\,\mathrm{s}$ and accelerates back during $16$--$19\,\mathrm{s}$ (shaded intervals). The follower uses the platform's motion update with the parameters listed in this subsection, an initial speed of $2\,\mathrm{m/s}$, an initial net gap of approximately $2.17\,\mathrm{m}$, and a safety stopping gap of $0.8\,\mathrm{m}$. This controlled two-vehicle example has a prescribed leader trajectory and no additional track-speed, destination-stop, or access constraints.}
    \label{fig:app_a_following}
\end{figure}

\paragraph{IDM-based vehicle following.}
Let $v$ and $v_{\mathrm{lead}}$ denote the speeds of the following and leading vehicles, respectively, and let $s$ denote the net gap from the follower's front to the leader's rear, excluding the leader's length. The approach rate is $\Delta v=v-v_{\mathrm{lead}}$, so a positive value indicates that the follower is closing the gap. The dynamic desired gap is
\begin{equation}
    s^{*}(v,\Delta v)
    =s_0+\max\!\left(0,\,Tv+
    \frac{v\Delta v}{2\sqrt{a_{\max}b}}\right),
    \label{eq:app_a_idm_gap}
\end{equation}
where $s_0$ is the IDM minimum-gap parameter, $T$ is the desired time headway, $a_{\max}$ is the maximum acceleration, and $b$ is the nominal deceleration. The term $Tv$ increases the desired gap with speed, while the relative-speed term increases it further when the follower approaches the leader. The following acceleration is
\begin{equation}
    a_{\mathrm{IDM}}
    =a_{\max}\left[
    1-\left(\frac{v}{v_{\max}}\right)^{\delta}
    -\left(\frac{s^{*}}{s}\right)^2
    \right],
    \qquad \delta=4,
    \label{eq:app_a_idm_acceleration}
\end{equation}
where $v_{\max}$ is the vehicle speed limit. The speed term reduces the tendency to accelerate as the vehicle approaches this limit, while the gap term captures the constraint imposed by the leader. A smaller gap or a higher approach rate strengthens braking; as the leader moves away and space becomes available, the follower accelerates again. The parameter $b$ controls the braking response and is not a hard bound on all instantaneous decelerations. Figure~\ref{fig:app_a_following} illustrates the response to a leader that decelerates and then accelerates.

\FloatBarrier

\paragraph{Other influences on vehicle motion.}
IDM following operates within the broader motion mechanism, which also includes:
\begin{itemize}
    \setlength{\itemsep}{1pt}
    \setlength{\parsep}{0pt}
    \item \textbf{Vehicle and track speed limits.} Together they determine the base target speed; when sufficient space is available, the vehicle accelerates toward this target.
    \item \textbf{Speed-limit and stop anticipation.} Upcoming lower-speed tracks and the current stopping target adjust the target speed within the look-ahead range.
    \item \textbf{Spacing and stopping constraints.} Insufficient net spacing or arrival at the relevant stopping boundary triggers a stop.
    \item \textbf{Right-of-way and regional admission.} Merge and region-entry permissions constrain passage; vehicles wait before the corresponding control boundary when permission is unavailable.
\end{itemize}

\paragraph{Shared motion and control parameters.}
Table~\ref{tab:app_a_motion_parameters} summarizes the settings shared across policies for a given scenario. The safety stopping gap is configured separately from the IDM minimum-gap parameter.
\begin{table}[htbp]
    \centering
    \caption{Shared vehicle-motion and control parameters used in the formal experiments. Track speed limits are specified per track.}
    \label{tab:app_a_motion_parameters}
    \small
    \setlength{\tabcolsep}{4pt}
    \renewcommand{\arraystretch}{1.15}
    \begin{tabular}{@{}>{\raggedright\arraybackslash}p{0.44\linewidth}>{\raggedright\arraybackslash}p{0.20\linewidth}>{\centering\arraybackslash}p{0.10\linewidth}>{\raggedright\arraybackslash}p{0.20\linewidth}@{}}
        \toprule
        Parameter & Symbol & Unit & Value \\
        \midrule
        Vehicle speed limit & $v_{\max}$ & m/s & 4.0 \\
        Maximum acceleration & $a_{\max}$ & m/s$^2$ & 0.8 \\
        Nominal deceleration & $b$ & m/s$^2$ & 0.8 \\
        Vehicle length & $L$ & m & 1.0 \\
        IDM minimum-gap parameter & $s_0$ & m & 0.8 \\
        IDM desired time headway & $T$ & s & 1.0 \\
        IDM speed exponent & $\delta$ & --- & 4 \\
        \addlinespace
        Safety stopping gap & $d_{\mathrm{safe}}$ & m & 0.8 \\
        Track speed limit & $v_{\mathrm{rail}}$ & m/s & 1.0, 5.0, or 5.3 \\
        Right-of-way request distance & $d_{\mathrm{request}}$ & m & 8.0 \\
        Following and deceleration look-ahead & $d_{\mathrm{lookahead}}$ & m & 8.0 \\
        Pre-merge stopping control distance & $d_{\mathrm{merge,stop}}$ & m & 2.0 \\
        Post-merge resource-release distance & $d_{\mathrm{merge,release}}$ & m & 1.0 \\
        Bay/Area entry control distance & $d_{\mathrm{entry}}$ & m & 2.0 \\
        \addlinespace
        Simulation time step & $\Delta t$ & s & $1/30$ \\
        \bottomrule
    \end{tabular}
\end{table}
\FloatBarrier
Loading and unloading use fixed durations by service-location type: $13.36/11.57\,\mathrm{s}$ at equipment ports, $9.48/6.53\,\mathrm{s}$ at overhead buffers (OHBs), and a $10/10\,\mathrm{s}$ fallback, respectively.

\paragraph{Time step and execution order.}
\texttt{AMHSSimulation.update()} is the entry point for one simulation step, with a base interval of $1/30\,\mathrm{s}$. Each step first processes events due at the current time, then updates vehicle motion and discrete states, applies the relevant dispatch and regional-control operations, and finally advances the clock. Code excerpt~\thesection.1 shows this call order; the following paragraphs describe each stage.

\noindent\begin{minipage}{\linewidth}
\small
\textbf{Implementation sketch \thesection.1.} Main step order.

\begin{verbatim}
def update(self):
    self.event_engine.run_due(self.now)

    for rail_path in self.amhs.rail_paths:
        if len(rail_path.ohts) == 0:
            continue
        for oht in rail_path.ohts[:]:
            self.amhs.closest_oht_in_front(oht)
            oht.update()

    ...  # Optional following-queue statistics

    for oht in self.amhs.ohts:
        oht.switch_status()

    ...  # Immediate dispatch and rebalancing

    self.now += self.dt
    self.frame_count += 1
    self.event_engine.now = self.now
\end{verbatim}
\end{minipage}

\paragraph{Scheduling due events.}
\texttt{EventEngine} schedules task arrivals, batch dispatch, statistical sampling, and deadlock scans through an event queue. The queue is ordered by scheduled execution time, with an increasing sequence number determining the order of events scheduled for the same time. At the start of each step, the main loop invokes the engine to process due events. An event whose scheduled time does not align with a step boundary is processed at the first step whose simulation clock reaches or exceeds that time.

\paragraph{Vehicle updates.}
After processing due events, the main loop calls \texttt{OHT.update()} sequentially in the order of tracks and their vehicle lists, advancing motion and handling access interactions along each route. Within the motion calculation, \texttt{OHT.move()} first updates position and speed using the existing acceleration, then computes the next acceleration according to the motion mechanisms described above.

\paragraph{Discrete state transitions.}
After the motion updates, the main loop traverses the fleet and calls \texttt{OHT.switch\_status()}. This method uses updated positions and service timers to handle track transitions, loading, unloading, and task completion, updating task and resource relationships accordingly. Resource requests, grants, and releases can take effect immediately during motion updates and state transitions.

\paragraph{Control updates and clock advancement.}
After vehicle-state updates, the main loop processes immediate dispatch and empty-vehicle rebalancing as enabled by the configuration. Immediate dispatch handles pending tasks using the updated vehicle state; batch dispatch is a due event and executes before vehicle-motion updates. After completing the step's operations, the main loop advances the simulation clock by one step and updates the frame count and event-engine clock.

\subsection{Policy Decisions and Dispatch}
\label{app:a_policies}

Policy modules read the current traffic state and produce task assignments, paths, and vehicle-repositioning decisions. Vehicle and resource objects execute these decisions. Interfaces, input and output formats, and integration procedures are described in Appendix~\ref{app:state_and_action}; baseline rules and parameter settings are given in Appendix~\ref{app:baselines}.

\paragraph{Task dispatch.}
\texttt{AMHS} maintains pending tasks and vehicle states and assigns tasks to available vehicles when dispatch is invoked. Batch dispatch uses \texttt{hungarian\_dispatcher()} to construct a cost matrix between vehicles and tasks and solve a one-to-one matching problem. Immediate dispatch processes pending tasks individually and selects a vehicle for the current task. The invocation times of both modes follow the main loop in Section~\ref{app:a_execution}. Assignment costs can use static shortest-path costs or travel-time estimates supplied by the routing policy. This setting is recorded in the experiment configuration to specify the relationship between task assignment and routing decisions.

\paragraph{Routing interface and policy creation.}
The platform uses \texttt{RoutingStrategy} as the common routing interface and supplies network queries, the clock, parameters, and random streams through a routing context. Internally, the simulator looks up the selected policy class, constructs an instance, and initializes it as illustrated below. Names such as \texttt{create\_router}, \texttt{\_REGISTRY}, and \texttt{register} in this sketch are internal notation. User code registers a custom class with \texttt{amhslab.register\_routing\_strategy} and starts it with \texttt{amhslab.run\_simulation} in the same Python process (Appendix~\ref{app:b_dijkstra_example}).

\noindent\begin{minipage}{\linewidth}
\small
\textbf{Implementation sketch \thesection.2.} Routing-policy creation and registration.
\begin{verbatim}
def create_router(
    method: str, ctx: RoutingContext, **extra
) -> RoutingStrategy:
    ...  # Check that the policy name is registered
    cls = _REGISTRY[method]
    router = cls(ctx, **extra)
    router.init()
    return router

register("D", DijkstraStrategy)
register("KD", KShortestStrategy)
register("DQN", MLPDQNRoutingStrategy)
\end{verbatim}
\end{minipage}

\paragraph{Path execution and runtime feedback.}
During task execution, \texttt{OHT} requests a path through \texttt{compute\_route()} and feeds observed track-segment traversal times back through the policy's \texttt{update()} method. \texttt{RoutingStrategy} also provides entry points for travel-time estimation, replanning decisions, and optional policy-state persistence. Persistence records the algorithm's own state, while traffic entities and the execution kernel maintain simulation state. Routing algorithms therefore share the same path-execution and feedback process.

\paragraph{Regional admission control.}
Area-control policies determine the admission state of controlled regions. \texttt{WaterLevelArea} maintains the associated queues, permissions, and occupancy information; resource interactions are described in Section~\ref{app:a_resources}.

\paragraph{Empty-vehicle rebalancing.}
\texttt{AreaRebalanceController} coordinates empty-vehicle repositioning according to regional supply and demand through three components. The trigger, \texttt{RebalanceTrigger}, determines when to recompute. The count policy, \texttt{RebalanceCountScheme}, determines how many vehicles each region should receive or supply. The executor, \texttt{RepositionExecutor}, converts these counts into region matching, vehicle selection, and physical movements.

\noindent\begin{minipage}{\linewidth}
\small
\textbf{Implementation sketch \thesection.3.} Regional-rebalancing call sequence.
\begin{verbatim}
def update(self) -> Mapping[int, int] | None:
    trigger_view = RebalanceTriggerView(now=float(self.amhs.env.now))
    if not self.trigger.should_fire(trigger_view):
        return None
    snapshot = build_rebalance_snapshot(self.amhs, self.areas)
    counts = self.count_scheme.compute(snapshot)
    self.executor.apply_counts(counts)
    return counts
\end{verbatim}
\end{minipage}

The controller first checks the trigger and traverses tasks and vehicles to construct a \texttt{RebalanceSnapshot} only when the trigger fires. The snapshot is passed to the count policy and consists of frozen data classes and tuples of regional states, providing the input for the current decision. Once the count policy returns the repositioning counts, the executor arranges vehicle movements. Repositioned vehicles remain subject to following constraints and resource permissions along their routes.

\paragraph{Local yielding by idle vehicles.}
When an idle vehicle blocks a vehicle serving a task, the platform invokes a yielding policy through \texttt{OHT.set\_driveaway\_target()}. The function \texttt{split\_evade()} searches for a split along the task route to be protected and directs the blocking vehicle onto another available branch, clearing a passage for the task vehicle. \texttt{OHT} executes the yielding path subject to following and resource constraints along the route.

\begin{figure}[htbp]
    \centering
    \includegraphics[width=.8\linewidth]{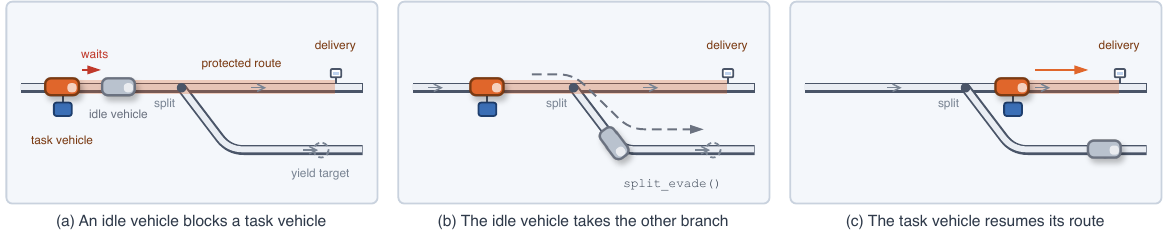}
    \caption{Local yielding by an idle vehicle. (a) An idle vehicle stands on the protected route of a task vehicle. (b) split\_evade() sends it onto a branch outside the protected route, toward a legal yield target. (c) The task vehicle resumes its route. Both vehicles remain subject to the common following and resource constraints.}
    \label{fig:app_a_yielding}
\end{figure}

\subsection{Shared Resources and Access Coordination}
\label{app:a_resources}

\paragraph{Resource objects and responsibilities.}
The platform uses \texttt{Resource} as the basis for requests, queues, grants, and releases in shared space. \texttt{MergeResource} manages directional queues and access grants at merges, while \texttt{WaterLevelArea} manages entry permissions and occupancy in controlled regions. \texttt{ControlNode} extends \texttt{MergeResource}, associating node topology with merge-resource functionality. Vehicles using shared space must satisfy both the relevant resource permissions and physical following constraints.

\paragraph{Merge-request representation.}
Each \texttt{MergeClaim} records the resource node, incoming direction, request identifier, and route generation for one merge request, together with its grant status and the vehicle's progress through the merge.

\noindent\begin{minipage}{\linewidth}
\small
\textbf{Implementation sketch \thesection.4.} Key fields of a merge request.
\begin{verbatim}
@dataclass
class MergeClaim:
    node_id: str
    request_id: str
    incoming_node: Optional[str]
    route_generation: int
    ...  # Request sequence, timestamp, and related fields
    active: bool = True
    granted: bool = False
    passing_distance: Optional[float] = None
    ...  # Auxiliary logging fields
\end{verbatim}
\end{minipage}

The \texttt{request\_id} identifies a request and remains unchanged throughout its lifecycle. Grant, revocation, and release callbacks use this identifier to address the corresponding request, preventing delayed callbacks from an old request from overwriting a subsequently created request. The field \texttt{incoming\_node} records the request's incoming direction.

\paragraph{Merge grants and resource release.}
When processing requests, the merge resource checks request validity, available forward space, and the relevant area permissions, then selects among eligible queue heads from different directions. The default grant rule rotates across directions and prioritizes vehicles serving tasks when they are among the eligible heads. After passing the merge and reaching the configured release distance, the vehicle releases the resource for subsequent requests.

\paragraph{Area admission and occupancy updates.}
\texttt{WaterLevelArea} maintains the controlled region's nodes and boundary, physical members, entry queues, and active permissions, and coordinates entry grants according to the area-control state. After granting entry, the region object tracks the vehicle's approach, physical entry, and departure, maintaining permission and occupancy information separately. Cancellation updates the corresponding reservation and associated state. When a path involves multiple controlled regions, each region maintains its own state, and the vehicle must satisfy the respective permission requirements.

\paragraph{Route changes and request consistency.}
When replanning or yielding changes a vehicle's path, the platform removes invalidated requests through a common route-replacement and request-reconciliation process. If a vehicle changes its incoming edge to the same merge, the platform ends the old request and creates a new one so that the request record matches the actual approach direction. Valid grants needed by vehicles already inside a control zone or passing through a merge are retained, preventing route changes from interrupting an access movement already in progress.

\begin{figure}[htbp]
    \centering
    \includegraphics[width=.8\linewidth]{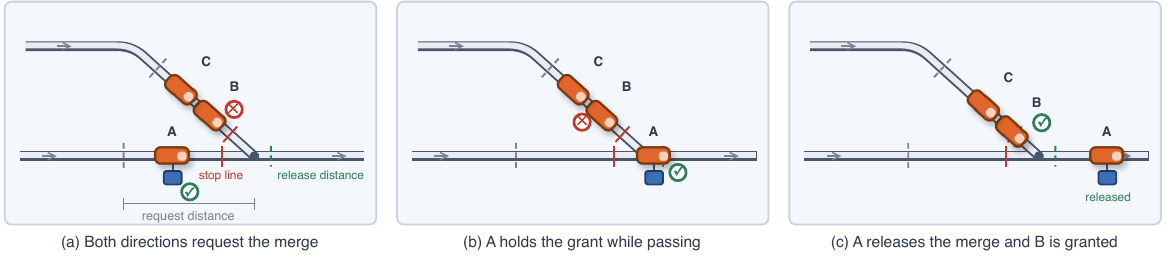}
    \caption{Access coordination at a merge, with schematic distances. Vehicles request the merge within the request distance, stop at the stop line before the merge without a grant, and release it after the release distance (Table~\ref{tab:app_a_motion_parameters}). (a) A holds the grant while B waits at the stop line and C queues behind B. (b) A keeps the grant while crossing. (c) A releases the merge and the grant passes to B.}
    \label{fig:app_a_merge}
\end{figure}

\subsection{Runtime Monitoring and Statistics}
\label{app:a_monitoring}

\paragraph{Task execution records.}
The platform updates execution records when vehicle and task states change. \texttt{TransportationTask} stores task release, assignment, vehicle arrival at pickup and delivery locations, and loading and unloading completion times, together with the track segments actually traversed. These records follow the vehicle's actual execution and support analyses of task times, actual travel, and congestion.

\paragraph{Runtime metric aggregation.}
\texttt{AMHS} aggregates task-completion records and periodically samples vehicle motion, waiting, and queue states. Task-completion counts and stage timestamps support throughput and transport-time metrics, while state samples support vehicle-utilization and waiting statistics. Metrics and event records are associated with simulation time so that policy performance can be analyzed alongside local traffic states. Metric definitions are given in Appendix~\ref{app:baselines}.

\paragraph{Identifying wait dependencies.}
\texttt{AMHS.detect\_deadlock\_cycles()} constructs a wait-for graph from physical following and shared-resource dependencies, including waiting at merges and controlled-region entrances. The detector scans every $5\,\mathrm{s}$, selects stopped vehicles with absolute speed below $0.05\,\mathrm{m/s}$, and excludes legitimate service stops such as loading and unloading. Physical-following edges additionally require a net gap below $2\,\mathrm{m}$. The detector then extracts mutually waiting vehicle sets through strongly connected components and passes them to the monitor for persistence confirmation.

\paragraph{Confirming persistent circular wait.}
\texttt{DeadlockMonitor.observe()} tracks waiting duration by vehicle set and excludes sets whose members are all idle, without tasks or movement objectives. An event is confirmed only when the same vehicle set remains in circular wait across consecutive scans, every member satisfies the stopping condition, and the duration reaches at least $100\,\mathrm{s}$. The same persistent set is not reported repeatedly. If circular wait dissolves and later reappears, the monitor restarts timing.

\paragraph{Event tracking and outcome analysis.}
After confirmation, the platform records the relevant vehicles, paths, resources, and wait dependencies, continues the simulation, and tracks subsequent resolution of circular wait. Task-completion records are used to assess whether the event is accompanied by throughput collapse, while event records locate the formation and resolution of waiting. Task records, runtime metrics, and resource events can be exported with simulation results for subsequent evaluation and diagnosis.

\begin{figure}[htbp]
    \centering
    \includegraphics[width=0.6\linewidth]{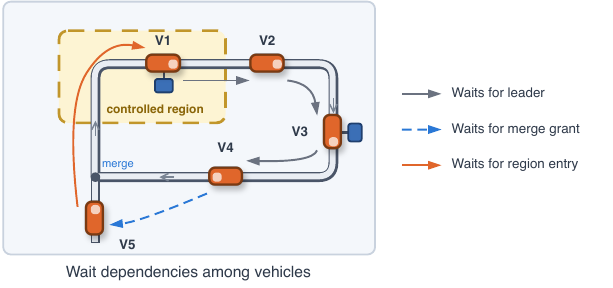}
    \caption{Wait dependencies in a circular wait. Stopped vehicles V1--V5 wait on leaders, a merge grant, and region entry, forming a cycle in the wait-for graph. The detector extracts such cycles as strongly connected components and confirms an event only after the same set remains stopped for at least $100\,\mathrm{s}$.}
    \label{fig:app_a_deadlock}
\end{figure}

\FloatBarrier

\clearpage
\section{System State and Customizable Policies}
\label{app:state_and_action}

This appendix specifies the system state available to user-defined policies in \amhslab{}, together with the inputs, outputs, and invocation rules for routing and regional-control policies. These interfaces support the design and comparison of algorithms under common vehicle-motion, task-service, and resource-management rules and can be used after installation of the compiled AMHSTRAFFICLAB wheel. Scenario files and region definitions are described in Appendix~\ref{app:environment}, baselines and experimental settings in Appendix~\ref{app:baselines}, and installation and reproduction procedures in Appendix~\ref{app:reproduction}.

\subsection{Observable System State}
\label{app:b_state}

User-defined policies access the current network, vehicle, task, and regional states through public system objects. Routing policies use \path{ctx.amhs}, whereas regional-control policies receive \path{amhs} as an input argument. Public fields are read-only: policies may use them to construct adjacency lists, estimate congestion, or maintain learning state, but do not directly modify vehicle positions, task assignments, resource queues, or simulation time. Route replacement and regional control are executed by the simulator through the interfaces in Sections~\ref{app:b_routing}--\ref{app:b_invocation}.

Object identifiers are strings. Distances are measured in meters, speeds in meters per second, and times in simulation seconds. Optional objects and event times are represented by \texttt{None} when absent. Static attributes are established when the scenario is loaded; dynamic attributes are updated as vehicles move, task events occur, or resource states change. Tables~\ref{tab:app_b_network}--\ref{tab:app_b_areas} organize the fields by their use. Sequences, sets, and mappings in these tables denote public read-only containers.

\begin{table}[htbp]
    \centering
    \caption{System access and network topology.}
    \label{tab:app_b_network}
    \small
    \setlength{\tabcolsep}{3pt}
    \renewcommand{\arraystretch}{1.12}
    \begin{tabular}{@{}>{\raggedright\arraybackslash}p{0.195\linewidth}>{\raggedright\arraybackslash}p{0.30\linewidth}>{\raggedright\arraybackslash}p{0.14\linewidth}>{\raggedright\arraybackslash}p{0.315\linewidth}@{}}
        \toprule
        Object & Field or method & Type or unit & Meaning and updates \\
        \midrule
        \texttt{AMHS} & \path{sim_time} & \texttt{float}, s & Current simulation time; advances with the simulation. \\
        \texttt{AMHS} & \path{ohts} & Vehicle sequence & Current fleet; vehicles can be retrieved by ID. \\
        \texttt{AMHS} & \path{nodes}, \path{rail_paths} & Node mapping; track sequence & Nodes and tracks in the scenario. \\
        \texttt{AMHS} & \path{transport_tasks} & Task sequence & Tasks already generated in the current run; policies can filter pending, active, or finished tasks by status. \\
        \texttt{AMHS} & \path{areas}, \path{rebalance_areas} & Region sequences & All runtime regions and the subset configured for empty-vehicle rebalancing. \\
        \texttt{AMHS} & \path{get_node}, \path{get_oht}, \path{get_area} & Object queries & Retrieve an object in the current run by its ID. \\
        \texttt{AMHS} & \path{graph} & Graph query object & Network nodes, directed connections, and edge weights. \\
        \texttt{ControlNode} & \path{id}, \path{position}, \path{type} & \texttt{str}; coordinates (m); type value & Node identifier, spatial position, and type. \\
        \texttt{ControlNode} & \path{is_parking}, \path{is_join}, \path{is_split} & \texttt{int} & Parking priority and merge/split indicators; \texttt{is\_parking=-1} denotes a non-parking node. \\
        \texttt{ControlNode} & \path{incoming_paths}, \path{outgoing_paths} & Track sequences & Incoming and outgoing tracks. \\
        \texttt{RailPath} & \path{id}, \path{start_node}, \path{end_node} & \texttt{str}; node objects & Track identifier and endpoints of the directed connection. \\
        \texttt{RailPath} & \path{length}, \path{max_speed} & \texttt{float}, m and m/s & Track length and speed limit. \\
        \texttt{RailPath} & \path{weight} & \texttt{float} & Public routing weight; its unit must match the chosen cost definition. \\
        \texttt{RailPath} & \path{type}, \path{direction} & \texttt{str} & Track type and direction specified by the scenario. \\
        \texttt{RailPath} & \path{status}, \path{current_occupancy}, \path{ohts} & Status; \texttt{int}; vehicle sequence & Track status, vehicle count, and vehicle order along the track. \\
        \texttt{RailPath} & \path{incoming_paths} & Track sequence & Upstream tracks associated with the track entrance. \\
        \bottomrule
    \end{tabular}
\end{table}

The public graph supports node and directed-adjacency queries through \path{node_ids()}, \path{has_node(u)}, \path{neighbors(u)}, and \path{has_edge(u,v)}. Edge weights are accessed through \path{edge_attribute(u,v,"weight")}.

\begin{table}[htbp]
    \centering
    \caption{Vehicle and transport-task state.}
    \label{tab:app_b_vehicles}
    \small
    \setlength{\tabcolsep}{3pt}
    \renewcommand{\arraystretch}{1.12}
    \begin{tabular}{@{}>{\raggedright\arraybackslash}p{0.195\linewidth}>{\raggedright\arraybackslash}p{0.30\linewidth}>{\raggedright\arraybackslash}p{0.14\linewidth}>{\raggedright\arraybackslash}p{0.315\linewidth}@{}}
        \toprule
        Object & Field & Type or unit & Meaning \\
        \midrule
        \texttt{OHT} & \path{id}, \path{status} & \texttt{str}; status & Vehicle identifier and operating state. \\
        \texttt{OHT} & \path{current_node}, \path{path} & Node ID; track or \texttt{None} & Current node record and the track occupied by the vehicle. \\
        \texttt{OHT} & \path{x}, \path{v}, \path{l} & \texttt{float}, m, m/s, m & Position along the track, speed, and vehicle length. \\
        \texttt{OHT} & \path{current_task}, \path{preassigned_task} & Task or \texttt{None} & Current task and a preassigned subsequent task. \\
        \texttt{OHT} & \path{target_node} & Node ID or \texttt{None} & Current transport, cruising, or rebalancing destination. \\
        \texttt{OHT} & \path{route} & Node sequence & Stored remaining route; departed nodes are removed as the vehicle advances. \\
        \texttt{OHT} & \path{route_anchor} & Node ID or \texttt{None} & First node of the remaining route (\texttt{route[0]}), updated as the vehicle advances or is rerouted; \texttt{None} when no route is stored. \\
        \texttt{OHT} & \path{waiting} & \texttt{bool} & Whether the vehicle is waiting. \\
        \texttt{OHT} & \path{current_area_ids} & Set of IDs & Regions physically occupied by the vehicle. \\
        \texttt{OHT} & \path{requested_area_ids}, \path{granted_area_ids} & Sets of IDs & Regions for which entry has been requested or granted, respectively. \\
        \texttt{Transportation\allowbreak{}Task} & \path{id}, \path{start_location}, \path{end_location} & \texttt{str} & Task identifier, pickup node, and delivery node. \\
        \texttt{Transportation\allowbreak{}Task} & \path{status} & Status & Created, preassigned, executing, completed, or failed. \\
        \texttt{Transportation\allowbreak{}Task} & \path{create_time}, \path{start_time}, \path{pickup_time}, \path{end_time} & \texttt{float} or \texttt{None}, s & Task creation, start, pickup, and completion times. \\
        \texttt{Transportation\allowbreak{}Task} & \path{assigned_oht}, \path{preassigned_oht} & Vehicle ID or \texttt{None} & Assigned and preassigned vehicles. \\
        \bottomrule
    \end{tabular}
\end{table}

\begin{table}[htbp]
    \centering
    \caption{Regions, waiting requests, and entry grants.}
    \label{tab:app_b_areas}
    \small
    \setlength{\tabcolsep}{3pt}
    \renewcommand{\arraystretch}{1.12}
    \begin{tabular}{@{}>{\raggedright\arraybackslash}p{0.195\linewidth}>{\raggedright\arraybackslash}p{0.30\linewidth}>{\raggedright\arraybackslash}p{0.14\linewidth}>{\raggedright\arraybackslash}p{0.315\linewidth}@{}}
        \toprule
        Object & Field & Type or unit & Meaning \\
        \midrule
        \texttt{WaterLevelArea} & \path{id}, \path{area_index} & \texttt{str}; \texttt{int} & Region identifier and stable index within the current run. \\
        \texttt{WaterLevelArea} & \path{node_ids}, \path{entry_edges}, \path{exit_edges} & Node set; directed-edge sequences & Region extent, entrances, and exits; edge endpoints are node IDs. \\
        \texttt{WaterLevelArea} & \path{capacity} & \texttt{int}, vehicles & Physical capacity of the region. \\
        \texttt{WaterLevelArea} & \path{low_water}, \path{high_water} & \texttt{int}, vehicles & Thresholds for quota control and suspension of new entry grants under automatic control. \\
        \texttt{WaterLevelArea} & \path{occupancy} & \texttt{int}, vehicles & Occupancy used for admission control; updated with vehicle and grant states. \\
        \texttt{WaterLevelArea} & \path{members} & Vehicle set & Vehicles physically inside the region. \\
        \texttt{WaterLevelArea} & \path{controllable} & \texttt{bool} & Whether a policy may override the region's admission mode. \\
        \texttt{WaterLevelArea} & \path{admission_mode}, \path{admission_override} & Admission enum; override may be \texttt{None} & Effective mode and persistent override set by the user. \\
        \texttt{WaterLevelArea} & \path{rebalance_stock} & \texttt{int} or \texttt{None}, vehicles & Target vehicle reserve; \texttt{None} excludes the region from empty-vehicle rebalancing. \\
        \texttt{WaterLevelArea} & \path{waiting_queue}, \path{grants} & Request and grant sequences & Requests awaiting entry grants and currently valid grants. \\
        \texttt{WaterLevelArea} & \path{next_grant_entry_index} & \texttt{int} or \texttt{None} & Entrance considered first in the next allocation round under quota control. \\
        \texttt{WaterLevelArea} & \path{queue_version}, \path{grant_version} & \texttt{int} & Version counters updated when the waiting queue or grants undergo the corresponding changes. \\
        \texttt{AreaWaiting\allowbreak{}Entry} & \path{request_id}, \path{oht}, \path{entry_edge} & \texttt{int}; vehicle; directed edge & Request identifier, requesting vehicle, and entry edge. \\
        \texttt{AreaWaiting\allowbreak{}Entry} & \path{request_time}, \path{wait_time}, \path{service_rank} & \texttt{float} (s); \texttt{float} (s); \texttt{int} & Request time, elapsed waiting time, and position within the entrance queue. \\
        \texttt{AreaGrantEntry} & \path{grant_id}, \path{oht}, \path{entry_edge} & \texttt{int}; vehicle; directed edge & Grant identifier, holder, and entry edge. \\
        \texttt{AreaGrantEntry} & \path{granted_time}, \path{age}, \path{state} & \texttt{float} (s); \texttt{float} (s); status & Grant time, elapsed grant duration, and reserved or entering state. \\
        \texttt{AreaGrantEntry} & \path{rotation_deadline} & \texttt{float} or \texttt{None}, s & End of the current time slice for a grant eligible for rotation under quota control. \\
        \bottomrule
    \end{tabular}
\end{table}

Regional \path{occupancy} differs from \path{len(members)}: the former also counts vehicles that hold an entry grant and have entered the entrance control distance, counting each vehicle only once; the latter includes only vehicles physically inside the region.

\FloatBarrier
\subsection{Routing-Policy Interface}
\label{app:b_routing}

{\small
\begin{verbatim}
# Interface pseudocode: the wheel supplies this context.
# The platform creates and supplies a context for each simulation.
class PublicRoutingContext:
    amhs: AMHS                      # Read-only system state
    graph: ReadOnlyGraph             # Topology and edge weights
    env: ClockView                  # Read-only clock; seconds
    routing_targets: tuple[str, ...] # Target node IDs

    alpha: float                    # Policy parameter
    gamma: float                    # Policy parameter
    tau: float                      # Policy parameter
    extra: Mapping[str, object]     # Options; containers are copied
                                    # and recursively frozen

    py_rng: random.Random           # Policy's Python RNG
    np_rng: numpy.random.Generator  # Policy's NumPy RNG

    @property
    def now(self) -> float: ...      # Current time: env.sim_time


# Constructor pattern for a user-defined class.
class MyRoutingStrategy(RoutingStrategy):
    def __init__(self, ctx: PublicRoutingContext, **options):
        super().__init__(ctx, **options)  # Stores self.ctx
\end{verbatim}
}

\begin{table}[htbp]
    \centering
    \caption{The four required methods of a routing policy.}
    \label{tab:app_b_routing_methods}
    \small
    \setlength{\tabcolsep}{3pt}
    \renewcommand{\arraystretch}{1.15}
    \begin{tabular}{@{}>{\raggedright\arraybackslash}p{0.43\linewidth}>{\raggedright\arraybackslash}p{0.29\linewidth}>{\raggedright\arraybackslash}p{0.24\linewidth}@{}}
        \toprule
        Method & Inputs & Output or purpose \\
        \midrule
        \texttt{compute\_route(}\newline
        \path{start_node}, \path{target_node},\newline
        \texttt{max\_hops=None)}
        & Planning origin, destination, and an optional search-budget hint.
        & Complete node list containing both endpoints. \\
        \texttt{update(}\newline
        \path{task_id}, \path{dest_nodes},\newline
        \path{from_node}, \path{to_node},\newline
        \path{observed_time},\newline
        \texttt{next\_node=None},\newline
        \texttt{agent\_id=None)}
        & Task ID, associated destinations, traversed edge, observed traversal time, and optional successor node and vehicle ID.
        & Update policy statistics or learned parameters. \\
        \texttt{estimate\_travel\_time(}\newline
        \path{start_node}, \path{end_node}\texttt{)}
        & Two nodes.
        & Non-negative Python \texttt{float}, or \path{math.inf} for an unreachable pair. \\
        \texttt{estimate\_task\_time(}\newline
        \path{current_node}, \path{pickup_node},\newline
        \path{dropoff_node}\texttt{)}
        & Current location, pickup node, and delivery node.
        & Estimated pickup-and-delivery cost, with the same return-type requirements as above. \\
        \bottomrule
    \end{tabular}
\end{table}

Let $s$ denote the planning origin, $g$ the destination, and $p=(v_0,\ldots,v_k)$ the returned route. A valid route satisfies $v_0=s$ and $v_k=g$, with a directed track connecting every pair of consecutive nodes. The return value must be a Python \texttt{list} whose elements are string node IDs from the map. When $s=g$, the policy returns \texttt{[s]}. The interface accepts neither a next-hop action nor a truncated route.

The platform determines the planning origin from the vehicle's physical position at the time of the decision. A vehicle at a node plans from that node; an additional replanning request issued while the vehicle is traversing a track starts from that track's endpoint. Each call to \path{compute_route} uses its supplied \path{start_node}, which must be included in the returned complete node list.

A custom policy is registered by calling \path{register_routing_strategy} with a \path{name}, a \path{StrategyClass}, and optional \path{conditions}. The simulation runner selects the registered policy in the same Python process.

\FloatBarrier
\subsection{Regional-Control Interface}
\label{app:b_area_control}

Regional control comprises admission control and empty-vehicle rebalancing. Both can access the state in Section~\ref{app:b_state}, but act on different decisions: admission control determines whether entry requests receive grants, whereas rebalancing determines how many vehicles each region needs to receive or can supply.

\subsubsection{Region Selection and Admission Control}
\label{app:b_admission}

All runtime regions are accessible through \path{amhs.areas}. The \path{controllable} field indicates whether a user policy may override a region's admission mode and can be used to select the regions to control. Region geometry and base water-level parameters are specified by the scenario. At runtime, the following methods change admission behavior:
\begin{itemize}
    \item \path{amhs.set_admission(area, mode)} sets a persistent admission-mode override.
    \item \path{amhs.clear_admission_override(area)} removes the override and restores automatic water-level control.
\end{itemize}

These methods may be called only during the policy stage, within \path{AreaControlPolicy.execute(amhs, rebalance_scheme)}. An override persists after the method returns and must be explicitly cleared to restore automatic control.

\begin{table}[htbp]
    \centering
    \caption{Regional admission modes.}
    \label{tab:app_b_admission_modes}
    \small
    \setlength{\tabcolsep}{3pt}
    \renewcommand{\arraystretch}{1.15}
    \begin{tabular}{@{}>{\raggedright\arraybackslash}p{0.43\linewidth}>{\raggedright\arraybackslash}p{0.54\linewidth}@{}}
        \toprule
        Python enum member & Meaning \\
        \midrule
        \path{AdmissionMode.OPEN}
        & Allocates grants to eligible entrance-queue heads without using the water-level margin to limit grants outside the entrance control distance. Vehicles remain subject to the shared right-of-way and motion rules. \\
        \path{AdmissionMode.QUOTA}
        & Limits grants outside the entrance control distance according to the remaining admission quota and rotates allocations among entrances. Its enum value is \texttt{quota}. \\
        \path{AdmissionMode.HOLD_NEW_ENTRIES}
        & Issues no new grants. Retains qualifying grants held by queue-head vehicles near the entrance or entering the region, and withdraws other revocable grants. \\
        \bottomrule
    \end{tabular}
\end{table}

Changing an admission mode does not remove vehicles or change their positions directly. The platform manages waiting requests, grant retention and withdrawal, and physical entry. Policies may use \path{waiting_queue}, \path{grants}, and grant-rotation times to define their rules, but cannot directly reorder queues, issue grants, or modify region membership.

\subsubsection{Empty-Vehicle Rebalancing}
\label{app:b_rebalancing}

\path{RebalanceCountScheme.compute(amhs)} returns a mapping from region objects to integer vehicle counts. For a region $a$, a positive value $r_a>0$ requests vehicles, a negative value $r_a<0$ indicates vehicles available to supply, and $r_a=0$ indicates no net rebalancing demand.

Returned regions must belong to \path{amhs.rebalance_areas} in the current run, namely regions whose \path{rebalance_stock} is not \texttt{None}.

\FloatBarrier

\subsubsection{Map Editor}
\label{app_c_map_editor}

\begin{figure}[htbp]
    \centering
    \includegraphics[width=0.95\linewidth]{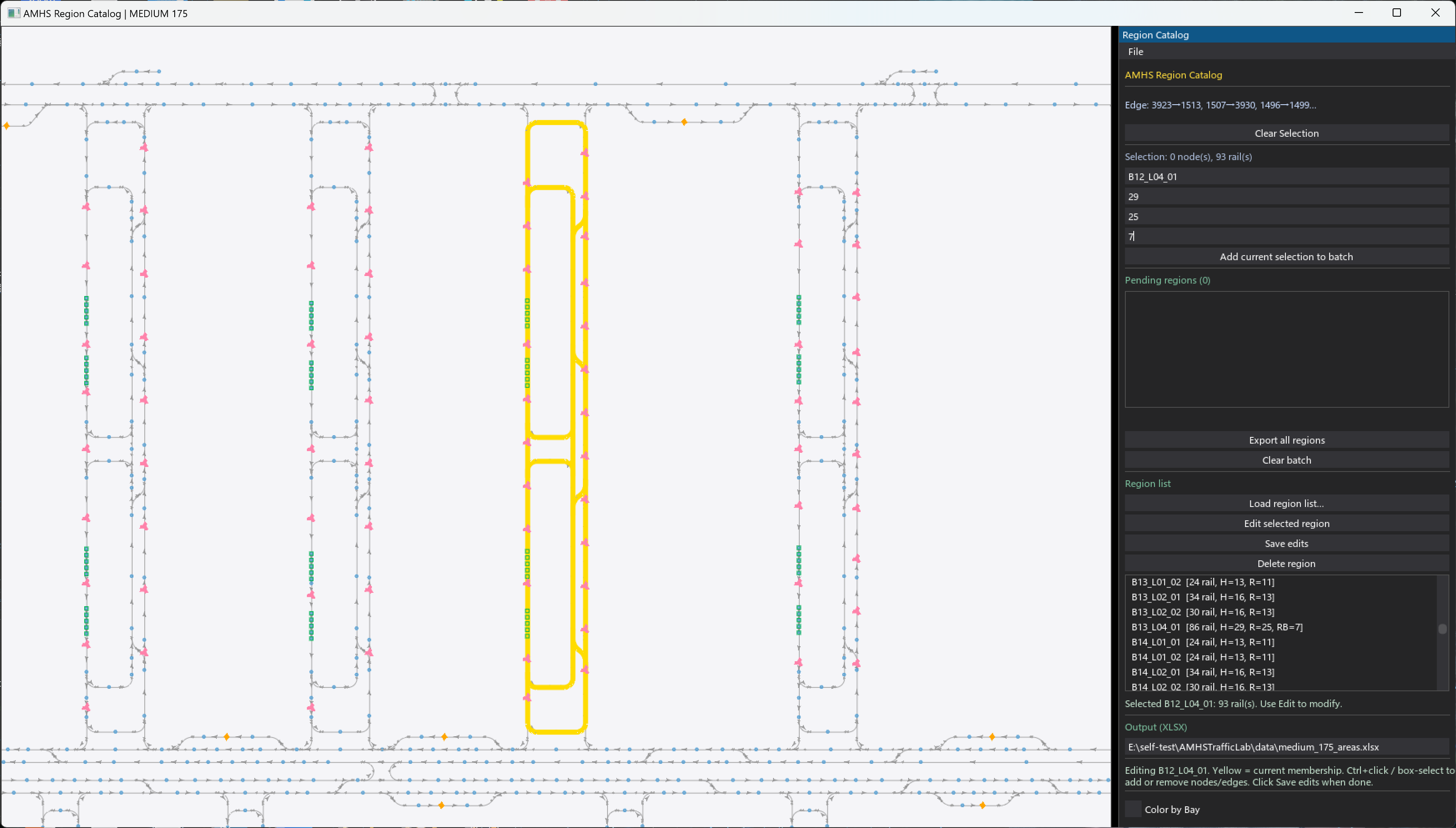}
    \caption{An example of the map editor interface using the MEDIUM 175 layout. Yellow tracks indicate the track members of the selected region, \texttt{B12\_L04\_01}. The side panel displays the region list and configuration fields; the selected region has a water level of 29, a quota threshold of 25, and a target reserve of 7 empty vehicles.}
    \label{fig:app_c_map_editor}
\end{figure}

We provide a map editor for visually editing control regions. Figure~\ref{fig:app_c_map_editor} shows an example of the editor. The editor supports reading in an existing region list (for example, the ones provided in the baseline) and editing, or exporting to a new list. Users select tracks to specify region membership and configure the region identifier, admission water level, quota threshold, and optional rebalance threshold. The editor highlights the member tracks of the selected region and supports overlapping and nested regions.

\FloatBarrier
\subsection{Policy Invocation and Decision Handling}
\label{app:b_invocation}

Route computation is triggered by task execution and can additionally be triggered by user-defined conditions. The platform requests a route when needed for a new task or destination, or when the current route is empty or can no longer be used. These required calls do not wait for a user-defined condition to hold.

A routing policy may also request replanning at node departures through \path{should_replan_at_node(node,oht)}. Before each vehicle-specific routing decision, replanning check, or edge-feedback update, the platform supplies the corresponding read-only vehicle view through \path{set_decision_context(oht)}. Returning the Python value \texttt{True} from \path{should_replan_at_node} requests a new complete route from the current node. It does not bypass route validation, regional admission control, or the vehicle-motion rules. The default implementation returns \texttt{False}.

Learning policies that require observations beyond routing decisions may register a synchronous callback through \path{register_simulation_observer(callback,every_n_frames)}. The callback receives the read-only system state after every specified number of completed frames. With \path{every_n_frames=1}, the benchmark's 30-Hz simulation provides one post-frame observation per completed frame. Policies must copy any values that they intend to retain, because the public objects are live views of the current state.

Additional replanning conditions use one of the following signature templates:

\noindent\begin{minipage}{\linewidth}
\small
\begin{verbatim}
def global_condition(amhs) -> bool:
    ...

def per_oht_condition(amhs, oht) -> bool:
    ...
\end{verbatim}
\end{minipage}

The global condition is checked once at each integer simulation second and must return a Python \texttt{bool}. Each evaluation that returns \texttt{True} produces a new replanning request.

Regional-control conditions use \path{area_condition(amhs) -> bool}. The platform checks this condition each simulation frame (30 Hz at the fixed 1/30-s step). A \texttt{True} result triggers one execution of the regional-control policy; a condition that remains true continues to trigger execution each frame.

\clearpage
\subsection{Minimal Policy Examples}
\label{app:b_examples}

\subsubsection{An Independent Dijkstra Implementation}
\label{app:b_dijkstra_example}

The following example implements Dijkstra's algorithm using a priority queue and public graph queries for directed adjacency and edge weights. The base weights are non-negative track lengths, so the returned path minimizes total distance. The two estimation methods convert distance to time using a common reference speed.

\begingroup
\footnotesize
\begin{verbatim}
from heapq import heappop, heappush
from math import inf, isfinite
from amhslab import RoutingStrategy


class MyDijkstra(RoutingStrategy):
    def __init__(self, ctx, **options):
        super().__init__(ctx, **options)
        self.speed = float(ctx.extra.get("nominal_speed", 4.0))
        if not isfinite(self.speed) or self.speed <= 0:
            raise ValueError("nominal_speed must be finite and positive")

    def _search(self, start, target):
        graph = self.ctx.graph
        if not graph.has_node(start) or not graph.has_node(target):
            return [], inf

        distance, parent = {start: 0.0}, {}
        heap = [(0.0, start)]
        while heap:
            cost, node = heappop(heap)
            if cost != distance[node]:
                continue
            if node == target:
                route = [target]
                while route[-1] != start:
                    route.append(parent[route[-1]])
                return route[::-1], cost

            for next_node in graph.neighbors(node):
                weight = float(
                    graph.edge_attribute(node, next_node, "weight")
                )
                candidate = cost + weight
                if candidate < distance.get(next_node, inf):
                    distance[next_node] = candidate
                    parent[next_node] = node
                    heappush(heap, (candidate, next_node))
        return [], inf

    def compute_route(self, start_node, target_node, max_hops=None):
        return self._search(start_node, target_node)[0]

    def update(self, task_id, dest_nodes, from_node, to_node,
               observed_time, next_node=None, agent_id=None):
        pass

    def estimate_travel_time(self, start_node, end_node):
        return float(self._search(start_node, end_node)[1] / self.speed)

    def estimate_task_time(
        self, current_node, pickup_node, dropoff_node
    ):
        return (self.estimate_travel_time(current_node, pickup_node)
                + self.estimate_travel_time(pickup_node, dropoff_node))
\end{verbatim}
\endgroup

The following code registers the policy name and selects it for a run within the same Python process:
\noindent\begin{minipage}{\linewidth}
\small
\begin{verbatim}
from amhslab import register_routing_strategy, run_simulation

register_routing_strategy("my-dijkstra", MyDijkstra)
result = run_simulation(
    "experiments/base_config.json",
    until=60.0,
    method="my-dijkstra",
)
\end{verbatim}
\end{minipage}

\subsubsection{Node-Level Replanning}
\label{app:b_node_replanning_example}

The preceding shortest-path policy computes a route only when the simulator requires one. The following subclass additionally requests replanning whenever a vehicle departs from a branching node. The simulator then invokes \path{compute_route} with the current node and destination, and validates the returned complete route before installing it.

\noindent\begin{minipage}{\linewidth}
\small
\begin{verbatim}
class ForkReplanningDijkstra(MyDijkstra):
    def __init__(self, ctx, **options):
        super().__init__(ctx, **options)
        self.decision_oht = None

    def set_decision_context(self, oht):
        # One strategy serves the fleet. Each vehicle-specific
        # routing operation replaces this reference.
        self.decision_oht = oht

    def should_replan_at_node(self, node, oht):
        # The comparison returns an exact Python bool.
        return len(self.ctx.graph.neighbors(node)) > 1


register_routing_strategy(
    "fork-replanning-dijkstra",
    ForkReplanningDijkstra,
)
result = run_simulation(
    "experiments/base_config.json",
    until=60.0,
    method="fork-replanning-dijkstra",
)
\end{verbatim}
\end{minipage}

Returning \texttt{False} does not suppress replanning required by the simulator, for example when a route is absent or no longer valid. Conversely, returning \texttt{True} changes only the stored route; it does not directly move the vehicle or change its admission state.

\subsubsection{An Online Learning Routing Policy}
\label{app:b_learning_routing_example}

The example below learns an exponential moving average of traversal time for each directed edge. Route search uses the learned traversal times together with the latest observed edge occupancies. Edge feedback is delivered through \path{update}, whereas the frame observer supplies a copied snapshot of the global traffic state. The example also separates online training from frozen checkpoint evaluation.

\begingroup
\footnotesize
\begin{verbatim}
import json
from heapq import heappop, heappush
from math import inf
from pathlib import Path

from amhslab import (
    RoutingStrategy,
    register_routing_strategy,
    register_simulation_observer,
    run_simulation,
)


frame_state = {"edge_occupancy": {}}


def observe_frame(amhs):
    # Copy scalars. Public objects provide a live view.
    frame_state["edge_occupancy"] = {
        (path.start_node.id, path.end_node.id):
            int(path.current_occupancy)
        for path in amhs.rail_paths
    }


class OnlineTravelTimeRouter(RoutingStrategy):
    training = True
    checkpoint = None
    last_instance = None

    def __init__(self, ctx):
        super().__init__(ctx)
        self.alpha = float(ctx.alpha)
        self.nominal_speed = 4.0
        self.occupancy_penalty = 0.5
        self.edge_time = {}
        self.decision_oht = None

        if self.checkpoint is not None:
            self.load_checkpoint(self.checkpoint)
        type(self).last_instance = self

    def set_decision_context(self, oht):
        self.decision_oht = oht

    def should_replan_at_node(self, node, oht):
        return len(self.ctx.graph.neighbors(node)) > 1

    def _edge_cost(self, node, next_node):
        distance = float(
            self.ctx.graph.edge_attribute(node, next_node, "weight")
        )
        free_flow_time = distance / self.nominal_speed
        travel_time = self.edge_time.get(
            (node, next_node), free_flow_time
        )
        occupancy = frame_state["edge_occupancy"].get(
            (node, next_node), 0
        )
        return travel_time + self.occupancy_penalty * occupancy

    def _search(self, start, target):
        if start == target:
            return [start], 0.0

        distance, parent = {start: 0.0}, {}
        heap = [(0.0, start)]
        while heap:
            cost, node = heappop(heap)
            if cost != distance[node]:
                continue
            if node == target:
                route = [target]
                while route[-1] != start:
                    route.append(parent[route[-1]])
                return route[::-1], cost

            for next_node in self.ctx.graph.neighbors(node):
                candidate = cost + self._edge_cost(node, next_node)
                if candidate < distance.get(next_node, inf):
                    distance[next_node] = candidate
                    parent[next_node] = node
                    heappush(heap, (candidate, next_node))
        return [], inf

    def compute_route(self, start_node, target_node, max_hops=None):
        return self._search(start_node, target_node)[0]

    def update(self, task_id, dest_nodes, from_node, to_node,
               observed_time, next_node=None, agent_id=None):
        if not self.training:
            return
        key = (from_node, to_node)
        observation = float(observed_time)
        previous = self.edge_time.get(key, observation)
        self.edge_time[key] = (
            (1.0 - self.alpha) * previous
            + self.alpha * observation
        )

    def estimate_travel_time(self, start_node, end_node):
        return float(self._search(start_node, end_node)[1])

    def estimate_task_time(
        self, current_node, pickup_node, dropoff_node
    ):
        return float(
            self.estimate_travel_time(current_node, pickup_node)
            + self.estimate_travel_time(pickup_node, dropoff_node)
        )

    def save_checkpoint(self, path):
        records = [
            [start, end, value]
            for (start, end), value in sorted(self.edge_time.items())
        ]
        Path(path).write_text(json.dumps(records), encoding="utf-8")

    def load_checkpoint(self, path):
        records = json.loads(Path(path).read_text(encoding="utf-8"))
        self.edge_time = {
            (start, end): float(value)
            for start, end, value in records
        }
\end{verbatim}
\endgroup

Training and frozen evaluation use distinct registered policy names. The observer must be registered in the same Python process as \path{run_simulation}; its registration is removed after each run.

\begingroup
\small
\begin{verbatim}
def run_with_observer(method):
    frame_state["edge_occupancy"] = {}
    unsubscribe = register_simulation_observer(
        observe_frame,
        every_n_frames=1,
    )
    try:
        return run_simulation(
            "experiments/base_config.json",
            until=600.0,
            method=method,
        )
    finally:
        unsubscribe()


register_routing_strategy(
    "online-travel-time-train",
    OnlineTravelTimeRouter,
)
run_with_observer("online-travel-time-train")
OnlineTravelTimeRouter.last_instance.save_checkpoint(
    "online-travel-time.json"
)


class FrozenOnlineTravelTimeRouter(OnlineTravelTimeRouter):
    training = False
    checkpoint = "online-travel-time.json"


register_routing_strategy(
    "online-travel-time-eval",
    FrozenOnlineTravelTimeRouter,
)
run_with_observer("online-travel-time-eval")
\end{verbatim}
\endgroup

The checkpoint contains only algorithm-owned parameters. During frozen evaluation, edge-feedback calls are still delivered, but the policy does not update its learned values. The observer is read-only and cannot directly change vehicle, task, or network state.

\clearpage
\subsubsection{Regional Admission and Empty-Vehicle Rebalancing}
\label{app:b_area_example}

The regional policy below uses a simple high/low-water rule: it suspends new entry grants when occupancy reaches the high threshold, restores automatic admission when occupancy falls below the low threshold, and retains the existing control state between the thresholds. The rebalancing scheme computes each region's net demand by subtracting the observed number of candidate idle vehicles from its target reserve.

\begingroup
\small
\begin{verbatim}
from amhslab import (
    AdmissionMode, AreaControlPolicy, RebalanceCountScheme,
)


class IdleStockScheme(RebalanceCountScheme):
    def compute(self, amhs):
        counts = {}
        for area in amhs.rebalance_areas:
            idle_count = sum(
                oht.status == "IDLE"
                and oht.current_task is None
                and oht.preassigned_task is None
                and oht.target_node is None
                and not oht.waiting
                for oht in area.members
            )
            counts[area] = int(area.rebalance_stock) - idle_count
        return counts


class WaterLevelPolicy(AreaControlPolicy):
    def execute(self, amhs, rebalance_scheme):
        for area in amhs.areas:
            if not area.controllable:
                continue
            if area.occupancy >= area.high_water:
                amhs.set_admission(area, AdmissionMode.HOLD_NEW_ENTRIES)
            elif area.occupancy < area.low_water:
                amhs.clear_admission_override(area)
        amhs.request_rebalance(rebalance_scheme.compute(amhs))


def area_condition(amhs):
    return True
\end{verbatim}
\endgroup

\FloatBarrier

\clearpage
\section{Scenario Descriptions and Construction Guide}
\label{app:environment}

The benchmark builds on transport between process areas, reentrant processing, and local material handling in wafer manufacturing. It comprises seven evaluation scenarios across three layout families: SMALL, MID, and LARGE. The families represent different transport demand structures through their process routes and route proportions. Scenarios within a family share track topology and route configuration, with fleet size and total demand defining different operating conditions.

\subsection{Scenario Components}
\label{app_c_inputs}

Each scenario is defined by map information, a workload matrix, and region definitions. Map information describes the transport network and service locations, the workload matrix describes transport demand between bays, and region definitions describe local control regions and their configurations.

\paragraph{Map information.}
Map information comprises control nodes, tracks, bays, and service locations. Control nodes specify spatial coordinates and node types, while directed tracks specify connections between nodes and track lengths. Equipment, buffer, and storage locations are associated with control nodes and organized by bay. Together, these data determine network topology, geometric layout, and the distribution of service locations.

\paragraph{Workload matrix.}
Process routes and their proportions determine the relative numbers of transfers. Associating processing stages with hosting bays gives origin--destination demand, and production volume determines demand rates. The workload matrix uses bays in the map as origin and destination units. Each entry gives the nominal transport demand from one bay to another in moves/h. The matrix includes both intra-bay and inter-bay demand, describing total workload and its spatial distribution. In the current scenarios, it is represented by origin-bay, destination-bay, and demand-rate records in \texttt{FromToTable}. Sections~\ref{app_c_workload} and~\ref{app_c_production} describe the associated process flows, workload construction, and wafer-volume conversion.

\paragraph{Region definitions.}
Region definitions specify local regions through track and node membership, together with region hierarchy, upper and lower water levels, and empty-vehicle target reserves. Regions may be nested or overlapping. Their members reference tracks and nodes in the map, linking regional configurations to the network topology.

The three components are linked through node, track, and bay identifiers; Sections~\ref{app_c_schema} and~\ref{app_c_regions} specify the fields and relationships. When extending a scenario, these relationships should be checked after changes to the layout, workload, or regional configuration.

\subsection{Data Representation of Scenario Elements}
\label{app_c_schema}

Map information is organized into four worksheets describing control nodes, directed tracks, service locations, and bay definitions. A fifth worksheet specifies the workload matrix. The following tables present each worksheet separately using consistent English field names.

\subsubsection{Control Nodes: \texttt{ControlNode}}

The \texttt{ControlNode} worksheet records network nodes, their coordinates, and node attributes (Table~\ref{tab:app_c_controlnode_fields}).

\begin{table}[htbp]
    \centering
    \caption{Fields of the \texttt{ControlNode} worksheet.}
    \label{tab:app_c_controlnode_fields}
    \small
    \setlength{\tabcolsep}{4pt}
    \renewcommand{\arraystretch}{1.15}
    \begin{tabular}{@{}>{\raggedright\arraybackslash}p{0.24\linewidth}>{\raggedright\arraybackslash}p{0.72\linewidth}@{}}
        \toprule
        Field & Meaning \\
        \midrule
        \texttt{id} & Control-node identifier. \\
        \texttt{type} & Node category. \\
        \texttt{x}, \texttt{y} & Spatial coordinates (mm). \\
        \texttt{IsParking} & Parking-point attribute. \\
        \bottomrule
    \end{tabular}
\end{table}

\FloatBarrier

\subsubsection{Directed Tracks: \texttt{Rail}}

The \texttt{Rail} worksheet records directed connections between control nodes, together with track categories, bay membership, and lengths (Table~\ref{tab:app_c_rail_fields}).

\begin{table}[htbp]
    \centering
    \caption{Fields of the \texttt{Rail} worksheet.}
    \label{tab:app_c_rail_fields}
    \small
    \setlength{\tabcolsep}{4pt}
    \renewcommand{\arraystretch}{1.15}
    \begin{tabular}{@{}>{\raggedright\arraybackslash}p{0.24\linewidth}>{\raggedright\arraybackslash}p{0.72\linewidth}@{}}
        \toprule
        Field & Meaning \\
        \midrule
        \texttt{id} & Directed-track identifier. \\
        \texttt{Type} & Track category. \\
        \path{start_node} & Start node; references \texttt{ControlNode.id}. \\
        \path{end_node} & End node; references \texttt{ControlNode.id}. \\
        \texttt{BayCode} & Bay containing the track. \\
        \texttt{Length} & Track length (mm). \\
        \bottomrule
    \end{tabular}
\end{table}

\FloatBarrier

\subsubsection{Service Locations: \texttt{map\_station\_data}}

The \path{map_station_data} worksheet associates equipment, buffer, and storage locations with control nodes (Table~\ref{tab:app_c_station_fields}). Multiple service-location records can reference the same control node, so service locations and control nodes are counted separately.

\begin{table}[htbp]
    \centering
    \caption{Fields of the \texttt{map\_station\_data} worksheet.}
    \label{tab:app_c_station_fields}
    \small
    \setlength{\tabcolsep}{4pt}
    \renewcommand{\arraystretch}{1.15}
    \begin{tabular}{@{}>{\raggedright\arraybackslash}p{0.24\linewidth}>{\raggedright\arraybackslash}p{0.72\linewidth}@{}}
        \toprule
        Field & Meaning \\
        \midrule
        \texttt{StationCode} & Service-location identifier. \\
        \texttt{PointCode} & Associated node; references \texttt{ControlNode.id}. \\
        \texttt{BayCode} & Bay annotation of the service location. \\
        \texttt{Type} & Location category: equipment (EQ), overhead buffer (OHB), or stocker (STK). \\
        \bottomrule
    \end{tabular}
\end{table}

\FloatBarrier

\subsubsection{Bay Definitions: \texttt{Bay\_Definitions}}

The \path{Bay_Definitions} worksheet identifies Bays and their categories (Table~\ref{tab:app_c_bay_fields}). These definitions and track-level Bay identifiers jointly determine Bay membership of control nodes.

\begin{table}[htbp]
    \centering
    \caption{Fields of the \texttt{Bay\_Definitions} worksheet.}
    \label{tab:app_c_bay_fields}
    \small
    \setlength{\tabcolsep}{4pt}
    \renewcommand{\arraystretch}{1.15}
    \begin{tabular}{@{}>{\raggedright\arraybackslash}p{0.24\linewidth}>{\raggedright\arraybackslash}p{0.72\linewidth}@{}}
        \toprule
        Field & Meaning \\
        \midrule
        \texttt{BayCode} & Bay identifier. \\
        \texttt{BayType} & Bay category: \texttt{INTRABAY} or \texttt{INTERBAY}. \\
        \bottomrule
    \end{tabular}
\end{table}

\FloatBarrier

\subsubsection{Workload Matrix: \texttt{FromToTable}}

The \texttt{FromToTable} worksheet specifies the workload of each scenario. Each row records one origin--destination bay pair and its nominal transport demand rate (Table~\ref{tab:app_c_fromto_fields}). Bay identifiers in this matrix must be consistent with those in the map.

\begin{table}[htbp]
    \centering
    \caption{Fields of the \texttt{FromToTable} worksheet.}
    \label{tab:app_c_fromto_fields}
    \small
    \setlength{\tabcolsep}{4pt}
    \renewcommand{\arraystretch}{1.15}
    \begin{tabular}{@{}>{\raggedright\arraybackslash}p{0.24\linewidth}>{\raggedright\arraybackslash}p{0.72\linewidth}@{}}
        \toprule
        Field & Meaning \\
        \midrule
        \texttt{FromBay} & Origin Bay; references a bay identifier in the map. \\
        \texttt{ToBay} & Destination Bay; references a bay identifier in the map. \\
        \texttt{TaskArrive} & Nominal transport demand for this bay pair (moves/h). \\
        \bottomrule
    \end{tabular}
\end{table}

Records with identical \texttt{FromBay} and \texttt{ToBay} values represent intra-bay demand; other records represent inter-bay demand. Total workload and both fractions are computed by summing \texttt{TaskArrive}.

\FloatBarrier

\subsection{Region Definition and Water-Level Configuration}
\label{app_c_regions}

Regional configuration comprises region attributes and their membership in the transport network. The \texttt{Areas} worksheet records region attributes, while \texttt{AreaTracks} and \texttt{AreaNodes} associate regions with tracks and nodes, respectively. At least one membership worksheet is required.

\subsubsection{Region Attributes: \texttt{Areas}}

The \texttt{Areas} worksheet defines each region's hierarchy, water levels, and empty-vehicle reserve (Table~\ref{tab:app_c_areas_fields}).

\begin{table}[htbp]
    \centering
    \caption{Fields of the \texttt{Areas} worksheet.}
    \label{tab:app_c_areas_fields}
    \small
    \setlength{\tabcolsep}{4pt}
    \renewcommand{\arraystretch}{1.15}
    \begin{tabular}{@{}>{\raggedright\arraybackslash}p{0.24\linewidth}>{\raggedright\arraybackslash}p{0.72\linewidth}@{}}
        \toprule
        Field & Meaning \\
        \midrule
        \texttt{AreaID} & Region identifier, referenced by the membership worksheets. \\
        \texttt{Enabled} & Whether the region is enabled. \\
        \texttt{Layer} & Region hierarchy level. \\
        \texttt{WaterLevel} & Configured upper water level (vehicles). \\
        \texttt{ReopenLevel} & Configured lower water level (vehicles). \\
        \texttt{RebalanceStock} & Target reserve of empty vehicles, used when regional rebalancing is enabled. \\
        \bottomrule
    \end{tabular}
\end{table}

Enabled regions require both water levels, with the lower value no greater than the upper one. A blank reserve excludes a region from the rebalancing target set; an explicit zero specifies a target reserve of zero empty vehicles. Regions may be nested or overlapping, and water levels and reserves are recorded separately for each region. Section~\ref{app_c_topology} reports enabled-region counts, water-level ranges, and configured reserves.

\FloatBarrier

\subsubsection{Track Membership: \texttt{AreaTracks}}

Each row in \texttt{AreaTracks} associates a region with a member track in the map (Table~\ref{tab:app_c_areatracks_fields}).

\begin{table}[htbp]
    \centering
    \caption{Fields of the \texttt{AreaTracks} worksheet.}
    \label{tab:app_c_areatracks_fields}
    \small
    \setlength{\tabcolsep}{4pt}
    \renewcommand{\arraystretch}{1.15}
    \begin{tabular}{@{}>{\raggedright\arraybackslash}p{0.24\linewidth}>{\raggedright\arraybackslash}p{0.72\linewidth}@{}}
        \toprule
        Field & Meaning \\
        \midrule
        \texttt{AreaID} & Region; references \texttt{Areas.AreaID}. \\
        \texttt{RailID} & Member track; references \texttt{Rail.id}. \\
        \bottomrule
    \end{tabular}
\end{table}

\FloatBarrier

\subsubsection{Node Membership: \texttt{AreaNodes}}

Each row in \texttt{AreaNodes} associates a region with a member control node in the map (Table~\ref{tab:app_c_areanodes_fields}).

\begin{table}[htbp]
    \centering
    \caption{Fields of the \texttt{AreaNodes} worksheet.}
    \label{tab:app_c_areanodes_fields}
    \small
    \setlength{\tabcolsep}{4pt}
    \renewcommand{\arraystretch}{1.15}
    \begin{tabular}{@{}>{\raggedright\arraybackslash}p{0.24\linewidth}>{\raggedright\arraybackslash}p{0.72\linewidth}@{}}
        \toprule
        Field & Meaning \\
        \midrule
        \texttt{AreaID} & Region; references \texttt{Areas.AreaID}. \\
        \texttt{NodeID} & Member node; references \texttt{ControlNode.id}. \\
        \bottomrule
    \end{tabular}
\end{table}

\FloatBarrier

\subsection{Process Flows and Workload Construction}
\label{app_c_workload}

All three layout families use the same workload construction: specify process routes, assign a proportion to each route, distribute its processing stages across the bays that host them, and aggregate transfers between successive stages into a From--To matrix. Each family's workload composition is specified by its route set and route proportions.

\subsubsection{Process Routes}

A process route describes successive transfers between processing stages. Routes include transfers between process areas, reentry into previously visited areas, and local equipment--buffer circulation. Routes can be concatenated or repeated during production, with every transport leg contributing to the workload.

\paragraph{SMALL.}
SMALL represents transfers between deposition, photolithography, cleaning, and implantation. Its routes identify individual process units, including three representative routes:
\begin{itemize}
\item $S_1$: PVD\_2 $\to$ PVD\_PTCH $\to$ PTCH\_2 $\to$ PTCH\_PHOTO $\to$ PHOTO\_2 $\to$ PHOTO\_CVD $\to$ CVD\_1 $\to$ DIFFCLEAN\_3\_SINGLE $\to$ DIFFCLEAN\_IMPT $\to$ IMPT\_1 $\to$ PVD\_2;
\item $S_2$: PVD\_1 $\to$ IMPT\_1 $\to$ PVD\_OUT $\to$ PVD\_1;
\item $S_3$: PHOTO\_2 $\to$ PHOTO\_CVD $\to$ CVD\_1 $\to$ DIFFCLEAN\_4 $\to$ PHOTO\_2.
\end{itemize}
The complete route mixture also includes return trips between process units, transfer segments connecting processing stages, and local circulation within individual units.

\paragraph{MID and LARGE.}
MID and LARGE cover wet processing (WET), diffusion and thermal treatment (DF), thin-film deposition (TF), photolithography (PHOTO), etching (ETCH), and chemical mechanical planarization (CMP). They use four cross-process routes:
\begin{itemize}
    \item $R_1$: {WET} $\to$ {DF} $\to$ {WET};
    \item $R_2$: {WET} $\to$ {TF} $\to$ {PHOTO} $\to$ {ETCH} $\to$ {WET};
    \item $R_3$: {WET} $\to$ {TF} $\to$ {CMP} $\to$ {WET};
    \item $R_4$: {WET} $\to$ {PHOTO} $\to$ {ETCH} $\to$ {WET}.
\end{itemize}
These routes capture transfers associated with thermal treatment, deposition and pattern transfer, deposition and planarization, and photolithography and etching, respectively. Each process category also has a local equipment $\to$ buffer $\to$ equipment route. MID and LARGE use different route proportions to describe the relative intensity of these process connections and local circulation.

\subsubsection{Route Proportions}

Let $\mathcal R$ denote the route set, $q_r$ the proportion of route occurrences assigned to route $r$, and $\ell_r$ its number of transport legs. The proportions satisfy
\[
q_r\geq 0,\qquad \sum_{r\in\mathcal R}q_r=1,
\qquad \bar{\ell}=\sum_{r\in\mathcal R}q_r\ell_r.
\]
Route $r$ therefore contributes a fraction $q_r\ell_r/\bar{\ell}$ of all moves, accounting for both its frequency and its length.

\begin{table}[htbp]
    \centering
    \caption{Route proportions in SMALL. Grouped rows sum the proportions of their constituent routes.}
    \label{tab:app_c_small_routes}
    \small
    \setlength{\tabcolsep}{4pt}
    \renewcommand{\arraystretch}{1.15}
    \begin{tabular}{@{}p{0.58\linewidth}rr@{}}
        \toprule
        Route or route group & Routes & Proportion \\
        \midrule
        $S_1$: deposition, lithography, cleaning, and implantation cycle & 1 & 1.404855\% \\
        $S_2$: deposition and implantation branch & 1 & 1.709812\% \\
        $S_3$: lithography, deposition, and cleaning reentry & 1 & 1.154723\% \\
        Other closed routes between process units & 53 & 70.705340\% \\
        Local circulation within process units & 14 & 24.997858\% \\
        Transfer segments between processes & 12 & 0.027412\% \\
        \bottomrule
    \end{tabular}
\end{table}

The complete SMALL configuration contains 82 routes, with a mean of 2.467063 transport legs per route occurrence. The accompanying route configuration specifies every process-unit sequence and its precise proportion. Weighting by route length gives 20.265278\% intra-bay moves and 79.734722\% inter-bay moves.

\begin{table}[htbp]
    \centering
    \caption{Route proportions in MID and LARGE. Each local route contains two transport legs.}
    \label{tab:app_c_mid_large_routes}
    \small
    \setlength{\tabcolsep}{3pt}
    \renewcommand{\arraystretch}{1.15}
    \begin{tabular}{@{}p{0.52\linewidth}rrr@{}}
        \toprule
        Route & Legs $\ell_r$ & MID $q_r$ & LARGE $q_r$ \\
        \midrule
        $R_1$: WET $\to$ DF $\to$ WET & 2 & $1/18$ & $1/18$ \\
        $R_2$: WET $\to$ TF $\to$ PHOTO $\to$ ETCH $\to$ WET & 4 & $1/18$ & $1/18$ \\
        $R_3$: WET $\to$ TF $\to$ CMP $\to$ WET & 3 & $1/18$ & $1/18$ \\
        $R_4$: WET $\to$ PHOTO $\to$ ETCH $\to$ WET & 3 & $1/18$ & $1/18$ \\
        WET local circulation & 2 & $28/108$ & $504/4779$ \\
        DF local circulation & 2 & $7/108$ & $294/4779$ \\
        TF local circulation & 2 & $14/108$ & $770/4779$ \\
        PHOTO local circulation & 2 & $14/108$ & $1015/4779$ \\
        ETCH local circulation & 2 & $14/108$ & $889/4779$ \\
        CMP local circulation & 2 & $7/108$ & $245/4779$ \\
        \bottomrule
    \end{tabular}
\end{table}

Both MID and LARGE have $\bar{\ell}=20/9$. The four cross-process routes contribute 30\% of all moves, and the six local routes contribute 70\%. The distribution of local circulation among processes follows their respective route proportions.

\subsubsection{Bay Allocation and the From--To Matrix}

Processing stages are associated with hosting bays through allocation groups. Let $\mathcal B_u$ denote the bay set for allocation group $u$, and let $e_i$ be the equipment-location count in bay $i$. Its allocation weight is
\[
a_{ui}=\frac{e_i}{\sum_{j\in\mathcal B_u}e_j},
\qquad i\in\mathcal B_u.
\]
Equipment counts are obtained from EQ records in \path{map_station_data}. A stage assigned to a specific process unit has a singleton bay set and weight one. A stage hosted by multiple bays is expanded using these weights. Stages in the same allocation group share one bay within a route; local processing and buffer stages belong to the same group. Table~\ref{tab:app_c_process_bays} lists the hosting sets for MID and LARGE; individual process units in SMALL routes map to their configured bays.

\begin{table}[htbp]
    \centering
    \caption{Process categories and hosting bays in MID and LARGE.}
    \label{tab:app_c_process_bays}
    \small
    \setlength{\tabcolsep}{4pt}
    \renewcommand{\arraystretch}{1.15}
    \begin{tabular}{@{}p{0.12\linewidth}p{0.40\linewidth}p{0.40\linewidth}@{}}
        \toprule
        Process & MID & LARGE \\
        \midrule
        WET & B06, B07, B12, B13, B23, B29, B30, B36 & B12, B13, B29, B30 \\
        DF & B17, B24 & B10, B31 \\
        TF & B14, B18, B26, B31 & B08, B11, B16, B25, B32, B35 \\
        PHOTO & B10, B11, B27, B28, B33 & B07, B15, B18, B23, B26, B33, B36 \\
        ETCH & B09, B15, B32, B34 & B06, B14, B17, B24, B27, B34 \\
        CMP & B08, B16, B25 & B09, B28 \\
        \bottomrule
    \end{tabular}
\end{table}

Let $A_{ij}^{(r)}$ be the weighted number of $i\to j$ moves contributed by route $r$ after bay allocation, so that $\sum_{i,j}A_{ij}^{(r)}=\ell_r$. Transfers between distinct allocation groups are allocated by the product of origin and destination bay weights; local circulation within one bay contributes to the corresponding diagonal entry. For total demand $\Lambda$, the final matrix is
\[
\lambda_{ij}
=\frac{\Lambda}{\bar{\ell}}
\sum_{r\in\mathcal R}q_r A_{ij}^{(r)},
\qquad
\sum_{i,j}\lambda_{ij}=\Lambda.
\]
All three layout families use this expression. The SMALL, MID, and LARGE route mixtures cover 18, 26, and 27 demand bays, yielding 87, 238, and 223 positive-demand bay pairs, respectively. Substituting each scenario's total demand and storing $\lambda_{ij}$ in \texttt{TaskArrive} of \texttt{FromToTable} gives the scenario workload.

\subsection{Equivalent Production Scale}
\label{app_c_production}

Production volume determines how often the route mixture repeats. Across all seven scenarios, we use 25 wafers per lot, 720 hours per month, and an average of 1,000 moves per lot as the production-scale conversion convention. For $m$ average moves per lot, route $r$ occurs $m q_r/\bar{\ell}$ times per lot on average. Weighting these occurrences by route length gives $m$ moves, linking route proportions, per-lot handling, and monthly wafer starts.

For $w$ wafers/lot, $m$ moves/lot, $H$ hours/month, and total transport demand $\Lambda$ in moves/h,
\[
\Lambda=\frac{Q_{\mathrm{eq}}}{wH}\,m,
\qquad
Q_{\mathrm{eq}}=\frac{\Lambda wH}{m},
\]
where $Q_{\mathrm{eq}}$ is measured in wafers/month. Substituting $w=25$, $m=1000$, and $H=720$ gives $Q_{\mathrm{eq}}=18\Lambda$.

\begin{table}[htbp]
    \centering
    \caption{Transport demand and equivalent monthly wafer starts.}
    \label{tab:app_c_production}
    \small
    \begin{tabular}{lrr}
        \toprule
        Scenario & Demand (moves/h) & Equivalent wafer starts (wafers/month) \\
        \midrule
        SMALL 100 & 2,400 & 43,200 \\
        SMALL 150 & 3,120 & 56,160 \\
        MID 175 & 4,850 & 87,300 \\
        MID 200 & 5,350 & 96,300 \\
        MID 225 & 6,100 & 109,800 \\
        LARGE 275 & 6,850 & 123,300 \\
        LARGE 300 & 7,350 & 132,300 \\
        \bottomrule
    \end{tabular}
\end{table}

\subsection{Scenario Statistics}
\label{app_c_topology}

\begin{figure}[htbp]
    \centering
    \includegraphics[width=\linewidth]{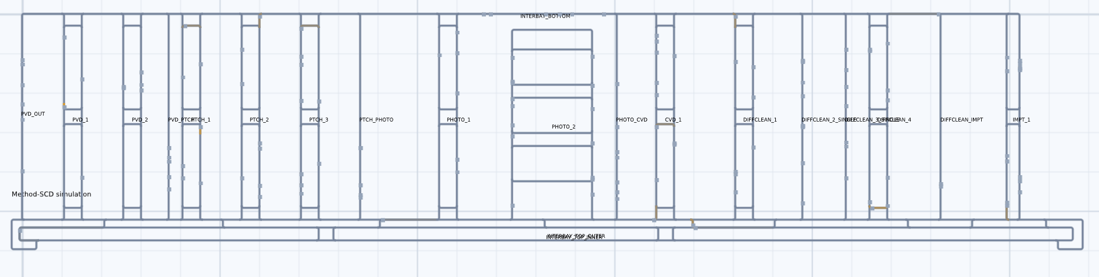}
    \par\smallskip
    {\small (a) SMALL\par}
    \medskip
    \includegraphics[width=\linewidth]{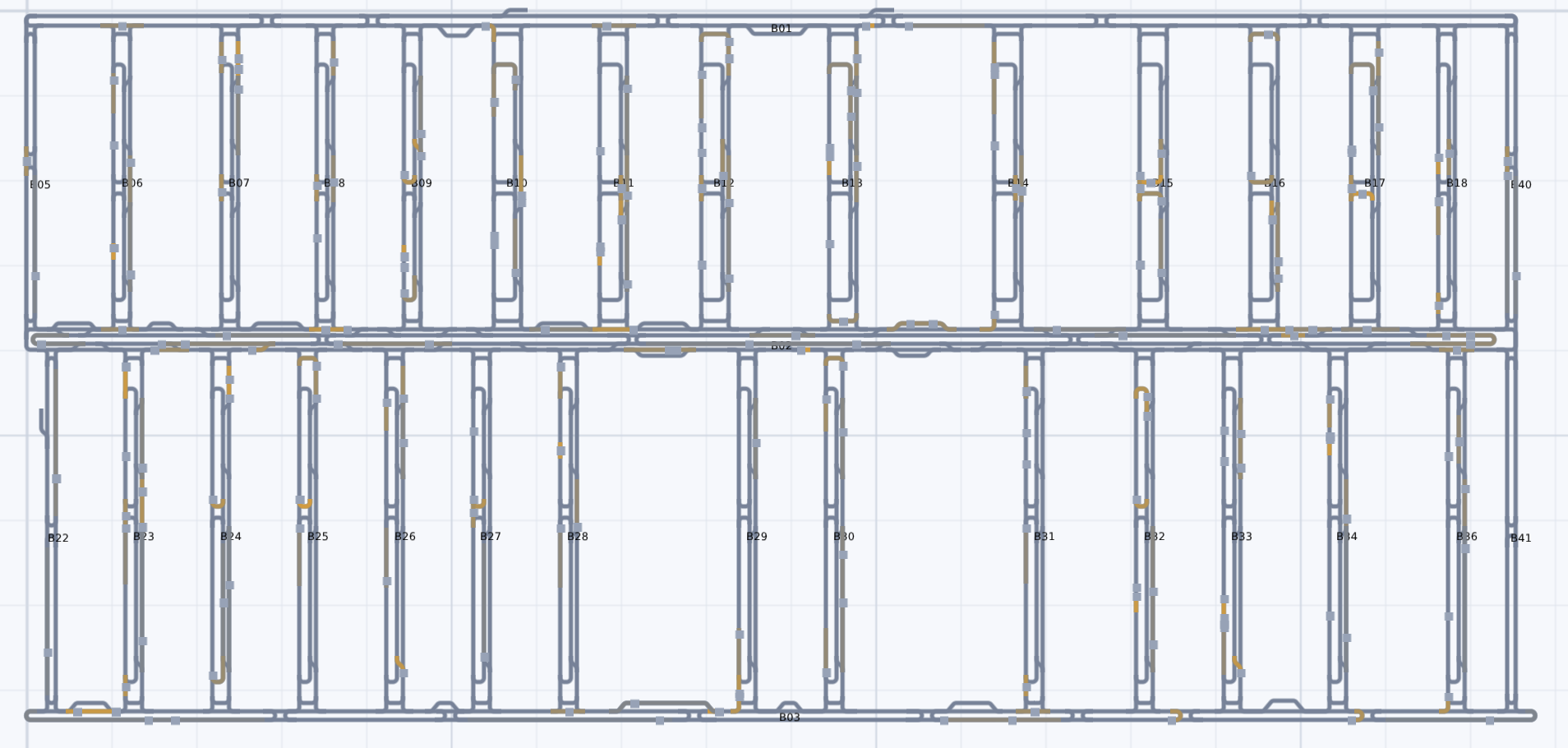}
    \par\smallskip
    {\small (b) MID\par}
    \medskip
    \includegraphics[width=\linewidth]{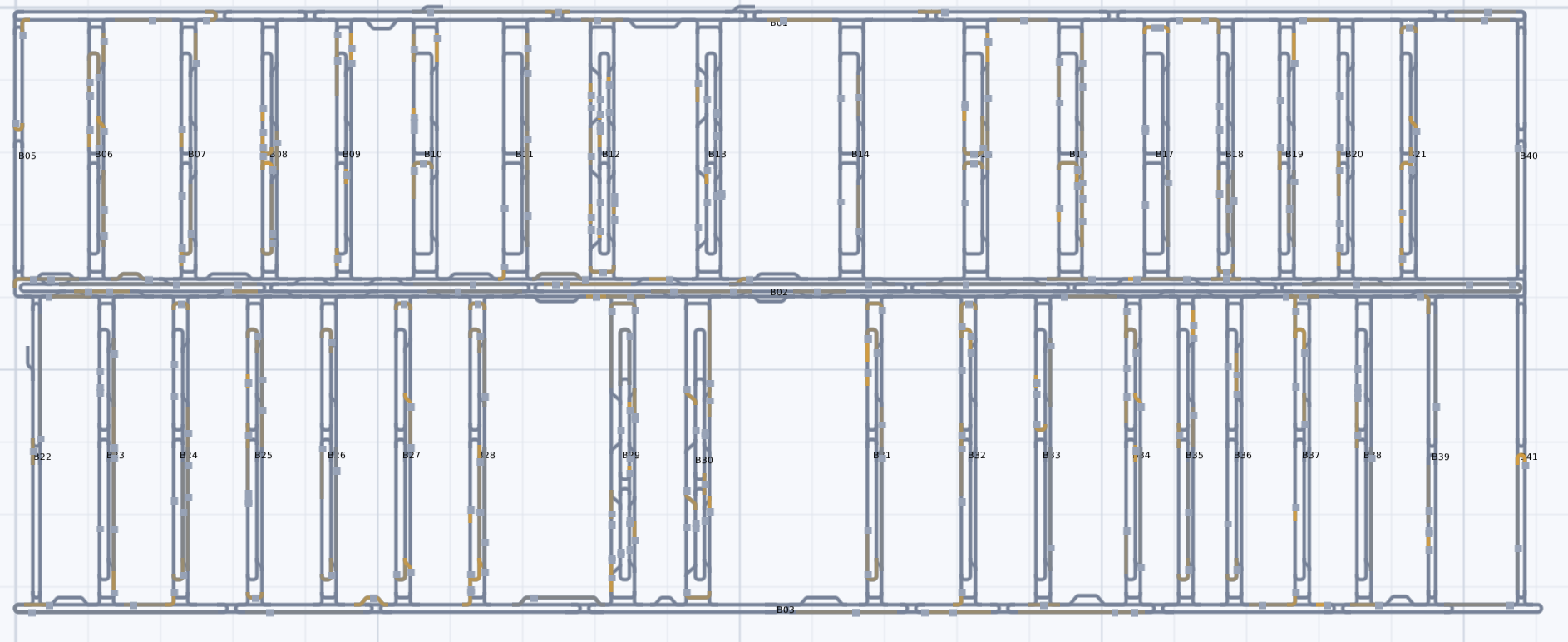}
    \par\smallskip
    {\small (c) LARGE\par}
    \caption{Track layouts of the three benchmark families, shown in the simulator: (a) SMALL, (b) MID, and (c) LARGE. Bay labels identify the process areas and transport corridors.}
    \label{fig:app_c_layouts}
\end{figure}

Figure~\ref{fig:app_c_layouts} shows the track layouts of the SMALL, MID, and LARGE families. Scenarios within each family share the same layout.

\FloatBarrier

\subsubsection{Topology and Service Locations}

\begin{table}[htbp]
    \centering
    \caption{Static structural statistics of the three layout families.}
    \label{tab:app_c_topology}
    \footnotesize
    \setlength{\tabcolsep}{3pt}
    \renewcommand{\arraystretch}{1.15}
    \begin{tabular}{@{}>{\raggedright\arraybackslash}p{0.10\linewidth}>{\raggedleft\arraybackslash}p{0.10\linewidth}>{\raggedleft\arraybackslash}p{0.11\linewidth}>{\raggedleft\arraybackslash}p{0.15\linewidth}>{\raggedleft\arraybackslash}p{0.07\linewidth}>{\raggedleft\arraybackslash}p{0.14\linewidth}>{\raggedright\arraybackslash}p{0.23\linewidth}@{}}
        \toprule
        Family & Control nodes & Directed tracks & Total track length (m) & Bays & Service-location records & Equipment EQ / buffer OHB / storage STK \\
        \midrule
        SMALL & 3,334 & 3,419 & 3,012.289 & 21 & 3,239 & 314 / 2,925 / 0 \\
        MID & 2,782 & 3,174 & 5,755.836 & 33 & 1,586 & 532 / 1,038 / 16 \\
        LARGE & 3,522 & 4,014 & 7,114.642 & 40 & 2,246 & 531 / 1,698 / 17 \\
        \bottomrule
    \end{tabular}
\end{table}

Total track length is the sum of directed-track lengths in \texttt{Rail}, converted from mm to m. Service locations are counted as valid records; multiple records can reference the same control node. Scenarios in a family share this static structure.

\subsubsection{Demand Structure and Spatial Load}
\label{app_c_demand}

\begin{table}[htbp]
    \centering
    \caption{Normalized demand structure of each layout family.}
    \label{tab:app_c_demand}
    \small
    \setlength{\tabcolsep}{4pt}
    \renewcommand{\arraystretch}{1.15}
    \begin{tabular}{@{}>{\raggedright\arraybackslash}p{0.15\linewidth}>{\raggedleft\arraybackslash}p{0.29\linewidth}>{\raggedleft\arraybackslash}p{0.24\linewidth}>{\raggedleft\arraybackslash}p{0.24\linewidth}@{}}
        \toprule
        Family & Bay pairs with positive rates & Intra-bay task fraction & Inter-Bay task fraction \\
        \midrule
        SMALL & 87 & 20.27\% & 79.73\% \\
        MID & 238 & 70.00\% & 30.00\% \\
        LARGE & 223 & 70.00\% & 30.00\% \\
        \bottomrule
    \end{tabular}
\end{table}

Demand fractions are computed by summing bay-pair rates in \texttt{FromToTable}.
Fleet density is fleet size divided by total track length in km; nominal demand per vehicle is total transport demand divided by fleet size.

\begin{table}[htbp]
    \centering
    \caption{Fleet density and nominal task intensity.}
    \label{tab:app_c_density}
    \small
    \renewcommand{\arraystretch}{1.12}
    \begin{tabular}{lrr}
        \toprule
        Scenario & \makecell[r]{Fleet density\\(vehicles/km)} & \makecell[r]{Nominal task intensity\\(tasks/vehicle/h)} \\
        \midrule
        SMALL 100 & 33.20 & 24.00 \\
        SMALL 150 & 49.80 & 20.80 \\
        MID 175 & 30.40 & 27.71 \\
        MID 200 & 34.75 & 26.75 \\
        MID 225 & 39.09 & 27.11 \\
        LARGE 275 & 38.65 & 24.91 \\
        LARGE 300 & 42.17 & 24.50 \\
        \bottomrule
    \end{tabular}
\end{table}

\subsubsection{Water-Level Region Statistics}

The SMALL, MID, and LARGE scenarios contain 56, 186, and 224 enabled regions, respectively. Table~\ref{tab:app_c_regions} summarizes their configured water-level ranges and reserves.

\begin{table}[htbp]
    \centering
    \caption{Configured water-level ranges and reserves for each scenario. Water levels and reserves are measured in numbers of vehicles.}
    \label{tab:app_c_regions}
    \small
    \setlength{\tabcolsep}{3pt}
    \renewcommand{\arraystretch}{1.15}
    \begin{tabular}{@{}>{\raggedright\arraybackslash}p{0.16\linewidth}>{\raggedright\arraybackslash}p{0.18\linewidth}>{\raggedright\arraybackslash}p{0.18\linewidth}>{\raggedleft\arraybackslash}p{0.25\linewidth}>{\raggedleft\arraybackslash}p{0.16\linewidth}@{}}
        \toprule
        Scenario & Configured lower levels & Configured upper levels & Enabled regions with reserves & Sum of configured reserves \\
        \midrule
        SMALL 100 & 18--96 & 22--100 & 18 & 115 \\
        SMALL 150 & 18--96 & 22--100 & 18 & 115 \\
        MID 175 & 7--122 & 9--126 & 30 & 164 \\
        MID 200 & 7--122 & 9--126 & 30 & 183 \\
        MID 225 & 7--122 & 9--126 & 30 & 203 \\
        LARGE 275 & 5--146 & 7--150 & 37 & 240 \\
        LARGE 300 & 5--146 & 7--150 & 37 & 257 \\
        \bottomrule
    \end{tabular}
\end{table}

Region counts include enabled records, and the ranges give their minimum and maximum configured water levels. Reserve statistics cover enabled regions with a specified \texttt{RebalanceStock}. Overlapping regions are counted separately, and the reserve sum aggregates their configured values.

\FloatBarrier

\section{Baseline Algorithms and Evaluation Protocol}
\label{app:baselines}
\newcounter{baselinealgorithm}[section]
\renewcommand{\thebaselinealgorithm}{\thesection.\arabic{baselinealgorithm}}

This appendix describes the decision mechanisms of the routing and regional-control baselines, together with the common evaluation protocol.

\subsection{Common Execution Protocol}
\label{app:common_execution}

All routing methods operate under the same vehicle dynamics, service rules, and resource constraints. Task assignment is fixed: every five simulated seconds, minimum-cost bipartite matching assigns available OHTs to pending tasks. The assignment cost is the sum of the shortest physical distances from the vehicle to the pickup location and from pickup to delivery. Routing methods determine the paths used to execute these assignments.

Routes are requested for pickup, delivery, and cruising movements. EDR, CBR, QLBWR, NQ, DQN, GDQN, and MAPPO additionally replan at branching nodes, while QECV replans at every node with an outgoing edge. KD, CD, PFD, and BRQ retain their selected routes unless a new route is required.

The simulator keeps one weighted copy of the track graph. D and KD select routes on this graph, while NQ, DQN, GDQN, and MAPPO use it to complete a route beyond their own next hop, and every method falls back to it when its returned route does not end at the requested target.

The routing comparison fixes regional control to admission only ($C_A$); the regional-control comparison fixes routing to D and varies $C_0$, $C_A$, and $C_{AR}$ as described in Section~\ref{sec:baselines}. Alternating-direction merge grants and a minimum inter-vehicle safety distance of $0.8\,\mathrm{m}$ are shared across these comparisons.

\subsection{Memory and Value Representations}
\label{app:memory_values}

The router formulation
\begin{equation*}
    h_{k+1}=F_\eta(h_k,x_{k+1}),\qquad
    a_k=\pi_\theta(o_k,h_k).
\end{equation*}
in Section~\ref{sec:mdp_complexity} separates the information retained by a router from the rule that selects its action.  A route request, a measurement callback, or a scheduled refresh at router event $k+1$ triggers routing decisions or router updates. The input $x_{k+1}$ contains only information available by that event. The memory $h_k$ may contain measurement summaries, cached routes, value estimates, or learner state before event $k+1$. The fixed specifications $\eta,\theta$ define how this information is updated and used. For stochastic policies, the action map $\pi_\theta$ includes the policy's random draw.

The representation applies to each of the 13 routing baselines tested by our platform. Table~\ref{tab:memory_representations} summarizes the key differences in how these methods are represented. Detailed definitions of the methods follow in Section~\ref{app:routing_baselines}.

\begin{table}[htbp]
    \centering
    \caption{Information representations and route selection
    of the routing baselines.}
    \label{tab:memory_representations}
    \small

    \setlength{\tabcolsep}{6pt}
    \setlength{\extrarowheight}{2pt}
    \setlength{\aboverulesep}{3pt}
    \setlength{\belowrulesep}{3pt}
    \renewcommand{\arraystretch}{1.15}

    \begin{tabular}{@{}
        >{\centering\arraybackslash}m{0.14\linewidth}
        >{\raggedright\arraybackslash}m{0.48\linewidth}
        >{\centering\arraybackslash}
            m{\dimexpr0.38\linewidth-4\tabcolsep\relax}
        @{}}
        \toprule
        \textbf{Method}
        & \multicolumn{1}{l}{\textbf{Information / representation}}
        & \textbf{Route selection} \\
        \midrule

        \textbf{D, KD}
        & Static shared edge costs
        & Lowest-cost path (D);\newline
          $k$-shortest-path selection (KD) \\
        \midrule

        \textbf{CD}
        & Shared edge costs from current \newline occupancy, queues, regional saturation& Lowest-cost path \\
        \midrule

        \textbf{PFD}
        & Static OD-to-path table\newline
          derived from predicted flow
        & Lookup of a fixed route \\
        \midrule

        \textbf{EDR}
        & Shared edge costs from\newline
          averaged traversal times
        & Lowest-cost path \\
        \midrule

        \textbf{CBR}
        & Shared edge costs from\newline
          windowed section-speed statistics
        & Lowest-cost path \\
        \midrule

        \textbf{QLBWR}
        & Destination-conditioned tabular costs from traversal-time feedback; TD updates with \newline eligibility traces
        & Boltzmann, hop by hop \\
        \midrule

        \textbf{BRQ}
        & Destination-conditioned tabular costs from traversal-time feedback; upstream TD-error propagation
        & Greedy, hop by hop \\
        \midrule

        \textbf{QECV}
        & Destination-conditioned tabular costs from traversal-time feedback; considers destination competition
        & Greedy next hop \\
        \midrule

        \textbf{NQ, DQN}
        & Neural destination-conditioned next-hop action values from local traffic and node identities
        & Greedy next hop \\
        \midrule

        \textbf{GDQN}
        & Neural destination-conditioned next-hop action values from identity-free neighborhood features
        & Greedy next hop \\
        \midrule

        \textbf{MAPPO}
        & Neural destination-conditioned next-hop probabilities from identity-free neighborhood features
        & Highest-probability next hop \\
        \bottomrule
    \end{tabular}
\end{table}

\paragraph{EDR as explicit memory and compositional value.}
For EDR, $h_k$ contains edge estimates $\hat t_e$, published costs $T_e$, and the last publication time. The fixed update rule is the exponential average in \eqref{eq:edr_ema}, together with periodic publication. Let $d_T(j,t)$ be the shortest-path cost from $j$ to destination $t$ under the current published costs. EDR induces the candidate cost-to-go
\begin{equation}
    \widetilde Q_{\mathrm{EDR}}(i,t,j)=T_{(i,j)}+d_T(j,t),
    \label{eq:edr_value}
\end{equation}
and selects a route minimizing this additive travel-time surrogate. A set of $|E|$ measured edge costs therefore supports values for all reachable destinations through known network connectivity. The memory captures experienced delay, and the search propagates that information beyond the local neighborhood. This decomposition motivates learning to improve the memory update, the composition of downstream costs, or a residual correction to the resulting value.

\paragraph{Action abstraction.}
The methods also reduce the joint action space. KD and PFD select or retrieve complete paths, while the neural routers score a bounded set of next hops and complete the route by search. Replanning at selected nodes groups many motion ticks into one routing decision. Regional control determines access alongside these routing decisions. The benchmark consequently exposes both the choice of a compact decision representation and its interaction with the resource-control policy.

\subsection{Routing Baselines}
\label{app:routing_baselines}

\subsubsection{\texorpdfstring{$k$}{k}-Shortest-Path Routing (KD)}
\label{app:kd}

KD spreads vehicles over several near-shortest paths instead of concentrating them on one. For an origin--destination pair it enumerates the $k$ shortest loopless paths under the shared weights and keeps those within a stretch bound,
\begin{equation}
    \mathcal{P}(u,v)=\bigl\{p\in\mathrm{KSP}_k(u,v):\;L(p)\le\eta\,L(p_1)\bigr\},
    \label{eq:kd_candidates}
\end{equation}
where $L(p)$ is the static length of path $p$ and $p_1$ is the shortest candidate. The path set is computed once per origin--destination pair and then reused for the rest of the run.

A vehicle is assigned a path by a hash of the run seed, the vehicle identity, and the pair,
\begin{equation}
    \mathrm{index}=\mathrm{blake2b}\bigl(\texttt{seed}\,|\,\texttt{vehicle}\,|\,u\,|\,v\bigr)\bmod|\mathcal{P}(u,v)|,
    \label{eq:kd_selection}
\end{equation}
so the assignment is fixed within a run, reproducible across replays, and different across seeds. Because it depends on the vehicle rather than on the request time, two vehicles travelling between the same stations keep different paths, while one vehicle keeps its path whenever it repeats a trip. KD uses $k=3$ and $\eta=1.25$. It tests whether static path diversity alone relieves congestion, without any traffic measurement.

\subsubsection{Congestion-Weighted Dijkstra (CD)}
\label{app:cd}

CD is a state-based heuristic that reads live traffic at the moment a route is requested. Unlike the methods that smooth measurements over time, it recomputes every edge cost from the current simulator state, which makes it the most reactive and the most expensive of the classical baselines.

\paragraph{Edge cost.}
For track $e=(u,v)$ of length $\ell_e$, let $\mathcal{V}_e$ be the vehicles currently on it and $\mathrm{cap}_e=\max(1,\lfloor \ell_e/\delta\rfloor)$ its nominal capacity at spacing $\delta$. With occupancy ratio $\rho_e=|\mathcal{V}_e|/\mathrm{cap}_e$, queue length $n_v$ at the downstream node, and $h_v$ the saturation score of the area entered at $v$, the cost is
\begin{equation}
    c_e=\ell_e\Bigl[1+w_\rho\,\rho_e^{\,\beta}
    +w_q\,\frac{n_v}{s_q}
    +w_z\,\mathbb{1}\bigl[|\mathcal{V}_e|\ge1\bigr]
    +w_h\max(0,h_v)
    +P\,\mathbb{1}\bigl[e\ \text{not normal}\bigr]\Bigr].
    \label{eq:cd_cost}
\end{equation}
The occupancy term grows superlinearly, so a track close to capacity is penalized far more than a lightly used one; the presence term adds a fixed cost to any occupied track; the queue term anticipates waiting at the merge ahead; and the saturation term raises the cost of tracks that lead into a congested area.

\paragraph{Settings and cost.}
CD uses $w_\rho=2$, $\beta=2$, $w_q=1$, $s_q=5$, $w_z=1$, $w_h=1$, $\delta=2\,\mathrm{m}$, and $P=10^{6}$. A route is computed only when one is requested; CD does not replan at branching nodes. Every edge relaxation evaluates \eqref{eq:cd_cost} against the live vehicle and queue state.

\subsubsection{Predicted-Flow Dijkstra (PFD)}
\label{app:pfd}

PFD is a demand-driven fixed-route baseline. Given the rail network and task arrival rates in the From--To table, it predetermines a fixed path for each reachable origin--destination (OD) pair to distribute expected traffic while controlling travel distance. Its central mechanism is sequential assignment: high-demand OD groups choose routes first, and their assigned flow increases the cost seen by subsequent groups.

\paragraph{Demand representation.}
Let $G=(V,E)$ be the directed rail network, with physical edge lengths $\ell_e$. To group OD pairs with similar routing choices, one-in/one-out chains are compressed into macro segments between junctions or endpoints, called anchors. Interior nodes of each segment are divided into at most $p$ contiguous ranges of approximately equal size; each anchor forms a singleton range. An OD class $k=(c(u),c(v))$ groups origins and destinations by their ranges. Its route consists of a compulsory origin suffix to its exit anchor, a chosen macro path, and a compulsory prefix from the destination's entry anchor.

For bay-pair demand $\lambda_{ab}$, let $V_a$ and $V_b$ be the control nodes in the two bays. The predictor assigns each node pair the rate
\begin{equation}
    d_{uv}=\frac{\lambda_{ab}}{|V_a|\,|V_b|},
    \qquad u\in V_a,\quad v\in V_b.
    \label{eq:pfd_node_demand}
\end{equation}
Let $\mathcal{R}$ contain reachable pairs with distinct endpoints and let $\Lambda=\sum_{(u,v)\in\mathcal{R}}d_{uv}$. Excluded demand is not redistributed. Pairs that can travel directly along their common macro segment contribute only to fixed flow. For the other pairs, compulsory origin and destination portions also contribute to fixed edge flow $F_e$, while their rates are summed into class demand $D_k$. Thus $F_e$ accounts for traffic that cannot be diverted by choosing a different macro path.

\paragraph{Flow-aware route assignment.}
With mean physical edge length $\bar\ell=|E|^{-1}\sum_{e\in E}\ell_e$, the cost of macro segment $m$, whose physical edges are $E_m$, is
\begin{equation}
    C_m(f)=w_\ell\sum_{e\in E_m}\frac{\ell_e}{\bar\ell}
           +w_f\frac{\sum_{e\in E_m}f_e}{\Lambda}.
    \label{eq:pfd_cost}
\end{equation}
The first term penalizes distance, and the second penalizes predicted traffic along the segment. Both are dimensionless. Planned flow is initialized to $f_e=F_e$. Classes are processed in decreasing demand $D_k$, with a fixed order for ties. Each class selects a minimum-cost macro path under the current flow, then adds its entire demand to that path. This single-pass assignment encourages later classes to use less-loaded alternatives while limiting detours through the distance term.

\medskip
\noindent\begin{minipage}{\linewidth}
\small
\refstepcounter{baselinealgorithm}\label{alg:pfd_assignment}
\textbf{Algorithm \thebaselinealgorithm. Predicted-flow routing.}
\begin{enumerate}
    \item Construct the macro network and OD ranges; distribute bay-pair demand using \eqref{eq:pfd_node_demand}.
    \item Aggregate compulsory traversals into $F_e$ and the remaining OD demand into $D_k$; initialize $f_e\leftarrow F_e$.
    \item For each class $k$ in decreasing $D_k$:
    \begin{enumerate}
        \item Compute segment costs $C_m(f)$ using \eqref{eq:pfd_cost}.
        \item Select a minimum-cost macro path $P_k$ between the class's exit and entry anchors.
        \item For every physical edge traversed by $P_k$, increase $f_e$ by $D_k$.
    \end{enumerate}
    \item Fix all selected paths. For OD classes without assigned demand, select paths under the final predicted-flow costs.
    \item For each vehicle request, combine its class path with the compulsory origin and destination portions; use the direct segment path when applicable.
\end{enumerate}
\end{minipage}
\medskip

After preprocessing, the OD-to-path mapping remains fixed throughout the run, and each routing request retrieves its predetermined path. PFD thus provides a reference for assessing how far demand-informed planning can support routing, and what additional benefits learning or online adaptation can offer. The baseline uses $p=4$, $w_\ell=1$, and $w_f=20$.

\subsubsection{Exponentially Averaged Delay Routing (EDR)}
\label{app:edr}

EDR follows the adaptive routing of \citet{bartlett2014}, which replaces planned travel times with times measured on the network. Each track carries an estimate in seconds,
\begin{equation}
    \hat t_e\leftarrow(1-\lambda)\,\hat t_e+\lambda\,\tau_e,
    \label{eq:edr_ema}
\end{equation}
updated whenever a vehicle completes track $e$ in observed time $\tau_e$, and initialized with the free-flow time $\ell_e/v^{\max}_e$. Routing does not read $\hat t_e$ directly. A routing table $T_e$ is published from the current estimates every $\Delta$ seconds and used as the edge cost until the next publication, with unavailable tracks excluded. The delay between measuring and using an estimate keeps a single slow vehicle from redirecting the fleet.

EDR uses $\lambda=0.1$ and $\Delta=1\,\mathrm{s}$, and it recomputes a route at every branching node, so a vehicle can react to an estimate published after it started its trip. Relative to \citet{bartlett2014}, we compute a shortest path on demand instead of maintaining a full origin--destination table; for a given table the chosen next hops are the same, and the routing time is charged to the benchmark. EDR is the online-adaptive reference of the matrix: it reacts within one second of a measurement, without any model of demand or of the layout.

\subsubsection{Congestion-Based Routing (CBR)}
\label{app:cbr}

CBR follows \citet{lee2018cbr}, which routes on section-level congestion measured over a long window rather than on instantaneous state. Sections are the maximal runs of track between branch, merge, or station nodes, so one index describes a whole corridor.

\paragraph{Congestion index.}
Every simulation frame, CBR records the speed of each moving vehicle. At the end of a window of $W$ seconds, section $\sigma$ receives the absolute congestion index
\begin{equation}
    A_\sigma=\frac{1}{N_\sigma V_\sigma}\sum_{\text{frames}}\;\sum_{i\in\sigma}\min(v_i,V_\sigma)\in(0,1],
    \label{eq:cbr_aci}
\end{equation}
where $V_\sigma$ is the section speed limit and $N_\sigma$ the number of vehicle samples. A section with no samples in the window is treated as free-flowing, $A_\sigma=1$. The cost of a track in section $\sigma$ combines distance and congestion,
\begin{equation}
    c_e=\ell_e\Bigl(\alpha_d+\frac{\alpha_c}{\max(\underline{a},A_\sigma)}\Bigr),
    \qquad \alpha_d+\alpha_c=1,
    \label{eq:cbr_cost}
\end{equation}
so a free-flowing network gives pure distance routing and a fully congested section is penalized by at most $1/\underline{a}$.

CBR uses $W=600\,\mathrm{s}$, $\alpha_d=0.825$, $\alpha_c=0.175$, and $\underline{a}=0.01$, and it replans at branching nodes. CBR therefore represents the slow end of the adaptation spectrum, against which EDR at $1\,\mathrm{s}$ and CD at request time can be compared.

\subsubsection{Learning-Based Methods: Common Setup}
\label{app:learning_common}

The seven learning-based methods share the route interface of Section~\ref{app:common_execution} and differ in what they learn and when they decide. Consider a vehicle at node $i$ whose current leg ends at target $t$, which is a pickup, delivery, or cruising node. Let $N^{+}(i)$ be the successors of $i$, $\ell_{ij}$ the length of track $(i,j)$, $d(j,t)$ the shortest distance from $j$ to $t$, and $T^{0}(j,t)$ the corresponding free-flow travel time. When a vehicle leaves track $(i,j)$, the simulator reports its traversal time $\tau_{ij}$, which includes any waiting caused by following, merge grants, or admission. Every method learns from this observed time; none receives a separate congestion reward.

\paragraph{Decision points and route completion.}
QLBWR and BRQ store a value for every node--target--successor triple and assemble the whole route hop by hop. The other five methods choose only the next hop $c\in N^{+}(i)$ and append a shortest path from $c$ to $t$. For NQ, DQN, GDQN, and MAPPO, this tail uses the simulator's shared routing weights of Section~\ref{app:common_execution}; QECV uses free-flow travel times. QLBWR, NQ, DQN, GDQN, and MAPPO decide again at every branching node, QECV at every node with a successor, and BRQ only when a new route is requested.

\paragraph{Stretch-bounded action sets.}
Unrestricted exploration of a learned policy can send vehicles on long detours that no dispatcher cost anticipates. QECV, NQ, DQN, GDQN, and MAPPO therefore choose among
\begin{equation}
    \mathcal{A}_{s}(i,t)=\Bigl\{c\in N^{+}(i):\;
    \ell_{ic}+d(c,t)\le s\min_{c'\in N^{+}(i)}\bigl(\ell_{ic'}+d(c',t)\bigr)\Bigr\},
    \label{eq:stretch_set}
\end{equation}
where $s\ge1$ is the stretch bound. QECV applies the same rule to free-flow times. The shortest successor always remains admissible, so the constraint never leaves a vehicle without an action.

\paragraph{Training and evaluation.}
Each learned method uses one frozen checkpoint for each scenario, and the same checkpoint is evaluated under $C_0$, $C_A$, and $C_{AR}$. In the main comparison, each checkpoint is trained on its corresponding scenario and then held fixed throughout evaluation. Parameters are not updated and exploration is disabled, except that QLBWR retains its Boltzmann action rule. Neural methods are initialized by imitating the shortest-distance next hop before temporal-difference or policy-gradient training, so that online training starts from a feasible routing policy. Cross-scenario transfer is evaluated separately in Appendix~\ref{app:ood}, where a checkpoint trained on a source scenario is applied to a target scenario without further adaptation.

\begin{figure}[!t]
    \centering
    \includegraphics[width=.6\linewidth]{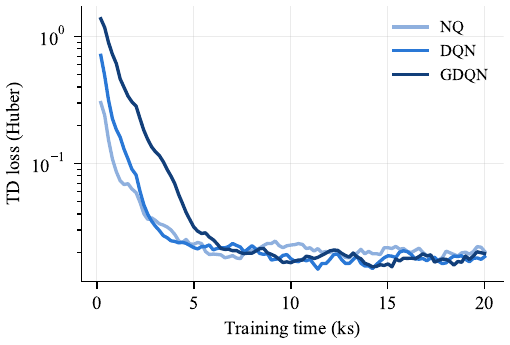}
    \caption{TD loss of NQ, DQN, and GDQN during online training on L275 scene. Curves show a moving average over $2$\,ks, computed in log space.}
    \label{fig:learning_curve}
\end{figure}

Figure~\ref{fig:learning_curve} shows how the TD loss of the three neural-based routers evolves during online training on L275 scenario. All three losses gradually drop within the first $5$\,ks and remain close to $2\times10^{-2}$ for the rest of the $20$\,ks run. 

\subsubsection{Q(\texorpdfstring{$\lambda$}{lambda})-Based Routing (QLBWR)}
\label{app:qlbwr}

QLBWR follows the Q($\lambda$) route guidance of \citet{hwang2020}, proposed for OHT systems. It learns $Q(i,t,j)$, the expected travel time from $i$ to $t$ when leaving through $j$, and initializes it with $T^{0}_{ij}+T^{0}(j,t)$. After traversing $(i,j)$, the update uses potential-based shaping with $\Phi(x)=T^{0}(x,t)$:
\begin{equation}
    \delta=\tau_{ij}+\rho\bigl(\gamma\Phi(j)-\Phi(i)\bigr)
    +\gamma\min_{k\in N^{+}(j)}Q(j,t,k)-Q(i,t,j),
    \label{eq:qlbwr_td}
\end{equation}
with the bootstrap term omitted when $j=t$. Accumulating eligibility traces decay by $\gamma\lambda$ and every traced pair moves by $\alpha\delta e$; traces are cleared when the vehicle leaves the greedy path or reaches $t$, as in Watkins' Q($\lambda$) \citep{watkins1992q}.

Actions follow a numerically stabilized Boltzmann rule. For candidate values \(q_j=Q(i,t,j)\), \(j\in N^+(i)\), the evaluated implementation computes
\[
m=\max\!\left(10^{-9},\frac{1}{|N^+(i)|}\sum_{j\in N^+(i)}q_j\right),
\qquad
\tau_{\mathrm{eff}}=\max(10^{-9},\tau),
\qquad
z_j=-\frac{q_j}{\tau_{\mathrm{eff}}m},
\]
\[
w_j=\exp\!\left(\operatorname{clip}\!\left(z_j-\max_{k\in N^+(i)}z_k,-50,0\right)\right),
\qquad
p(j)=\frac{w_j}{\sum_{k\in N^+(i)}w_k}.
\]
The positive denominator floor prevents negative candidate means from reversing the preference for lower-cost actions. Maximum-logit subtraction and exponent clipping stabilize the probability computation. When the candidate mean is non-positive, the resulting distribution can become nearly greedy.

We use $\alpha=0.1$, $\gamma=0.9$, $\lambda=0.8$, $\rho=1$, and $\tau=0.03$. Two adaptations differ from the original: learning runs on the physical track graph rather than an aggregated decision graph, and only the current leg's target is updated, because updating all targets after every traversal is too slow for fleets of 100--300 vehicles.

\subsubsection{Q-Learning with Expected Congested Vehicles (QECV)}
\label{app:qecv}

QECV follows \citet{kang2022qecv}, which augments the routing state with the number of vehicles competing for the same destination. Its state is $(i,t,M)$, where $M$ counts other vehicles with target $t$ whose remaining distance to $t$ is shorter than the ego vehicle's. Transitions of one leg are buffered and applied when the leg ends, with step size $\alpha_n=1/(1+n(s,a))$ for the $n$-th visit and target $\tau_{ij}+\gamma\min_{a'}Q(s',a')$. During training, actions are drawn with probability proportional to $\rho^{1/Q(s,a)}$. We use $\gamma=0.9$ and $\ln\rho=320$. Two adaptations apply at evaluation: actions are greedy rather than sampled, and they are restricted to $\mathcal{A}_{1.5}$ under free-flow times (\eqref{eq:stretch_set}).

\subsubsection{Bellman-Residual Q-Routing (BRQ)}
\label{app:brq}

BRQ is our extension of Q-routing \citep{boyan1993}. In Q-routing, a delay observed on one track changes only the value of that track, so upstream decisions leading to it learn about the delay only after vehicles traverse them again. BRQ passes the same temporal-difference error to those upstream decisions immediately.

\paragraph{Value and update.}
BRQ keeps $Q(i,t,j)$ and initializes it with the shortest distance $\ell(i,j)+d(j,t)$. After traversing $(i,j)$, it computes
\begin{equation}
    \delta=\tau_{ij}+\gamma\min_{k\in N^{+}(j)}Q(j,t,k)-Q(i,t,j),
    \qquad
    Q(i,t,j)\leftarrow Q(i,t,j)+\alpha\delta .
    \label{eq:brq_td}
\end{equation}
A breadth-first search over reversed tracks then collects every node $l$ within $H$ hops upstream of $i$, together with its next node $m$ toward $i$. With $h$ the hop count from $l$ to $i$, each such decision is updated as
\begin{equation}
    Q(l,t,m)\leftarrow Q(l,t,m)+\alpha\delta\,\kappa^{h+1},
    \qquad 1\le h\le H .
    \label{eq:brq_propagation}
\end{equation}
The decay $\kappa<1$ weakens the correction with distance from the observed delay.

\medskip
\noindent\begin{minipage}{\linewidth}
\small
\refstepcounter{baselinealgorithm}\label{alg:brq}
\textbf{Algorithm \thebaselinealgorithm. Bellman-residual Q-routing.}
\begin{enumerate}
    \item Initialize $Q(i,t,j)\leftarrow\ell(i,j)+d(j,t)$ for all reachable triples.
    \item When a route to $t$ is requested at $i$, build it hop by hop: at each node, move to $\arg\min_{j}Q(\cdot,t,j)$ among unvisited successors; if $t$ is not reached, use the shortest-distance route.
    \item During training, when a vehicle leaves $(i,j)$:
    \begin{enumerate}
        \item Compute $\delta$ and update $Q(i,t,j)$ using \eqref{eq:brq_td}.
        \item Update the upstream decisions within $H$ hops using \eqref{eq:brq_propagation}.
    \end{enumerate}
    \item During evaluation, keep $Q$ fixed and return the greedy route.
\end{enumerate}
\end{minipage}
\medskip

The evaluated configuration uses $\alpha=0.1$, $\gamma=0.1$, $H=4$, and $\kappa=0.65$; training actions follow a mean-centred Boltzmann rule with temperature $0.3$. The name refers to the propagated Bellman residual $\delta$; BRQ is not the residual-gradient method of \citet{baird1995residual}. BRQ isolates the effect of faster upstream credit assignment while keeping the tabular state of Q-routing.

\subsubsection{Neural Q-Routing (NQ)}
\label{app:nq}

NQ is our neural value-based router. It replaces the per-triple table with a network shared by all vehicles and nodes, so a decision can use local traffic around each candidate successor.

\paragraph{Features and network.}
For each candidate $c\in N^{+}(i)$, NQ builds a 24-dimensional vector $\phi(i,t,c)$ with four groups: (i) normalized indices of $i$, $t$, and $c$, together with in- and out-degrees and a station indicator; (ii) the normalized distances $d(i,t)$, $\ell_{ic}$, and $d(c,t)$, and the distance progress $d(i,t)-d(c,t)$; (iii) the vehicle's task phase and accumulated congestion time; and (iv) traffic around the candidate, namely occupancy and waiting share of track $(i,c)$, the queue at $c$, the maximum and mean occupancy on tracks one and two hops downstream, and two scores derived from them for bottlenecks and spillback. Distances are divided by $\max(1,\bar\ell\sqrt{|V|})$ and traffic signals are clipped to $[0,1]$. A multilayer perceptron with two hidden layers of 64 ReLU units maps $\phi$ to a scalar $Q_\theta(i,t,c)$, trained with Adam \citep{kingma2014adam} and the Huber loss. Because group (i) identifies nodes, NQ is specific to one track topology.

\paragraph{Semi-Markov learning.}
Decisions occur only at branching nodes, so the time between decisions varies. NQ accumulates the traversal times between two consecutive decisions into a reward $r=-\sum\tau/30\,\mathrm{s}$ and regresses $Q_\theta$ toward
\begin{equation}
    y=r+\gamma\max_{c'\in N^{+}(i')}Q_\theta(i',t,c'),
    \label{eq:nq_target}
\end{equation}
where $i'$ is the next decision node and $y=r$ when $t$ is reached. Transitions enter a replay buffer of 5{,}000 samples; after 256 transitions, one minibatch of 64 is drawn every four transitions. NQ uses no target network.

\medskip
\noindent\begin{minipage}{\linewidth}
\small
\refstepcounter{baselinealgorithm}\label{alg:nq}
\textbf{Algorithm \thebaselinealgorithm. Neural Q-routing.}
\begin{enumerate}
    \item Pretrain $Q_\theta$ on sampled branching nodes and targets by regressing a one-hot score on the shortest-distance successor.
    \item At each branching node $i$, compute $\mathcal{A}_s(i,t)$ using \eqref{eq:stretch_set} and select $c=\arg\max_{c\in\mathcal{A}_s(i,t)}Q_\theta(i,t,c)$; during training, explore with probability $\varepsilon$.
    \item Return the route $[i,c]$ followed by the shortest path from $c$ to $t$.
    \item During training, store the semi-Markov transition at the next decision node and update $Q_\theta$ toward \eqref{eq:nq_target}.
\end{enumerate}
\end{minipage}
\medskip

Training uses $\gamma=0.99$ per decision, learning rate $10^{-5}$, and $\varepsilon=0.01$; pretraining uses 5{,}000 samples for 100 epochs. Evaluation uses $s=1.05$ in SMALL and MID scenarios and $s=1.02$ in LARGE scenarios. NQ tests whether local traffic features, rather than a larger routing table, improve next-hop selection.

\subsubsection{Deep Q-Network Routing (DQN)}
\label{app:dqn}

DQN keeps the features, network, and decision points of NQ and adds the stabilizers of deep Q-learning \citep{mnih2015}. A target network $Q_{\theta^-}$ replaces $Q_\theta$ in the bootstrap term of \eqref{eq:nq_target} and tracks the online network by Polyak averaging, $\theta^-\leftarrow(1-\eta)\theta^-+\eta\theta$ with $\eta=0.005$ after every update. The target uses a single network for both action selection and evaluation, not the Double DQN estimator. Exploration decays linearly from $\varepsilon=0.05$ to $0.01$ over 50{,}000 decisions. All other settings, including pretraining and the stretch bound, match NQ, so the NQ--DQN comparison isolates the target network and exploration schedule.

\subsubsection{Graph-Aggregated Deep Q-Network Routing (GDQN)}
\label{app:gdqn}

GDQN is our topology-agnostic variant of DQN. It removes node identities from the input and describes each candidate by traffic aggregated over its downstream neighborhood, following the mean aggregator of GraphSAGE \citep{hamilton2017}.

For a node $n$, GDQN defines a seven-dimensional signal $g(n)$: normalized distance to $t$, in- and out-degree, mean and maximum occupancy of the tracks leaving $n$, queue length at $n$, and the share of stopped vehicles on those tracks. The candidate representation is
\begin{equation}
    \phi_{G}(i,t,c)=\Bigl[\,\phi_{\mathrm{loc}}(i,t,c),\;
    g(c),\;
    \tfrac{1}{|\mathcal{N}_1|}\textstyle\sum_{n\in\mathcal{N}_1}g_{1:4}(n),\;
    \tfrac{1}{|\mathcal{N}_2|}\textstyle\sum_{n\in\mathcal{N}_2}g_{1:3}(n)\Bigr],
    \label{eq:gdqn_features}
\end{equation}
where $\phi_{\mathrm{loc}}$ keeps the ten NQ features that contain no node index, $\mathcal{N}_1$ contains the successors of $c$, and $\mathcal{N}_2$ their successors other than $c$. The aggregation is fixed and parameter-free; the Q-network and training procedure are those of DQN. Evaluation uses $s=1.10$ in all scenarios. The design permits cross-topology transfer. In the main routing comparison, each checkpoint is evaluated on its training topology; Appendix~\ref{app:ood} separately evaluates frozen source-scenario checkpoints on different layouts.

\subsubsection{MAPPO with Behavior-Cloning Initialization}
\label{app:mappo}

MAPPO is our multi-agent policy-gradient router, initialized by behavior cloning. It follows centralized training with decentralized execution as in MAPPO \citep{yu2022mappo}: all vehicles share one actor that sees local information, while a critic sees a system-level state during training.

\paragraph{Actor and critic.}
The actor scores each admissible candidate $c\in\mathcal{A}_s(i,t)$ with a network on the GDQN features $\phi_G$ (two hidden layers of 64 tanh units) and selects among candidates with a softmax. The critic receives a 16-dimensional global state: normalized simulation time; the fractions of idle, pickup-bound, loading, delivery-bound, and unloading vehicles; mean, maximum, and standard deviation of track occupancy; the share of stopped vehicles; pending and in-progress tasks per vehicle; and mean and maximum bay fill and node queue length.

\paragraph{Asynchronous policy optimization.}
Vehicles reach branching nodes at different times, so each transition spans a variable interval $\Delta t$. The reward is $-\Delta t$ in seconds, and discounting follows elapsed time rather than decision count:
\begin{equation}
    \hat A_k=\delta_k+\gamma^{\Delta t_k}\lambda_{\mathrm{GAE}}\hat A_{k+1},
    \qquad
    \delta_k=-\Delta t_k+\gamma^{\Delta t_k}V_\psi(x_{k+1})-V_\psi(x_k),
    \label{eq:mappo_gae}
\end{equation}
where $x_k$ is the global state and advantages are computed within each vehicle's sequence of decisions. The actor maximizes the clipped PPO objective \citep{schulman2017proximal}, and the critic minimizes a squared value error.

\medskip
\noindent\begin{minipage}{\linewidth}
\small
\refstepcounter{baselinealgorithm}\label{alg:mappo}
\textbf{Algorithm \thebaselinealgorithm. MAPPO with behavior-cloning initialization.}
\begin{enumerate}
    \item Behavior cloning: sample branching nodes and targets, and train the actor with cross-entropy to select the shortest-distance successor.
    \item At each branching node, sample $c\sim\pi(\cdot\mid i,t)$ over $\mathcal{A}_s(i,t)$ and return $[i,c]$ followed by the shortest path from $c$ to $t$.
    \item Close a transition when the vehicle reaches its next branching node or $t$, and append it to a shared rollout.
    \item After every 64 transitions, compute advantages using \eqref{eq:mappo_gae} and run four epochs of PPO updates.
    \item During evaluation, select $\arg\max_c\pi(c\mid i,t)$ and do not update.
\end{enumerate}
\end{minipage}
\medskip

Behavior cloning uses 5{,}000 samples for 10 epochs with learning rate $10^{-3}$. PPO uses $\gamma=0.99$ per second, $\lambda_{\mathrm{GAE}}=0.95$, clipping range $0.2$, value coefficient $0.5$, entropy coefficient $0.01$, learning rate $10^{-5}$, and gradient-norm clipping at $0.5$. Evaluation uses $s=1.05$. Relative to MAPPO, the adaptations are a variable candidate set, time-based discounting for asynchronous decisions, and behavior-cloning initialization.

\subsection{Regional Control Baselines}
\label{app:control_baselines}

Regional control decides which vehicles may enter a congested part of the network and, in one setting, where idle vehicles wait. Three settings are compared: $C_0$ applies neither policy, $C_A$ adds water-level region admission, and $C_{AR}$ adds empty-vehicle rebalancing on top of it. The admission machinery of $C_A$ and $C_{AR}$ is identical, so their difference isolates repositioning.

\subsubsection{Water-Level Region Admission (\texorpdfstring{$C_A$}{CA})}
\label{app:region_admission}

A controlled region is a set of nodes declared in the scenario workbook, together with a close water level $C$ and a quota level $R<C$. Regions may overlap or be nested within one another, and a vehicle may lie inside multiple regions at once, and each region counts it independently. Entry points are derived from the layout as the tracks that cross into the region, and every entry point keeps its own queue. We compute a reference water level from the tracks within the region,
\begin{equation}
    C_{\mathrm{ref}}=|M|+\Bigl\lfloor\frac{\Lambda-\Lambda_M}{\ell_{\mathrm{veh}}+s}\Bigr\rfloor,
    \label{eq:region_capacity}
\end{equation}
where $\Lambda$ is the total track length inside the region, $M$ its merge nodes, $\Lambda_M$ the length of their control zones, $\ell_{\mathrm{veh}}$ the vehicle length, and $s$ the safety spacing. This formula provides a reference for setting regional water levels. Starting from this reference, we make adjustments based on operational experience to determine the final close water level $C$ and quota level $R<C$. Table~\ref{tab:region_thresholds} summarizes the regions of each map.

\begin{table}[!ht]
    \centering
    \small
    \caption{Controlled regions of the three maps. Water level is the final configured high-water level $C$; reference water level is the value $C_{\mathrm{ref}}$ computed from track length by \eqref{eq:region_capacity}. Rebalancing regions are those carrying a target reserve, which only $C_{AR}$ reads.}
    \label{tab:region_thresholds}
    \begin{tabular}{lrrrrr}
        \toprule
        Map & Regions & \makecell{Nesting\\layers} & \makecell{Water level\\(med.)} & \makecell{Reference water\\level (med.)} & \makecell{Rebalancing\\regions} \\
        \midrule
        SMALL  & 56  & 1--6  & 28 & 30 & 18 \\
        MID    & 186 & 1--11 & 19 & 21 & 30 \\
        LARGE  & 224 & 0--11 & 17 & 21 & 37 \\
        \bottomrule
    \end{tabular}
\end{table}

\paragraph{Occupancy.}
A region counts a vehicle when it occupies one of its nodes, and also when it holds an entry permission and has come within the $2\,\mathrm{m}$ control line of an entry point. Counting approaching vehicles prevents a region from admitting more traffic than it can absorb while earlier entrants are still crossing the boundary. A permission held by a vehicle that is still far away does not count, so it does not reserve space it may not use for some time.

\paragraph{Admission bands.}
Let $O$ be the occupancy. The region operates in three bands.
\begin{itemize}
    \item \textbf{Open} ($O<R$). The head of every entry queue receives a permission in each round.
    \item \textbf{Quota} ($R\le O<C$). At most $C-O-F$ further permissions are issued, where $F$ is the number outstanding. Permissions rotate: a holder that has not entered within $15\,\mathrm{s}$ yields to the head of another entry queue if one is waiting, and otherwise keeps its turn.
    \item \textbf{Hold} ($O\ge C$). Permissions that are not already committed are withdrawn and none are issued. A vehicle that has crossed the control line or entered keeps its permission.
\end{itemize}
Rounds start from a rotating cursor over the entry points and grant at most one vehicle per entry point, which keeps a single busy entrance from consuming the whole quota. Within an entry queue, vehicles are ordered by their remaining distance to that entry.

\paragraph{Execution.}
A vehicle without a permission decelerates to the control line and waits there, so a blocked region forms a queue outside its boundary rather than inside it. Admission also constrains right of way: a vehicle queued for a region cannot take a merge grant at a merge node inside that region, which stops it from entering through the intersection it is waiting at. Permissions are re-evaluated whenever occupancy changes, and a periodic sweep every $3\,\mathrm{s}$ revisits regions with non-empty queues.

\subsubsection{Empty-Vehicle Rebalancing (\texorpdfstring{$C_{AR}$}{CAR})}
\label{app:rebalancing}

Admission control keeps vehicles out of saturated regions but does not decide where idle vehicles wait. Rebalancing adds that decision. Each participating region declares a target reserve $F$ in the scenario workbook; the remaining regions do not take part.

Every $5\,\mathrm{s}$, the controller evaluates each participating region:
\begin{equation}
    \Delta=F+Q-I-A,
    \label{eq:rebalance_count}
\end{equation}
where $Q$ counts tasks whose pickup lies in the region and has not yet been served, $I$ the idle vehicles inside it, and $A$ the loaded vehicles already bound for it. A positive $\Delta$ is a deficit and a negative one a surplus. Commitments from earlier rounds are subtracted before matching, so a vehicle already on its way is not requested twice.

Each reserve follows the origin demand of the region's bay, $\lambda_i=\sum_j \mathrm{TaskArrive}(i,j)$, normalized across the participating bays and scaled to a scenario-level cap $U$:
\begin{equation}
    F_i=\min\Bigl\{U,\ \Bigl\lfloor U\,\frac{\lambda_i-\lambda_{\min}}{\lambda_{\max}-\lambda_{\min}}+\tfrac12\Bigr\rfloor\Bigr\}.
    \label{eq:rebalance_reserve}
\end{equation}
The bay with the highest origin demand therefore holds $U$ idle vehicles and the one with the lowest holds none. Each $F_i$ is a local target for online repositioning rather than a static allocation of vehicles.

Transfers are then assigned in two stages, both by minimum-cost matching. The first matches surplus regions to deficit regions using the static distance between their boundaries; the second matches individual idle vehicles in each surplus region to the assigned destinations using their current positions. Only vehicles that are idle, taskless, and not already repositioning are eligible, and a matched vehicle is sent to the nearest entry node of its destination region, where it waits for its next task. Distances in both stages come from the static layout rather than from the routing method under test, so the repositioning decision is the same for all 13 routing methods.

\subsection{Evaluation Metrics}
\label{app:metrics}

\subsubsection{Metric Definitions}
\label{app:metric_definitions}

Every metric is first computed for one run over the full window $[0,T]$ with $T=20{,}000\,\mathrm{s}$; no warm-up period is removed. For a task $k$, let $t^{\mathrm{rel}}_k$ be its release time, $t^{\mathrm{asg}}_k$ its assignment to a vehicle, $t^{\mathrm{load}}_k$ and $t^{\mathrm{end}}_k$ the completion of loading and unloading, and $\mathcal{K}$ the set of tasks completed by $T$.

\paragraph{Transport efficiency.}
Throughput is $3600\,|\mathcal{K}|/T$ tasks per hour. Three task times are recorded:
\begin{equation}
    \underbrace{t^{\mathrm{end}}_k-t^{\mathrm{rel}}_k}_{\text{cycle}},
    \qquad
    \underbrace{t^{\mathrm{load}}_k-t^{\mathrm{asg}}_k}_{\text{pickup}},
    \qquad
    \underbrace{t^{\mathrm{end}}_k-t^{\mathrm{load}}_k}_{\text{delivery}}.
    \label{eq:task_times}
\end{equation}
Pickup time covers the empty trip and loading, and delivery time covers the loaded trip and unloading. Cycle time additionally contains the dispatch wait $t^{\mathrm{asg}}_k-t^{\mathrm{rel}}_k$, so it exceeds the sum of the other two. For each run we report the mean, P50, and P95 over $\mathcal{K}$, with percentiles obtained by linear interpolation. Tasks still open at $T$ do not enter these statistics; task times must therefore be read together with throughput, especially when a run approaches collapse.

OHT utilization is the share of fleet time spent serving tasks,
\begin{equation}
    U=\frac{1}{N\,T}\sum_{v=1}^{N}\int_{0}^{T}
    \mathbb{1}\bigl[\text{$v$ is pickup-bound, loading, delivery-bound, or unloading at $s$}\bigr]\,ds,
    \label{eq:utilization}
\end{equation}
where $N$ is the fleet size. Vehicle states are sampled every simulated second. Idle waiting, cruising, and rebalancing moves are not counted as service. Higher utilization therefore means that more of the fleet is occupied by tasks; at a fixed throughput, it indicates longer service per task rather than better performance.

\paragraph{Travel time index.}
TTI measures delay along the path a vehicle actually drove. For task $k$, let $P_k$ be the sequence of tracks traversed during its pickup and delivery trips, including repeated tracks and tracks added by replanning. With $v^{\max}_{e}$ the smaller of the vehicle and track speed limits,
\begin{equation}
    \mathrm{TTI}_k=
    \frac{\bigl(t^{\mathrm{arr,p}}_k-t^{\mathrm{asg}}_k\bigr)+\bigl(t^{\mathrm{arr,d}}_k-t^{\mathrm{load}}_k\bigr)}
    {\sum_{e\in P_k}\ell_e/v^{\max}_{e}},
    \label{eq:tti}
\end{equation}
where $t^{\mathrm{arr,p}}_k$ and $t^{\mathrm{arr,d}}_k$ are the arrival times at the pickup and delivery nodes. The numerator includes waiting caused by following, merge grants, and admission, but excludes loading, unloading, and the dispatch wait. The denominator assumes constant maximum speed, so $\mathrm{TTI}_k>1$ even on an empty network because of acceleration and deceleration. Because both terms refer to the same driven path, TTI does not penalize a detour that is traversed without delay; such detours appear in pickup and delivery times instead. The run-level TTI is the mean of $\mathrm{TTI}_k$ over $\mathcal{K}$.

\paragraph{Routing latency.}
Route ms is the mean wall-clock time of a top-level routing call, measured with a monotonic high-resolution clock. It includes work done inside the call, such as refreshing a traffic snapshot or evaluating a network, and excludes learning updates, periodic traffic observation outside the call, and the fixed dispatcher. The number of calls differs by method: D, KD, CD, PFD, and BRQ are called once per route request, methods that replan at branching nodes about five times as often, and QECV at every node. Route ms therefore measures the latency of one decision, not the total routing cost of a run. All methods were timed under the same 32-worker configuration, so the values are comparable across methods.

\subsubsection{Failure Classification}
\label{app:failure_classification}

Three run-level indicators describe loss of liveness. They answer different questions and are reported separately.

\paragraph{Detector events (DE).}
The online detector of Appendix~\ref{app:a_monitoring} confirms a circular wait when the same set of stopped vehicles remains mutually blocked for at least $100\,\mathrm{s}$. The simulation continues after confirmation, and no intervention is applied. A run counts toward DE if at least one event is confirmed.

\paragraph{Terminal gridlock.}
A run ends in terminal gridlock if tasks remain open at $T$ and no task has been completed during the final $600\,\mathrm{s}$.

\paragraph{Throughput collapse (DL).}
A run is a throughput-collapse run if it ends in terminal gridlock or its throughput falls below half of a stable reference. For scenario $\sigma$, method $m$, and seed $z$, the reference is
\begin{equation}
    \Theta^{\mathrm{ref}}_{\sigma,m,z}=\max\Bigl(
    \Theta^{C_A}_{\sigma,m,z},\;
    \Theta^{C_A}_{\sigma,\mathrm{D},z},\;
    \operatorname*{med}_{z'}\Theta^{C_A}_{\sigma,m,z'},\;
    \operatorname*{med}_{z'}\Theta^{C_A}_{\sigma,\mathrm{D},z'}\Bigr),
    \label{eq:collapse_reference}
\end{equation}
where $\Theta^{C_A}$ is throughput under admission control. The reference is taken from $C_A$, the setting with the fewest failures, and is used for all three control settings. Taking the maximum over four candidates prevents a method's own degraded run from lowering its threshold. In the final matrix, throughput-to-reference ratios have a clear gap around the threshold: no run has a ratio between $0.498$ and $0.501$.

\paragraph{Why DE and DL differ.}
Table~\ref{tab:de_dl_overlap} cross-tabulates the two indicators. DE records a structural event, whereas DL records a system-level loss of service, and neither implies the other. Of the 103 runs with DE but without DL, 102 still contain an unresolved event at $T$: a circular wait can persist locally while the rest of the fleet continues to serve at least half of the reference throughput. Conversely, 72 runs collapse without a confirmed event, because the detector confirms only a circular wait that keeps the same stopped vehicles for $100\,\mathrm{s}$, whereas a loss of service can also follow from shifting blocking patterns or from severe congestion.

\begin{table}[!ht]
    \centering
    \small
    \caption{Overlap of detector events (DE), throughput collapse (DL), and terminal gridlock over the 910 runs of each control setting.}
    \label{tab:de_dl_overlap}
    \begin{tabular}{lrrrrrr}
        \toprule
        Control & DL & DE & DL and DE & DL only & DE only & Terminal gridlock \\
        \midrule
        $C_0$    & 265 & 295 & 200 & 65 & 95 & 31 \\
        $C_A$    & 9   & 6   & 4   & 5  & 2  & 1 \\
        $C_{AR}$ & 3   & 7   & 1   & 2  & 6  & 1 \\
        \bottomrule
    \end{tabular}
\end{table}

\subsubsection{Aggregation across Seeds}
\label{app:aggregation}

Each table cell summarizes the ten runs of one scenario, control setting, and routing method. DL and DE are counts out of ten. All other values are unweighted means of the run-level statistics over the runs not classified as DL; runs with DE but without DL are included. Percentiles are therefore averages of per-run percentiles, not percentiles of pooled tasks. A dash marks a cell in which all ten runs collapse.

\subsection{Software and Hardware}

The final matrix used Python 3.12.13 on Linux 6.8 (x86-64).  Runs were CPU-only on a server with two AMD EPYC 9534 64-core processors (256 hardware threads) and 251~GiB RAM. Classical and learned matrices each used 32 parallel workers. Every run is isolated and owns its random-number streams.

\section{Complete Experimental Results}
\label{app:complete_results}

This appendix reports the complete $13\times7\times3$ routing--scenario--control matrix.  Every cell contains ten $20{,}000$-s runs with evaluation seeds $0$--$9$.  DL denotes throughput-collapse runs and DE denotes runs with at least one confirmed circular-wait event, both defined in Appendix~\ref{app:failure_classification}. The two indicators differ in both directions: a circular wait can persist locally without halving throughput, and throughput can collapse without a confirmed event (Table~\ref{tab:de_dl_overlap}).  All remaining metrics are means over non-collapse runs only. 'Route ms' means routing call latency in milliseconds.

Across all 910 runs per control setting, $C_0$ has 265 collapse runs, 295 runs with detector events, and 31 terminal-gridlock runs.  The corresponding counts are 9, 6, and 1 for $C_A$, and 3, 7, and 1 for $C_{AR}$.  Thus admission control nearly eliminates the prevalent failure mode, reducing collapse incidence by more than $96\%$. Under $C_0$, every routing method collapses in at least 12 of its 70 scenario--seed runs, showing that the high-load instability is not confined to one routing family.

Under the common $C_A$ comparison, EDR has the lowest conditional mean cycle time in six of seven scenarios and is only $0.1$~s behind QECV in MID 175; QECV, however, collapses in two MID 175 seeds. No learned method consistently dominates EDR across scenarios. Several learning-based configurations match the strongest heuristics, but QLBWR and MAPPO each retain isolated high-load collapses and their ranking changes with scenario. These observations support our conclusion that routing results must be interpreted jointly with the accompanying control setting.

\subsection{Size, Extent and Selected Snapshots of Detected Circular Waits}
\label{app:deadlock_size}

Regional control changes more than the number of failures: it changes their scale. Each detector event is recorded with a snapshot that contains the confirmed waiting set, its wait-for edges, and the state of every controlled region. We use these snapshots to measure how many vehicles hold a blocking in place.

\paragraph{Counting the vehicles that sustain a blocking.}
Let $\mathcal{C}$ be the confirmed waiting set. When a vehicle in $\mathcal{C}$ waits on a closed region $R$, that region stays closed as long as its occupancy is not below the close threshold, so the vehicles inside $R$ are part of what keeps the blocking alive even when they are not in $\mathcal{C}$ themselves. We therefore report
\begin{equation}
    N=|\mathcal{C}|+\max_{R\in\mathcal{R}}\bigl(\mathrm{occ}(R)-|\mathcal{C}\cap R|\bigr)^{+},
    \label{eq:sustaining_set}
\end{equation}
where $\mathcal{R}$ is the set of closed regions that appear as blocking resources in the wait-for edges, $\mathrm{occ}(R)$ is the number of vehicles inside $R$, and $(\cdot)^{+}$ denotes the positive part. Because controlled regions are nested, taking the maximum over $\mathcal{R}$ rather than a sum avoids counting a vehicle twice; $N$ is thus a lower bound on the vehicles involved. With $\mathcal{R}=\emptyset$, $N$ reduces to the size of the waiting cycle.

\begin{table}[!ht]
    \centering
    \small
    \setlength{\tabcolsep}{4pt}
    \caption{Detected circular waits by control setting over all 13 routing methods, seven scenarios, and seeds 0--9 (910 runs per setting). Sustaining vehicles follow \eqref{eq:sustaining_set}; the two size columns coincide unless a closed region takes part in the blocking.}
    \label{tab:deadlock_size}
    \begin{tabular}{lrrccrrr}
        \toprule
        & & & Waiting cycle & Sustaining vehicles & $\le 20$ & One & Resolved \\
        Control & Runs & Events & median [min, max] & median [min, max] & vehicles & bay & before $T$ \\
        \midrule
        $C_0$    & 295 & 308 & 14 [10, 65]   & 14 [10, 65]    & 287 & 284 & 8 \\
        $C_A$    & 6   & 6   & 62.5 [7, 111] & 62.5 [27, 115] & 0   & 1   & 1 \\
        $C_{AR}$ & 7   & 11  & 66 [64, 114]  & 67 [64, 137]   & 0   & 0   & 4 \\
        \bottomrule
    \end{tabular}
\end{table}

\paragraph{Without regional control, failures are local.}
Under $C_0$, 308 events occur in 295 runs, and every routing method contributes between 16 and 30 of them. Their wait-for edges consist almost entirely of vehicle following and merge grants, and no controlled region is active under $C_0$, so the waiting cycle and the sustaining set coincide throughout. Both are small and uniform, with a median of 14 vehicles; 287 events (93\%) involve at most 20 vehicles and 284 (92\%) lie within a single bay. Medians are 13 or 14 vehicles in every scenario except SMALL 150, where 12 of the 14 sets contain 28 or 29 vehicles. The same local pattern appears across routing families, which agrees with the collapse counts in Table~\ref{tab:de_dl_overlap}: routing alone does not remove the failure mode that dominates $C_0$.

\paragraph{With regional control, residual failures are larger and structural.}
Admission control removes the local waiting sets almost entirely. The 17 events that remain under $C_A$ and $C_{AR}$ occur in 13 of 1{,}820 runs, every one of them waits on at least one closed region, and none involves fewer than 27 vehicles. Sixteen of the 17 span four bays. The exception occurs in a rare case of bay B29 in the LARGE 300 scene deadlocked with 27 vehicles. In the remaining events, the waiting cycle already contains most of the occupants of the closed region, and the two counts differ by at most 23 vehicles. The large events also recur at the same locations: all nine LARGE 300 events include bay B02, and all seven SMALL 150 events involve the same four bays, two of which are interbay tracks.

\begin{figure}[!t]
    \centering
    \includegraphics[width=.75\linewidth]{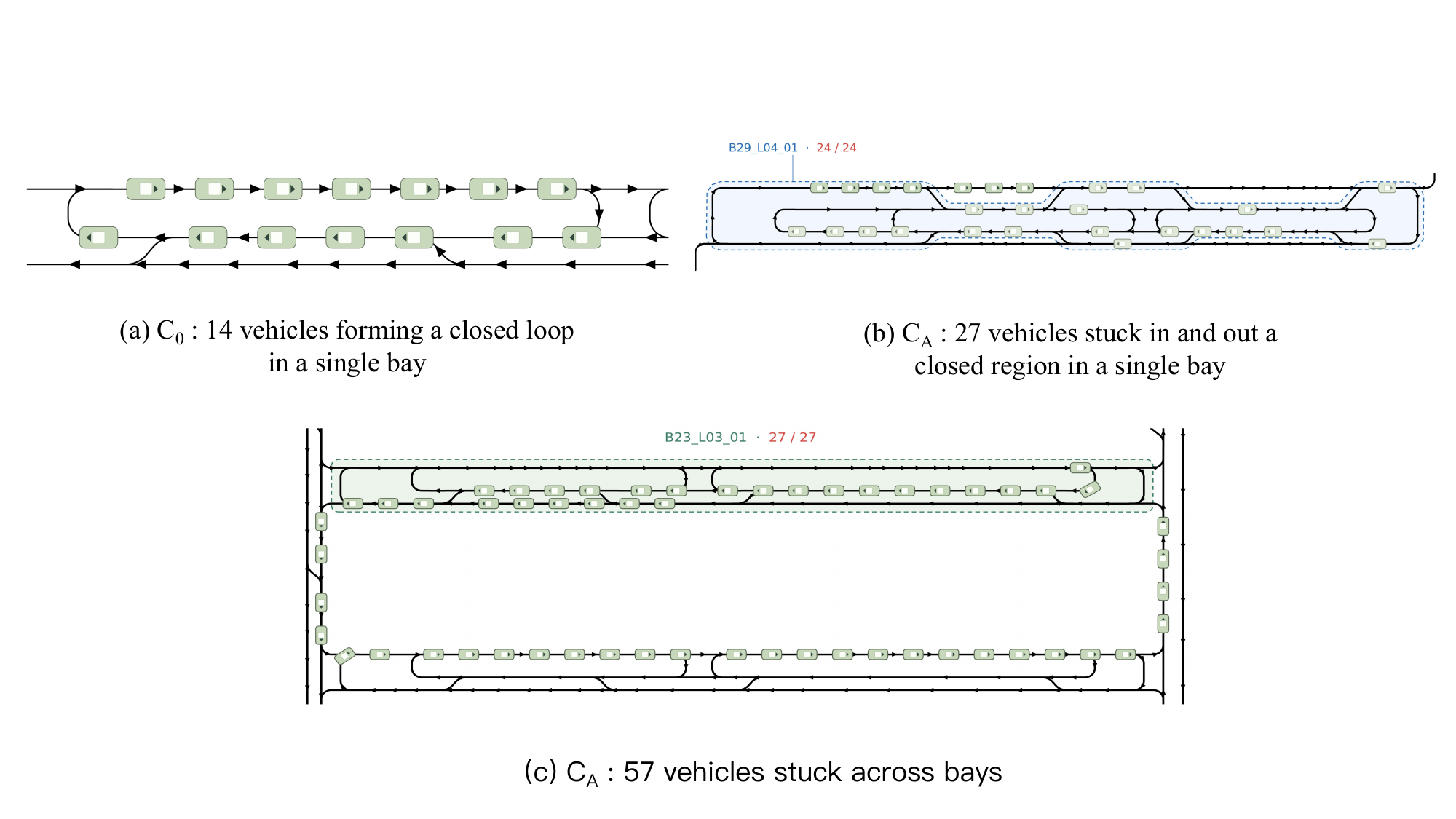}
    \caption{Snapshot of three typical deadlock cases. (a) Under regional control policy $C_0$, 14 vehicles formed a closed loop in a single bay. (b) Under regional control policy $C_A$, 27 vehicles are stuck in and out a closed region in a single bay. Locations of light-colored vehicles are inferred and might not be accurate, as these are absent from the deadlock report. (c) Under regional control policy $C_A$, 57 vehicles are stuck across bays.}
    \label{fig:deadlock_snapshot}
\end{figure}

Fig.~\ref{fig:deadlock_snapshot} shows three typical cases of deadlocks. Fig.~\ref{fig:deadlock_snapshot} (a) illustrates a deadlock occurring within a single bay. The 14 vehicles form a loop based on car-following and merge requests without the involvement of any zones, as regional control policy hasn't been applied. Fig.~\ref{fig:deadlock_snapshot} (b) is a case where 7 vehicles are in the loop, but the loop passes through two nested closed zones (zone B29 L03 02 and B29 L04 01). The leading vehicle in the queueing entry is waiting for region B29 L04 01 to reopen. However, the number of vehicles inside this zone (24) has reached the water level, and the zone will only reopen once the OHT count drops to the safe level (21). The case shown in Fig ~\ref{fig:deadlock_snapshot} (c) is a large, network-level loop comprising four bays (two interbay and two intrabay segments). The vehicles that follow other vehicles, request merge, and queue for entering zones form a continuous loop.

The final results support the role of regional control in the main comparison. We observe 308 events in 910 runs under $C_0$, compared with 6 under $C_A$ and 11 under $C_{AR}$, each also evaluated over 910 runs. Regional admission nearly eliminates the small waiting sets that account for most $C_0$ events. The residual events involve at least 27 vehicles and concentrate at a few locations, predominantly spanning multiple bays. Every residual event includes a wait on a closed region, pointing to interactions between region occupancy and entry queues as a target for further control design.

\subsection{Regional-control comparison under Dijkstra}
\label{app:regional_control_dijkstra}

Table~\ref{tab:regional_control_results} summarizes the Dijkstra results across all seven scenarios and three regional-control settings.

\begin{table}[!t]
    \centering
    \footnotesize
    \setlength{\tabcolsep}{2.2pt}
    \renewcommand{\arraystretch}{0.9}
    \caption{Regional-control results for Dijkstra over 20,000 simulated
    seconds (seeds 0--9). DL counts throughput-collapse runs; other values
    average non-collapse runs. Circular deadlocked events are reported in
    Appendix~\ref{app:complete_results}.}
    \label{tab:regional_control_results}
    \resizebox{0.8\linewidth}{!}{%
    \begin{tabular}{@{}ccccccc@{}}
        \toprule
        Scenario & Control & DL & Throughput (tasks/h) & Mean cycle (s) & TTI & OHT util. (\%) \\
        \midrule
        \multirow{3}{*}{SMALL 100} & $C_0$ & 0/10 & 2393 & 123.6 & 2.00 & 79.7 \\
         & $C_A$ & 0/10 & 2393 & 120.5 & 1.99 & 78.0 \\
         & $C_{AR}$ & 0/10 & 2393 & 118.9 & 2.00 & 77.1 \\
        \addlinespace[2pt]
        \multirow{3}{*}{SMALL 150} & $C_0$ & 0/10 & 3081 & 166.1 & 2.50 & 84.1 \\
         & $C_A$ & 0/10 & 3086 & 162.5 & 2.49 & 82.8 \\
         & $C_{AR}$ & 0/10 & 3081 & 174.9 & 2.55 & 86.6 \\
        \addlinespace[2pt]
        \multirow{3}{*}{MID 175} & $C_0$ & 0/10 & 4790 & 90.3 & 2.13 & 67.0 \\
         & $C_A$ & 0/10 & 4789 & 89.5 & 2.13 & 66.4 \\
         & $C_{AR}$ & 0/10 & 4790 & 88.4 & 2.14 & 65.6 \\
        \addlinespace[2pt]
        \multirow{3}{*}{MID 200} & $C_0$ & 1/10 & 5292 & 91.6 & 2.24 & 65.7 \\
         & $C_A$ & 0/10 & 5291 & 90.7 & 2.22 & 65.1 \\
         & $C_{AR}$ & 0/10 & 5291 & 89.9 & 2.25 & 64.5 \\
        \addlinespace[2pt]
        \multirow{3}{*}{MID 225} & $C_0$ & 5/10 & 4924 & 107.4 & 2.34 & 77.1 \\
         & $C_A$ & 0/10 & 6011 & 96.5 & 2.35 & 69.8 \\
         & $C_{AR}$ & 0/10 & 6010 & 96.8 & 2.39 & 69.9 \\
        \addlinespace[2pt]
        \multirow{3}{*}{LARGE 275} & $C_0$ & 9/10 & 3667 & 117.0 & 2.41 & 80.7 \\
         & $C_A$ & 0/10 & 6772 & 104.5 & 2.45 & 65.6 \\
         & $C_{AR}$ & 0/10 & 6776 & 90.1 & 2.52 & 60.2 \\
        \addlinespace[2pt]
        \multirow{3}{*}{LARGE 300} & $C_0$ & 10/10 & -- & -- & -- & -- \\
         & $C_A$ & 1/10 & 7232 & 112.4 & 2.62 & 69.2 \\
         & $C_{AR}$ & 0/10 & 7263 & 93.5 & 2.64 & 61.4 \\
        \bottomrule
    \end{tabular}%
    }
\end{table}

\subsection{Full routing results}
\subsubsection{SMALL 100}
\begin{table}[!ht]
\centering
\scriptsize
\setlength{\tabcolsep}{2.1pt}
\renewcommand{\arraystretch}{1.03}
\caption{SMALL 100 under $C_0$. DL is throughput-collapse runs; DE is runs with at least one detector event. Means exclude DL runs.}
\label{tab:app_s100_off}
\resizebox{\linewidth}{!}{%
\begin{tabular}{lrrrrrrrrrrr}
\toprule
Method & DL & DE & Throughput & Cycle & P50 & P95 & Pickup & Delivery & TTI & Util. & Route ms \\
\midrule
D & 0/10 & 0/10 & 2393 & 123.6 & 115.2 & 217.8 & 45.6 & 73.8 & 2.00 & 79.7 & 0.34 \\
KD & 0/10 & 0/10 & 2392 & 140.4 & 127.5 & 258.8 & 53.7 & 77.4 & 1.98 & 87.5 & 54.77 \\
CD & 0/10 & 0/10 & 2393 & 120.4 & 113.2 & 209.3 & 43.7 & 73.2 & 1.98 & 78.1 & 2.31 \\
PFD & 0/10 & 0/10 & 2393 & 120.7 & 113.5 & 210.4 & 43.7 & 73.5 & 1.92 & 78.2 & 0.02 \\
EDR & 0/10 & 0/10 & 2393 & 117.6 & 111.2 & 201.1 & 42.2 & 72.2 & 1.95 & 76.4 & 0.43 \\
CBR & 0/10 & 0/10 & 2393 & 119.1 & 112.3 & 205.7 & 43.1 & 72.7 & 1.98 & 77.3 & 0.71 \\
QLBWR & 0/10 & 0/10 & 2393 & 124.4 & 115.7 & 220.0 & 46.1 & 74.0 & 2.00 & 80.2 & 0.46 \\
QECV & 0/10 & 0/10 & 2393 & 123.7 & 115.3 & 217.8 & 45.5 & 74.1 & 2.00 & 79.8 & 0.33 \\
BRQ & 0/10 & 0/10 & 2393 & 123.3 & 114.9 & 217.2 & 45.3 & 73.7 & 2.00 & 79.5 & 0.37 \\
NQ & 0/10 & 0/10 & 2393 & 121.7 & 113.9 & 213.1 & 44.3 & 73.6 & 2.00 & 78.8 & 0.66 \\
DQN & 0/10 & 0/10 & 2393 & 121.3 & 113.5 & 211.7 & 44.2 & 73.4 & 1.99 & 78.6 & 0.51 \\
GDQN & 0/10 & 0/10 & 2393 & 123.1 & 115.0 & 216.2 & 45.2 & 73.7 & 2.00 & 79.4 & 0.67 \\
MAPPO & 0/10 & 0/10 & 2393 & 123.3 & 115.1 & 216.9 & 45.3 & 73.8 & 2.00 & 79.5 & 3.71 \\
\bottomrule
\end{tabular}}
\end{table}
\FloatBarrier

\begin{table}[!ht]
\centering
\scriptsize
\setlength{\tabcolsep}{2.1pt}
\renewcommand{\arraystretch}{1.03}
\caption{SMALL 100 under $C_A$. DL is throughput-collapse runs; DE is runs with at least one detector event. Means exclude DL runs.}
\label{tab:app_s100_hold}
\resizebox{\linewidth}{!}{%
\begin{tabular}{lrrrrrrrrrrr}
\toprule
Method & DL & DE & Throughput & Cycle & P50 & P95 & Pickup & Delivery & TTI & Util. & Route ms \\
\midrule
D & 0/10 & 0/10 & 2393 & 120.5 & 112.5 & 211.7 & 43.6 & 73.2 & 1.99 & 78.0 & 0.36 \\
KD & 0/10 & 0/10 & 2392 & 135.7 & 124.1 & 247.3 & 51.2 & 76.7 & 1.97 & 85.4 & 55.39 \\
CD & 0/10 & 0/10 & 2394 & 118.7 & 111.7 & 205.7 & 42.7 & 72.7 & 1.97 & 77.1 & 2.39 \\
PFD & 0/10 & 0/10 & 2394 & 118.8 & 111.5 & 207.2 & 42.5 & 73.1 & 1.91 & 77.2 & 0.02 \\
EDR & 0/10 & 0/10 & 2394 & 115.7 & 109.6 & 197.4 & 41.0 & 71.7 & 1.94 & 75.3 & 0.44 \\
CBR & 0/10 & 0/10 & 2394 & 117.3 & 110.6 & 202.3 & 41.9 & 72.2 & 1.97 & 76.2 & 0.72 \\
QLBWR & 0/10 & 0/10 & 2393 & 121.4 & 113.5 & 213.1 & 44.3 & 73.3 & 1.99 & 78.5 & 0.49 \\
QECV & 0/10 & 0/10 & 2393 & 121.3 & 113.3 & 212.6 & 44.1 & 73.4 & 1.99 & 78.5 & 0.35 \\
BRQ & 0/10 & 0/10 & 2393 & 120.6 & 112.8 & 210.5 & 43.7 & 73.1 & 1.99 & 78.0 & 0.37 \\
NQ & 0/10 & 0/10 & 2393 & 119.6 & 112.2 & 208.5 & 43.0 & 72.9 & 1.98 & 77.4 & 0.69 \\
DQN & 0/10 & 0/10 & 2394 & 118.9 & 111.6 & 206.2 & 42.7 & 72.8 & 1.98 & 77.1 & 0.54 \\
GDQN & 0/10 & 0/10 & 2393 & 120.4 & 112.6 & 211.3 & 43.7 & 73.1 & 1.99 & 78.0 & 0.69 \\
MAPPO & 0/10 & 0/10 & 2393 & 120.7 & 112.7 & 211.4 & 43.9 & 73.1 & 1.99 & 78.1 & 4.01 \\
\bottomrule
\end{tabular}}
\end{table}
\FloatBarrier

\begin{table}[!ht]
\centering
\scriptsize
\setlength{\tabcolsep}{2.1pt}
\renewcommand{\arraystretch}{1.03}
\caption{SMALL 100 under $C_{AR}$. DL is throughput-collapse runs; DE is runs with at least one detector event. Means exclude DL runs.}
\label{tab:app_s100_rebalance}
\resizebox{\linewidth}{!}{%
\begin{tabular}{lrrrrrrrrrrr}
\toprule
Method & DL & DE & Throughput & Cycle & P50 & P95 & Pickup & Delivery & TTI & Util. & Route ms \\
\midrule
D & 0/10 & 0/10 & 2393 & 118.9 & 111.0 & 208.8 & 42.1 & 73.3 & 2.00 & 77.1 & 0.36 \\
KD & 0/10 & 0/10 & 2392 & 134.2 & 122.8 & 245.9 & 50.3 & 76.7 & 1.97 & 84.8 & 55.05 \\
CD & 0/10 & 0/10 & 2393 & 117.7 & 110.4 & 204.7 & 41.6 & 72.9 & 1.98 & 76.4 & 2.36 \\
PFD & 0/10 & 0/10 & 2394 & 117.2 & 109.7 & 205.1 & 40.9 & 73.2 & 1.92 & 76.2 & 0.02 \\
EDR & 0/10 & 0/10 & 2394 & 114.5 & 108.2 & 196.1 & 39.7 & 71.8 & 1.95 & 74.5 & 0.44 \\
CBR & 0/10 & 0/10 & 2394 & 115.7 & 108.9 & 200.5 & 40.4 & 72.4 & 1.98 & 75.3 & 0.71 \\
QLBWR & 0/10 & 0/10 & 2393 & 119.3 & 111.3 & 209.8 & 42.3 & 73.4 & 2.00 & 77.3 & 0.48 \\
QECV & 0/10 & 0/10 & 2393 & 119.9 & 111.6 & 211.1 & 42.7 & 73.6 & 2.00 & 77.7 & 0.35 \\
BRQ & 0/10 & 0/10 & 2393 & 119.0 & 110.9 & 209.3 & 42.1 & 73.3 & 2.00 & 77.1 & 0.37 \\
NQ & 0/10 & 0/10 & 2393 & 118.5 & 110.7 & 207.6 & 41.9 & 73.1 & 1.99 & 76.8 & 0.69 \\
DQN & 0/10 & 0/10 & 2393 & 117.9 & 110.3 & 206.0 & 41.6 & 73.0 & 1.99 & 76.5 & 0.55 \\
GDQN & 0/10 & 0/10 & 2393 & 118.6 & 110.7 & 207.9 & 41.9 & 73.3 & 2.00 & 76.9 & 0.68 \\
MAPPO & 0/10 & 0/10 & 2393 & 118.9 & 111.1 & 208.5 & 42.0 & 73.3 & 2.00 & 77.0 & 3.97 \\
\bottomrule
\end{tabular}}
\end{table}
\FloatBarrier

\subsubsection{SMALL 150}
\begin{table}[!ht]
\centering
\scriptsize
\setlength{\tabcolsep}{2.1pt}
\renewcommand{\arraystretch}{1.03}
\caption{SMALL 150 under $C_0$. DL is throughput-collapse runs; DE is runs with at least one detector event. Means exclude DL runs.}
\label{tab:app_s150_off}
\resizebox{\linewidth}{!}{%
\begin{tabular}{lrrrrrrrrrrr}
\toprule
Method & DL & DE & Throughput & Cycle & P50 & P95 & Pickup & Delivery & TTI & Util. & Route ms \\
\midrule
D & 0/10 & 0/10 & 3081 & 166.1 & 138.3 & 331.5 & 53.9 & 92.4 & 2.50 & 84.1 & 0.37 \\
KD & 0/10 & 0/10 & 3092 & 153.0 & 134.0 & 296.5 & 50.5 & 91.5 & 2.39 & 81.8 & 55.00 \\
CD & 0/10 & 1/10 & 3057 & 121.9 & 112.7 & 217.3 & 35.4 & 82.7 & 2.28 & 69.1 & 2.23 \\
PFD & 3/10 & 5/10 & 2924 & 120.2 & 111.2 & 210.6 & 34.3 & 80.5 & 2.19 & 69.2 & 0.01 \\
EDR & 2/10 & 3/10 & 2991 & 121.6 & 111.2 & 213.4 & 34.3 & 80.1 & 2.21 & 68.4 & 0.43 \\
CBR & 0/10 & 0/10 & 3099 & 121.0 & 112.8 & 216.8 & 35.6 & 82.9 & 2.30 & 68.4 & 0.69 \\
QLBWR & 0/10 & 0/10 & 3098 & 136.1 & 122.5 & 258.6 & 43.5 & 87.5 & 2.40 & 75.6 & 0.47 \\
QECV & 0/10 & 0/10 & 3088 & 160.9 & 135.9 & 322.4 & 52.4 & 91.7 & 2.49 & 82.9 & 0.36 \\
BRQ & 0/10 & 1/10 & 3032 & 171.5 & 140.8 & 346.3 & 55.9 & 92.6 & 2.52 & 86.0 & 0.37 \\
NQ & 0/10 & 0/10 & 3099 & 125.4 & 115.1 & 230.1 & 37.6 & 85.0 & 2.34 & 70.7 & 0.68 \\
DQN & 1/10 & 1/10 & 3096 & 132.2 & 120.2 & 248.4 & 41.6 & 86.6 & 2.38 & 73.9 & 0.51 \\
GDQN & 1/10 & 1/10 & 3096 & 139.3 & 125.0 & 268.5 & 45.1 & 88.1 & 2.41 & 76.8 & 0.66 \\
MAPPO & 0/10 & 2/10 & 2911 & 130.4 & 115.6 & 240.4 & 37.6 & 83.5 & 2.32 & 73.3 & 4.09 \\
\bottomrule
\end{tabular}}
\end{table}
\FloatBarrier

\begin{table}[!ht]
\centering
\scriptsize
\setlength{\tabcolsep}{2.1pt}
\renewcommand{\arraystretch}{1.03}
\caption{SMALL 150 under $C_A$. DL is throughput-collapse runs; DE is runs with at least one detector event. Means exclude DL runs.}
\label{tab:app_s150_hold}
\resizebox{\linewidth}{!}{%
\begin{tabular}{lrrrrrrrrrrr}
\toprule
Method & DL & DE & Throughput & Cycle & P50 & P95 & Pickup & Delivery & TTI & Util. & Route ms \\
\midrule
D & 0/10 & 0/10 & 3086 & 162.5 & 136.0 & 319.8 & 52.5 & 91.5 & 2.49 & 82.8 & 0.39 \\
KD & 0/10 & 0/10 & 3093 & 151.3 & 131.5 & 295.9 & 49.0 & 90.8 & 2.37 & 80.5 & 54.58 \\
CD & 0/10 & 0/10 & 3100 & 120.3 & 112.0 & 214.9 & 35.2 & 82.6 & 2.27 & 68.0 & 2.29 \\
PFD & 0/10 & 0/10 & 3100 & 117.7 & 110.2 & 207.0 & 34.1 & 81.1 & 2.18 & 66.4 & 0.02 \\
EDR & 0/10 & 0/10 & 3100 & 117.5 & 110.7 & 205.2 & 34.2 & 80.8 & 2.21 & 66.4 & 0.43 \\
CBR & 0/10 & 0/10 & 3100 & 119.8 & 111.8 & 214.1 & 35.0 & 82.3 & 2.28 & 67.6 & 0.71 \\
QLBWR & 0/10 & 0/10 & 3098 & 135.8 & 121.4 & 257.1 & 42.9 & 87.0 & 2.39 & 74.9 & 0.48 \\
QECV & 0/10 & 0/10 & 3091 & 154.3 & 131.9 & 304.3 & 50.2 & 90.3 & 2.46 & 80.9 & 0.37 \\
BRQ & 0/10 & 1/10 & 3061 & 170.2 & 137.6 & 341.1 & 53.9 & 91.9 & 2.50 & 84.2 & 0.37 \\
NQ & 0/10 & 0/10 & 3099 & 126.0 & 115.7 & 232.0 & 38.2 & 84.8 & 2.33 & 70.9 & 0.70 \\
DQN & 0/10 & 0/10 & 3097 & 128.1 & 116.9 & 238.0 & 39.4 & 85.4 & 2.36 & 72.0 & 0.54 \\
GDQN & 0/10 & 0/10 & 3094 & 134.2 & 120.9 & 254.0 & 42.4 & 87.1 & 2.40 & 74.7 & 0.68 \\
MAPPO & 0/10 & 0/10 & 3099 & 124.4 & 114.1 & 228.3 & 37.0 & 84.4 & 2.32 & 70.1 & 4.15 \\
\bottomrule
\end{tabular}}
\end{table}
\FloatBarrier

\begin{table}[!ht]
\centering
\scriptsize
\setlength{\tabcolsep}{2.1pt}
\renewcommand{\arraystretch}{1.03}
\caption{SMALL 150 under $C_{AR}$. DL is throughput-collapse runs; DE is runs with at least one detector event. Means exclude DL runs.}
\label{tab:app_s150_rebalance}
\resizebox{\linewidth}{!}{%
\begin{tabular}{lrrrrrrrrrrr}
\toprule
Method & DL & DE & Throughput & Cycle & P50 & P95 & Pickup & Delivery & TTI & Util. & Route ms \\
\midrule
D & 0/10 & 0/10 & 3081 & 174.9 & 142.9 & 353.1 & 56.6 & 94.2 & 2.55 & 86.6 & 0.39 \\
KD & 0/10 & 0/10 & 3091 & 148.6 & 130.3 & 291.1 & 48.1 & 91.6 & 2.41 & 80.5 & 53.99 \\
CD & 0/10 & 0/10 & 3099 & 118.8 & 109.6 & 216.4 & 32.9 & 83.3 & 2.30 & 67.1 & 2.27 \\
PFD & 0/10 & 0/10 & 3101 & 115.0 & 107.1 & 205.7 & 31.1 & 81.4 & 2.20 & 64.9 & 0.02 \\
EDR & 0/10 & 0/10 & 3100 & 117.0 & 108.4 & 210.1 & 32.3 & 81.8 & 2.24 & 65.8 & 0.44 \\
CBR & 0/10 & 0/10 & 3101 & 117.9 & 109.1 & 213.9 & 32.4 & 82.9 & 2.31 & 66.6 & 0.70 \\
QLBWR & 0/10 & 0/10 & 3093 & 141.4 & 124.8 & 278.1 & 45.1 & 89.5 & 2.45 & 77.6 & 0.49 \\
QECV & 0/10 & 1/10 & 3059 & 163.0 & 135.9 & 329.8 & 52.7 & 92.5 & 2.52 & 83.8 & 0.38 \\
BRQ & 0/10 & 2/10 & 2848 & 184.0 & 145.6 & 382.1 & 58.3 & 93.4 & 2.56 & 89.7 & 0.37 \\
NQ & 0/10 & 0/10 & 3099 & 122.3 & 111.5 & 227.9 & 34.4 & 85.4 & 2.36 & 69.1 & 0.70 \\
DQN & 0/10 & 0/10 & 3099 & 127.3 & 115.0 & 240.9 & 37.5 & 86.6 & 2.40 & 71.6 & 0.53 \\
GDQN & 1/10 & 3/10 & 2946 & 143.0 & 124.6 & 279.6 & 44.5 & 88.5 & 2.45 & 79.0 & 0.69 \\
MAPPO & 0/10 & 0/10 & 3099 & 123.3 & 112.4 & 230.4 & 35.1 & 85.4 & 2.36 & 69.5 & 4.25 \\
\bottomrule
\end{tabular}}
\end{table}
\FloatBarrier

\subsubsection{MID 175}
\begin{table}[!ht]
\centering
\scriptsize
\setlength{\tabcolsep}{2.1pt}
\renewcommand{\arraystretch}{1.03}
\caption{MID 175 under $C_0$. DL is throughput-collapse runs; DE is runs with at least one detector event. Means exclude DL runs.}
\label{tab:app_m175_off}
\resizebox{\linewidth}{!}{%
\begin{tabular}{lrrrrrrrrrrr}
\toprule
Method & DL & DE & Throughput & Cycle & P50 & P95 & Pickup & Delivery & TTI & Util. & Route ms \\
\midrule
D & 0/10 & 0/10 & 4790 & 90.3 & 80.0 & 171.2 & 35.0 & 52.8 & 2.13 & 67.0 & 0.23 \\
KD & 0/10 & 0/10 & 4788 & 96.0 & 85.8 & 181.3 & 38.4 & 55.0 & 2.12 & 71.3 & 8.32 \\
CD & 0/10 & 0/10 & 4789 & 91.0 & 80.6 & 171.7 & 35.4 & 53.1 & 2.09 & 67.5 & 0.91 \\
PFD & 0/10 & 0/10 & 4789 & 91.4 & 80.9 & 173.1 & 35.6 & 53.3 & 2.10 & 67.8 & 0.02 \\
EDR & 1/10 & 1/10 & 4792 & 89.3 & 80.1 & 164.7 & 34.8 & 52.0 & 2.08 & 66.3 & 0.24 \\
CBR & 0/10 & 0/10 & 4788 & 96.7 & 87.2 & 180.3 & 39.0 & 55.2 & 2.09 & 71.9 & 0.37 \\
QLBWR & 0/10 & 0/10 & 4790 & 89.4 & 79.4 & 167.9 & 34.6 & 52.3 & 2.12 & 66.3 & 0.35 \\
QECV & 0/10 & 0/10 & 4789 & 89.3 & 79.5 & 167.4 & 34.6 & 52.1 & 2.12 & 66.3 & 0.22 \\
BRQ & 0/10 & 0/10 & 4788 & 94.0 & 82.9 & 180.3 & 36.9 & 54.6 & 2.12 & 69.8 & 0.12 \\
NQ & 0/10 & 0/10 & 4788 & 95.3 & 83.5 & 184.8 & 37.6 & 55.1 & 2.07 & 70.7 & 0.53 \\
DQN & 0/10 & 1/10 & 4571 & 107.7 & 82.6 & 255.6 & 35.3 & 52.7 & 2.09 & 70.6 & 0.38 \\
GDQN & 0/10 & 0/10 & 4789 & 92.3 & 81.4 & 176.1 & 36.0 & 53.8 & 2.08 & 68.6 & 0.55 \\
MAPPO & 0/10 & 0/10 & 4789 & 90.7 & 80.3 & 171.4 & 35.2 & 52.9 & 2.10 & 67.3 & 3.76 \\
\bottomrule
\end{tabular}}
\end{table}
\FloatBarrier

\begin{table}[!ht]
\centering
\scriptsize
\setlength{\tabcolsep}{2.1pt}
\renewcommand{\arraystretch}{1.03}
\caption{MID 175 under $C_A$. DL is throughput-collapse runs; DE is runs with at least one detector event. Means exclude DL runs.}
\label{tab:app_m175_hold}
\resizebox{\linewidth}{!}{%
\begin{tabular}{lrrrrrrrrrrr}
\toprule
Method & DL & DE & Throughput & Cycle & P50 & P95 & Pickup & Delivery & TTI & Util. & Route ms \\
\midrule
D & 0/10 & 0/10 & 4789 & 89.5 & 79.5 & 168.7 & 34.6 & 52.4 & 2.13 & 66.4 & 0.24 \\
KD & 0/10 & 0/10 & 4788 & 94.7 & 84.8 & 177.7 & 37.6 & 54.5 & 2.11 & 70.3 & 8.34 \\
CD & 0/10 & 0/10 & 4789 & 90.4 & 80.2 & 170.3 & 35.1 & 52.8 & 2.09 & 67.1 & 0.93 \\
PFD & 0/10 & 0/10 & 4790 & 90.7 & 80.4 & 171.2 & 35.2 & 52.9 & 2.09 & 67.3 & 0.02 \\
EDR & 0/10 & 0/10 & 4790 & 88.6 & 79.6 & 162.6 & 34.5 & 51.6 & 2.08 & 65.7 & 0.25 \\
CBR & 0/10 & 0/10 & 4789 & 96.0 & 86.6 & 178.5 & 38.6 & 54.8 & 2.08 & 71.3 & 0.38 \\
QLBWR & 0/10 & 0/10 & 4790 & 88.7 & 79.0 & 165.6 & 34.3 & 51.9 & 2.11 & 65.8 & 0.36 \\
QECV & 2/10 & 0/10 & 4789 & 88.5 & 78.8 & 165.0 & 34.3 & 51.7 & 2.11 & 65.6 & 0.24 \\
BRQ & 0/10 & 0/10 & 4789 & 93.2 & 82.2 & 177.8 & 36.4 & 54.2 & 2.12 & 69.2 & 0.12 \\
NQ & 0/10 & 0/10 & 4789 & 94.0 & 82.4 & 181.5 & 36.8 & 54.7 & 2.06 & 69.8 & 0.58 \\
DQN & 0/10 & 0/10 & 4789 & 91.3 & 80.6 & 173.3 & 35.3 & 53.4 & 2.08 & 67.7 & 0.41 \\
GDQN & 0/10 & 0/10 & 4789 & 91.6 & 80.8 & 174.0 & 35.6 & 53.4 & 2.07 & 68.0 & 0.58 \\
MAPPO & 0/10 & 0/10 & 4790 & 90.1 & 79.9 & 169.7 & 35.0 & 52.6 & 2.10 & 66.8 & 4.01 \\
\bottomrule
\end{tabular}}
\end{table}
\FloatBarrier

\begin{table}[!ht]
\centering
\scriptsize
\setlength{\tabcolsep}{2.1pt}
\renewcommand{\arraystretch}{1.03}
\caption{MID 175 under $C_{AR}$. DL is throughput-collapse runs; DE is runs with at least one detector event. Means exclude DL runs.}
\label{tab:app_m175_rebalance}
\resizebox{\linewidth}{!}{%
\begin{tabular}{lrrrrrrrrrrr}
\toprule
Method & DL & DE & Throughput & Cycle & P50 & P95 & Pickup & Delivery & TTI & Util. & Route ms \\
\midrule
D & 0/10 & 0/10 & 4790 & 88.4 & 78.1 & 167.5 & 33.4 & 52.5 & 2.14 & 65.6 & 0.24 \\
KD & 0/10 & 0/10 & 4789 & 93.4 & 83.3 & 176.5 & 36.3 & 54.5 & 2.12 & 69.3 & 8.11 \\
CD & 0/10 & 0/10 & 4790 & 89.2 & 78.7 & 168.6 & 33.8 & 52.8 & 2.11 & 66.1 & 0.92 \\
PFD & 0/10 & 0/10 & 4789 & 89.5 & 79.0 & 169.9 & 34.1 & 53.0 & 2.11 & 66.4 & 0.02 \\
EDR & 0/10 & 0/10 & 4790 & 87.2 & 78.1 & 160.4 & 33.2 & 51.5 & 2.10 & 64.6 & 0.24 \\
CBR & 0/10 & 0/10 & 4789 & 94.2 & 84.4 & 176.0 & 36.9 & 54.7 & 2.09 & 69.9 & 0.37 \\
QLBWR & 0/10 & 0/10 & 4790 & 87.7 & 77.7 & 164.7 & 33.2 & 52.0 & 2.13 & 65.0 & 0.36 \\
QECV & 0/10 & 0/10 & 4788 & 87.6 & 77.6 & 164.3 & 33.2 & 51.9 & 2.13 & 65.0 & 0.24 \\
BRQ & 0/10 & 0/10 & 4789 & 91.9 & 80.6 & 176.6 & 35.1 & 54.2 & 2.13 & 68.2 & 0.12 \\
NQ & 0/10 & 0/10 & 4789 & 92.7 & 80.7 & 180.1 & 35.4 & 54.7 & 2.07 & 68.8 & 0.58 \\
DQN & 0/10 & 0/10 & 4790 & 90.2 & 79.2 & 172.2 & 34.2 & 53.5 & 2.10 & 66.9 & 0.41 \\
GDQN & 0/10 & 0/10 & 4789 & 90.1 & 79.2 & 172.2 & 34.2 & 53.4 & 2.09 & 66.9 & 0.57 \\
MAPPO & 0/10 & 0/10 & 4789 & 89.0 & 78.6 & 168.5 & 33.8 & 52.7 & 2.12 & 66.0 & 4.01 \\
\bottomrule
\end{tabular}}
\end{table}
\FloatBarrier

\subsubsection{MID 200}
\begin{table}[!ht]
\centering
\scriptsize
\setlength{\tabcolsep}{2.1pt}
\renewcommand{\arraystretch}{1.03}
\caption{MID 200 under $C_0$. DL is throughput-collapse runs; DE is runs with at least one detector event. Means exclude DL runs.}
\label{tab:app_m200_off}
\resizebox{\linewidth}{!}{%
\begin{tabular}{lrrrrrrrrrrr}
\toprule
Method & DL & DE & Throughput & Cycle & P50 & P95 & Pickup & Delivery & TTI & Util. & Route ms \\
\midrule
D & 1/10 & 1/10 & 5292 & 91.6 & 80.6 & 175.7 & 34.2 & 54.9 & 2.24 & 65.7 & 0.23 \\
KD & 0/10 & 0/10 & 5290 & 96.3 & 85.4 & 184.3 & 36.8 & 57.0 & 2.22 & 69.2 & 8.26 \\
CD & 0/10 & 0/10 & 5290 & 91.8 & 80.8 & 175.5 & 34.3 & 55.0 & 2.18 & 65.9 & 0.93 \\
PFD & 0/10 & 0/10 & 5291 & 92.2 & 81.2 & 176.4 & 34.5 & 55.1 & 2.19 & 66.1 & 0.01 \\
EDR & 0/10 & 0/10 & 5291 & 89.9 & 80.2 & 167.0 & 33.8 & 53.6 & 2.17 & 64.5 & 0.24 \\
CBR & 0/10 & 0/10 & 5289 & 97.0 & 86.8 & 183.3 & 37.4 & 57.1 & 2.18 & 69.7 & 0.38 \\
QLBWR & 0/10 & 1/10 & 5139 & 93.2 & 80.4 & 175.6 & 33.7 & 53.9 & 2.21 & 66.3 & 0.35 \\
QECV & 0/10 & 3/10 & 4952 & 97.1 & 80.6 & 184.6 & 33.5 & 53.2 & 2.21 & 67.9 & 0.23 \\
BRQ & 0/10 & 1/10 & 5154 & 97.8 & 83.4 & 188.9 & 35.7 & 56.1 & 2.22 & 69.3 & 0.12 \\
NQ & 1/10 & 3/10 & 4918 & 105.1 & 82.2 & 215.3 & 34.3 & 54.3 & 2.18 & 69.6 & 0.53 \\
DQN & 1/10 & 3/10 & 5060 & 96.9 & 81.8 & 184.3 & 34.6 & 54.4 & 2.18 & 68.5 & 0.38 \\
GDQN & 2/10 & 5/10 & 4798 & 108.1 & 82.6 & 245.3 & 34.0 & 53.6 & 2.16 & 70.8 & 0.54 \\
MAPPO & 0/10 & 3/10 & 4949 & 101.3 & 82.2 & 195.3 & 34.4 & 54.1 & 2.19 & 69.4 & 4.53 \\
\bottomrule
\end{tabular}}
\end{table}
\FloatBarrier

\begin{table}[!ht]
\centering
\scriptsize
\setlength{\tabcolsep}{2.1pt}
\renewcommand{\arraystretch}{1.03}
\caption{MID 200 under $C_A$. DL is throughput-collapse runs; DE is runs with at least one detector event. Means exclude DL runs.}
\label{tab:app_m200_hold}
\resizebox{\linewidth}{!}{%
\begin{tabular}{lrrrrrrrrrrr}
\toprule
Method & DL & DE & Throughput & Cycle & P50 & P95 & Pickup & Delivery & TTI & Util. & Route ms \\
\midrule
D & 0/10 & 0/10 & 5291 & 90.7 & 80.0 & 173.2 & 33.8 & 54.4 & 2.22 & 65.1 & 0.24 \\
KD & 0/10 & 0/10 & 5290 & 95.3 & 84.7 & 181.3 & 36.3 & 56.5 & 2.21 & 68.4 & 8.28 \\
CD & 0/10 & 0/10 & 5290 & 91.2 & 80.4 & 173.6 & 34.1 & 54.6 & 2.17 & 65.4 & 0.95 \\
PFD & 0/10 & 0/10 & 5291 & 91.4 & 80.6 & 174.4 & 34.2 & 54.7 & 2.18 & 65.6 & 0.02 \\
EDR & 0/10 & 0/10 & 5291 & 89.4 & 79.9 & 165.6 & 33.6 & 53.3 & 2.16 & 64.1 & 0.26 \\
CBR & 0/10 & 0/10 & 5289 & 96.0 & 85.9 & 180.8 & 36.7 & 56.7 & 2.17 & 68.9 & 0.39 \\
QLBWR & 1/10 & 0/10 & 5290 & 90.0 & 79.7 & 170.1 & 33.6 & 53.8 & 2.21 & 64.5 & 0.40 \\
QECV & 0/10 & 0/10 & 5291 & 89.7 & 79.4 & 169.2 & 33.6 & 53.6 & 2.21 & 64.3 & 0.30 \\
BRQ & 0/10 & 0/10 & 5290 & 94.1 & 82.4 & 182.2 & 35.4 & 56.2 & 2.21 & 67.6 & 0.14 \\
NQ & 0/10 & 0/10 & 5290 & 91.9 & 80.7 & 176.4 & 34.4 & 55.0 & 2.18 & 65.9 & 0.72 \\
DQN & 0/10 & 0/10 & 5290 & 91.8 & 80.9 & 175.5 & 34.5 & 54.8 & 2.19 & 65.8 & 0.53 \\
GDQN & 0/10 & 0/10 & 5290 & 91.8 & 80.6 & 176.0 & 34.3 & 55.0 & 2.18 & 65.9 & 0.71 \\
MAPPO & 0/10 & 0/10 & 5290 & 91.8 & 80.9 & 175.1 & 34.4 & 54.8 & 2.19 & 65.8 & 6.12 \\
\bottomrule
\end{tabular}}
\end{table}
\FloatBarrier

\begin{table}[!ht]
\centering
\scriptsize
\setlength{\tabcolsep}{2.1pt}
\renewcommand{\arraystretch}{1.03}
\caption{MID 200 under $C_{AR}$. DL is throughput-collapse runs; DE is runs with at least one detector event. Means exclude DL runs.}
\label{tab:app_m200_rebalance}
\resizebox{\linewidth}{!}{%
\begin{tabular}{lrrrrrrrrrrr}
\toprule
Method & DL & DE & Throughput & Cycle & P50 & P95 & Pickup & Delivery & TTI & Util. & Route ms \\
\midrule
D & 0/10 & 0/10 & 5291 & 89.9 & 78.8 & 172.7 & 32.8 & 54.5 & 2.25 & 64.5 & 0.24 \\
KD & 0/10 & 0/10 & 5290 & 94.3 & 83.4 & 180.5 & 35.2 & 56.6 & 2.23 & 67.7 & 8.03 \\
CD & 0/10 & 0/10 & 5291 & 90.3 & 79.4 & 172.9 & 33.1 & 54.7 & 2.20 & 64.8 & 0.92 \\
PFD & 0/10 & 0/10 & 5291 & 90.4 & 79.3 & 173.4 & 33.1 & 54.8 & 2.20 & 64.9 & 0.02 \\
EDR & 0/10 & 0/10 & 5292 & 88.4 & 78.9 & 163.9 & 32.6 & 53.3 & 2.18 & 63.4 & 0.24 \\
CBR & 0/10 & 0/10 & 5290 & 94.5 & 84.0 & 179.0 & 35.4 & 56.6 & 2.19 & 67.8 & 0.37 \\
QLBWR & 0/10 & 0/10 & 5292 & 89.3 & 78.8 & 170.0 & 32.8 & 54.0 & 2.23 & 64.0 & 0.42 \\
QECV & 0/10 & 0/10 & 5292 & 89.0 & 78.4 & 168.8 & 32.7 & 53.8 & 2.23 & 63.8 & 0.33 \\
BRQ & 0/10 & 0/10 & 5290 & 93.1 & 81.2 & 181.3 & 34.4 & 56.3 & 2.23 & 66.9 & 0.14 \\
NQ & 0/10 & 0/10 & 5291 & 91.0 & 79.6 & 175.7 & 33.3 & 55.2 & 2.20 & 65.3 & 0.72 \\
DQN & 0/10 & 0/10 & 5291 & 91.0 & 79.7 & 175.1 & 33.5 & 54.9 & 2.21 & 65.2 & 0.53 \\
GDQN & 0/10 & 0/10 & 5291 & 90.9 & 79.4 & 175.6 & 33.2 & 55.1 & 2.19 & 65.2 & 0.71 \\
MAPPO & 0/10 & 0/10 & 5291 & 90.8 & 79.7 & 174.3 & 33.3 & 54.9 & 2.21 & 65.1 & 6.19 \\
\bottomrule
\end{tabular}}
\end{table}
\FloatBarrier

\subsubsection{MID 225}
\begin{table}[!ht]
\centering
\scriptsize
\setlength{\tabcolsep}{2.1pt}
\renewcommand{\arraystretch}{1.03}
\caption{MID 225 under $C_0$. DL is throughput-collapse runs; DE is runs with at least one detector event. Means exclude DL runs.}
\label{tab:app_m225_off}
\resizebox{\linewidth}{!}{%
\begin{tabular}{lrrrrrrrrrrr}
\toprule
Method & DL & DE & Throughput & Cycle & P50 & P95 & Pickup & Delivery & TTI & Util. & Route ms \\
\midrule
D & 5/10 & 9/10 & 4924 & 107.4 & 85.8 & 202.0 & 36.1 & 56.0 & 2.34 & 77.1 & 0.23 \\
KD & 3/10 & 6/10 & 5601 & 112.7 & 96.5 & 220.6 & 43.8 & 59.8 & 2.33 & 80.4 & 8.63 \\
CD & 1/10 & 4/10 & 5431 & 111.4 & 86.1 & 248.3 & 35.4 & 55.3 & 2.27 & 74.1 & 0.87 \\
PFD & 4/10 & 8/10 & 5470 & 100.7 & 85.4 & 192.0 & 36.0 & 56.1 & 2.29 & 73.7 & 0.02 \\
EDR & 0/10 & 2/10 & 5925 & 93.9 & 83.5 & 175.9 & 35.1 & 55.7 & 2.27 & 68.4 & 0.25 \\
CBR & 2/10 & 6/10 & 4925 & 135.4 & 97.4 & 302.8 & 41.8 & 57.0 & 2.27 & 82.4 & 0.39 \\
QLBWR & 2/10 & 6/10 & 4938 & 122.5 & 86.3 & 273.3 & 35.0 & 54.3 & 2.31 & 76.2 & 0.42 \\
QECV & 1/10 & 6/10 & 5232 & 108.6 & 85.2 & 229.7 & 35.3 & 55.3 & 2.33 & 74.2 & 0.32 \\
BRQ & 6/10 & 9/10 & 4590 & 124.2 & 89.5 & 244.1 & 37.4 & 56.9 & 2.31 & 80.8 & 0.14 \\
NQ & 3/10 & 6/10 & 5379 & 110.0 & 86.8 & 235.6 & 36.2 & 56.0 & 2.28 & 75.4 & 0.67 \\
DQN & 4/10 & 7/10 & 5693 & 99.3 & 85.6 & 192.4 & 36.6 & 56.9 & 2.29 & 73.2 & 0.48 \\
GDQN & 2/10 & 8/10 & 4772 & 126.9 & 87.5 & 277.6 & 35.4 & 55.0 & 2.26 & 78.7 & 0.64 \\
MAPPO & 4/10 & 7/10 & 5344 & 116.8 & 87.2 & 257.7 & 35.9 & 55.6 & 2.28 & 75.3 & 4.91 \\
\bottomrule
\end{tabular}}
\end{table}
\FloatBarrier

\begin{table}[!ht]
\centering
\scriptsize
\setlength{\tabcolsep}{2.1pt}
\renewcommand{\arraystretch}{1.03}
\caption{MID 225 under $C_A$. DL is throughput-collapse runs; DE is runs with at least one detector event. Means exclude DL runs.}
\label{tab:app_m225_hold}
\resizebox{\linewidth}{!}{%
\begin{tabular}{lrrrrrrrrrrr}
\toprule
Method & DL & DE & Throughput & Cycle & P50 & P95 & Pickup & Delivery & TTI & Util. & Route ms \\
\midrule
D & 0/10 & 0/10 & 6011 & 96.5 & 84.5 & 188.0 & 36.4 & 57.3 & 2.35 & 69.8 & 0.27 \\
KD & 0/10 & 0/10 & 6006 & 106.9 & 93.9 & 209.4 & 42.7 & 60.2 & 2.33 & 76.6 & 9.67 \\
CD & 0/10 & 0/10 & 6010 & 95.5 & 84.2 & 184.1 & 36.0 & 57.0 & 2.28 & 69.3 & 1.13 \\
PFD & 0/10 & 0/10 & 6011 & 95.3 & 84.0 & 183.6 & 35.8 & 57.0 & 2.30 & 69.1 & 0.02 \\
EDR & 0/10 & 0/10 & 6011 & 92.7 & 83.0 & 173.4 & 34.8 & 55.4 & 2.26 & 67.2 & 0.34 \\
CBR & 0/10 & 0/10 & 6007 & 103.9 & 92.6 & 199.5 & 41.4 & 59.4 & 2.28 & 75.1 & 0.50 \\
QLBWR & 0/10 & 0/10 & 6011 & 94.1 & 83.1 & 180.6 & 35.3 & 56.3 & 2.33 & 68.3 & 0.39 \\
QECV & 0/10 & 0/10 & 6011 & 94.2 & 83.1 & 180.9 & 35.3 & 56.3 & 2.33 & 68.3 & 0.28 \\
BRQ & 0/10 & 0/10 & 6005 & 103.0 & 89.6 & 203.9 & 40.2 & 59.5 & 2.33 & 74.2 & 0.13 \\
NQ & 0/10 & 0/10 & 6010 & 96.6 & 84.6 & 187.4 & 36.4 & 57.6 & 2.29 & 70.0 & 0.60 \\
DQN & 0/10 & 0/10 & 6010 & 96.5 & 84.8 & 187.0 & 36.5 & 57.5 & 2.29 & 70.0 & 0.43 \\
GDQN & 0/10 & 0/10 & 6010 & 96.5 & 84.6 & 187.6 & 36.3 & 57.7 & 2.29 & 70.0 & 0.59 \\
MAPPO & 0/10 & 0/10 & 6011 & 96.4 & 84.7 & 187.0 & 36.3 & 57.5 & 2.30 & 69.9 & 4.23 \\
\bottomrule
\end{tabular}}
\end{table}
\FloatBarrier

\begin{table}[!ht]
\centering
\scriptsize
\setlength{\tabcolsep}{2.1pt}
\renewcommand{\arraystretch}{1.03}
\caption{MID 225 under $C_{AR}$. DL is throughput-collapse runs; DE is runs with at least one detector event. Means exclude DL runs.}
\label{tab:app_m225_rebalance}
\resizebox{\linewidth}{!}{%
\begin{tabular}{lrrrrrrrrrrr}
\toprule
Method & DL & DE & Throughput & Cycle & P50 & P95 & Pickup & Delivery & TTI & Util. & Route ms \\
\midrule
D & 0/10 & 0/10 & 6010 & 96.8 & 84.0 & 190.7 & 36.0 & 57.8 & 2.39 & 69.9 & 0.28 \\
KD & 0/10 & 0/10 & 6004 & 106.5 & 93.1 & 209.6 & 41.9 & 60.3 & 2.35 & 76.1 & 9.67 \\
CD & 0/10 & 0/10 & 6011 & 94.3 & 82.8 & 182.3 & 34.7 & 57.1 & 2.31 & 68.4 & 1.11 \\
PFD & 0/10 & 0/10 & 6011 & 94.7 & 83.1 & 183.2 & 34.9 & 57.2 & 2.32 & 68.6 & 0.02 \\
EDR & 0/10 & 0/10 & 6011 & 91.9 & 81.9 & 172.6 & 33.9 & 55.5 & 2.29 & 66.6 & 0.33 \\
CBR & 0/10 & 0/10 & 6006 & 102.3 & 90.8 & 197.3 & 39.8 & 59.3 & 2.30 & 73.9 & 0.50 \\
QLBWR & 1/10 & 0/10 & 6011 & 93.9 & 82.5 & 181.5 & 34.6 & 56.7 & 2.36 & 68.1 & 0.37 \\
QECV & 0/10 & 0/10 & 6011 & 93.4 & 82.1 & 180.2 & 34.3 & 56.5 & 2.35 & 67.7 & 0.25 \\
BRQ & 0/10 & 0/10 & 6004 & 100.5 & 87.2 & 199.1 & 38.1 & 59.4 & 2.36 & 72.6 & 0.13 \\
NQ & 0/10 & 0/10 & 6010 & 95.4 & 83.2 & 186.5 & 35.2 & 57.7 & 2.31 & 69.2 & 0.58 \\
DQN & 0/10 & 0/10 & 6011 & 95.5 & 83.5 & 185.9 & 35.4 & 57.6 & 2.31 & 69.3 & 0.42 \\
GDQN & 0/10 & 0/10 & 6010 & 95.3 & 83.1 & 186.4 & 35.0 & 57.8 & 2.31 & 69.1 & 0.58 \\
MAPPO & 0/10 & 0/10 & 6010 & 95.4 & 83.4 & 186.4 & 35.3 & 57.6 & 2.32 & 69.2 & 4.28 \\
\bottomrule
\end{tabular}}
\end{table}
\FloatBarrier

\subsubsection{LARGE 275}
\begin{table}[!ht]
\centering
\scriptsize
\setlength{\tabcolsep}{2.1pt}
\renewcommand{\arraystretch}{1.03}
\caption{LARGE 275 under $C_0$. DL is throughput-collapse runs; DE is runs with at least one detector event. Means exclude DL runs.}
\label{tab:app_l275_off}
\resizebox{\linewidth}{!}{%
\begin{tabular}{lrrrrrrrrrrr}
\toprule
Method & DL & DE & Throughput & Cycle & P50 & P95 & Pickup & Delivery & TTI & Util. & Route ms \\
\midrule
D & 9/10 & 6/10 & 3667 & 117.0 & 83.1 & 191.3 & 33.5 & 55.8 & 2.41 & 80.7 & 0.32 \\
KD & 8/10 & 4/10 & 3627 & 137.3 & 90.1 & 217.6 & 36.3 & 58.0 & 2.40 & 83.4 & 11.36 \\
CD & 7/10 & 6/10 & 4836 & 116.0 & 84.7 & 198.3 & 34.7 & 56.2 & 2.35 & 74.8 & 1.28 \\
PFD & 6/10 & 7/10 & 4515 & 122.3 & 85.8 & 215.1 & 34.5 & 54.1 & 2.32 & 78.2 & 0.02 \\
EDR & 3/10 & 3/10 & 5878 & 104.8 & 83.9 & 187.6 & 34.6 & 55.0 & 2.32 & 67.8 & 0.38 \\
CBR & 9/10 & 8/10 & 3907 & 150.1 & 93.8 & 234.8 & 39.2 & 58.8 & 2.38 & 83.9 & 0.54 \\
QLBWR & 7/10 & 8/10 & 4845 & 117.3 & 83.5 & 192.9 & 34.0 & 55.3 & 2.40 & 74.4 & 0.36 \\
QECV & 9/10 & 8/10 & 3626 & 124.0 & 85.9 & 200.3 & 34.7 & 55.4 & 2.39 & 81.8 & 0.31 \\
BRQ & 10/10 & 5/10 & -- & -- & -- & -- & -- & -- & -- & -- & -- \\
NQ & 8/10 & 7/10 & 3490 & 162.9 & 87.1 & 334.3 & 33.0 & 52.2 & 2.33 & 83.3 & 0.64 \\
DQN & 6/10 & 6/10 & 3763 & 136.7 & 85.7 & 233.2 & 34.1 & 54.8 & 2.38 & 81.6 & 0.46 \\
GDQN & 6/10 & 9/10 & 4618 & 125.9 & 85.9 & 225.5 & 34.4 & 55.0 & 2.34 & 77.7 & 0.63 \\
MAPPO & 10/10 & 5/10 & -- & -- & -- & -- & -- & -- & -- & -- & -- \\
\bottomrule
\end{tabular}}
\end{table}
\FloatBarrier

\begin{table}[!ht]
\centering
\scriptsize
\setlength{\tabcolsep}{2.1pt}
\renewcommand{\arraystretch}{1.03}
\caption{LARGE 275 under $C_A$. DL is throughput-collapse runs; DE is runs with at least one detector event. Means exclude DL runs.}
\label{tab:app_l275_hold}
\resizebox{\linewidth}{!}{%
\begin{tabular}{lrrrrrrrrrrr}
\toprule
Method & DL & DE & Throughput & Cycle & P50 & P95 & Pickup & Delivery & TTI & Util. & Route ms \\
\midrule
D & 0/10 & 0/10 & 6772 & 104.5 & 86.1 & 206.0 & 37.5 & 58.1 & 2.45 & 65.6 & 0.33 \\
KD & 0/10 & 0/10 & 6766 & 107.6 & 90.5 & 215.3 & 39.3 & 60.5 & 2.43 & 68.5 & 12.15 \\
CD & 0/10 & 0/10 & 6774 & 94.4 & 83.1 & 182.0 & 34.9 & 57.0 & 2.33 & 63.1 & 1.18 \\
PFD & 0/10 & 0/10 & 6775 & 94.3 & 83.1 & 181.4 & 34.9 & 56.8 & 2.34 & 63.0 & 0.02 \\
EDR & 0/10 & 0/10 & 6776 & 92.2 & 82.4 & 172.9 & 34.3 & 55.4 & 2.31 & 61.6 & 0.31 \\
CBR & 0/10 & 0/10 & 6773 & 103.4 & 90.8 & 201.8 & 39.3 & 61.1 & 2.37 & 69.0 & 0.45 \\
QLBWR & 1/10 & 1/10 & 6649 & 94.0 & 82.7 & 181.2 & 34.9 & 56.2 & 2.38 & 63.6 & 0.38 \\
QECV & 0/10 & 0/10 & 6775 & 92.6 & 81.9 & 176.9 & 34.2 & 55.8 & 2.37 & 61.9 & 0.30 \\
BRQ & 0/10 & 0/10 & 6774 & 103.9 & 88.7 & 208.3 & 38.9 & 60.1 & 2.43 & 67.9 & 0.13 \\
NQ & 0/10 & 0/10 & 6775 & 93.5 & 82.4 & 180.4 & 34.2 & 56.8 & 2.38 & 62.5 & 0.70 \\
DQN & 0/10 & 0/10 & 6775 & 94.5 & 82.9 & 184.0 & 34.7 & 57.3 & 2.39 & 63.2 & 0.48 \\
GDQN & 0/10 & 0/10 & 6776 & 94.8 & 83.1 & 184.6 & 34.9 & 57.4 & 2.35 & 63.4 & 0.65 \\
MAPPO & 0/10 & 0/10 & 6776 & 93.7 & 82.7 & 180.7 & 34.6 & 56.6 & 2.39 & 62.7 & 5.32 \\
\bottomrule
\end{tabular}}
\end{table}
\FloatBarrier

\begin{table}[!ht]
\centering
\scriptsize
\setlength{\tabcolsep}{2.1pt}
\renewcommand{\arraystretch}{1.03}
\caption{LARGE 275 under $C_{AR}$. DL is throughput-collapse runs; DE is runs with at least one detector event. Means exclude DL runs.}
\label{tab:app_l275_rebalance}
\resizebox{\linewidth}{!}{%
\begin{tabular}{lrrrrrrrrrrr}
\toprule
Method & DL & DE & Throughput & Cycle & P50 & P95 & Pickup & Delivery & TTI & Util. & Route ms \\
\midrule
D & 0/10 & 0/10 & 6776 & 90.1 & 78.3 & 177.2 & 29.7 & 57.9 & 2.52 & 60.2 & 0.29 \\
KD & 0/10 & 0/10 & 6775 & 94.2 & 82.3 & 185.0 & 31.6 & 60.1 & 2.49 & 63.0 & 10.32 \\
CD & 0/10 & 0/10 & 6776 & 90.6 & 78.7 & 177.3 & 30.0 & 58.0 & 2.44 & 60.5 & 1.10 \\
PFD & 0/10 & 0/10 & 6777 & 90.3 & 78.6 & 176.2 & 30.0 & 57.8 & 2.46 & 60.3 & 0.02 \\
EDR & 0/10 & 0/10 & 6776 & 88.1 & 78.0 & 166.8 & 29.5 & 56.0 & 2.41 & 58.8 & 0.29 \\
CBR & 0/10 & 0/10 & 6774 & 97.3 & 84.7 & 192.1 & 33.2 & 61.5 & 2.45 & 65.1 & 0.44 \\
QLBWR & 0/10 & 0/10 & 6776 & 89.5 & 78.1 & 174.4 & 29.7 & 57.3 & 2.49 & 59.8 & 0.36 \\
QECV & 0/10 & 0/10 & 6776 & 89.0 & 77.8 & 172.6 & 29.5 & 56.9 & 2.49 & 59.4 & 0.28 \\
BRQ & 0/10 & 0/10 & 6775 & 93.4 & 80.5 & 185.9 & 31.1 & 59.8 & 2.50 & 62.4 & 0.12 \\
NQ & 0/10 & 0/10 & 6776 & 90.1 & 78.4 & 176.6 & 29.8 & 57.8 & 2.49 & 60.2 & 0.57 \\
DQN & 0/10 & 0/10 & 6776 & 90.9 & 78.7 & 179.8 & 30.1 & 58.3 & 2.50 & 60.8 & 0.38 \\
GDQN & 0/10 & 0/10 & 6776 & 91.1 & 78.9 & 180.1 & 30.2 & 58.4 & 2.46 & 60.9 & 0.53 \\
MAPPO & 0/10 & 0/10 & 6776 & 90.0 & 78.5 & 176.0 & 29.8 & 57.7 & 2.51 & 60.1 & 3.62 \\
\bottomrule
\end{tabular}}
\end{table}
\FloatBarrier

\subsubsection{LARGE 300}
\begin{table}[!ht]
\centering
\scriptsize
\setlength{\tabcolsep}{2.1pt}
\renewcommand{\arraystretch}{1.03}
\caption{LARGE 300 under $C_0$. DL is throughput-collapse runs; DE is runs with at least one detector event. Means exclude DL runs.}
\label{tab:app_l300_off}
\resizebox{\linewidth}{!}{%
\begin{tabular}{lrrrrrrrrrrr}
\toprule
Method & DL & DE & Throughput & Cycle & P50 & P95 & Pickup & Delivery & TTI & Util. & Route ms \\
\midrule
D & 10/10 & 9/10 & -- & -- & -- & -- & -- & -- & -- & -- & -- \\
KD & 9/10 & 10/10 & 3663 & 163.5 & 91.2 & 258.4 & 35.3 & 57.6 & 2.47 & 84.6 & 10.20 \\
CD & 9/10 & 5/10 & 4752 & 123.8 & 88.0 & 216.9 & 34.2 & 56.8 & 2.40 & 78.3 & 1.08 \\
PFD & 9/10 & 6/10 & 7280 & 97.7 & 85.7 & 190.6 & 35.8 & 59.4 & 2.45 & 64.4 & 0.02 \\
EDR & 6/10 & 7/10 & 6588 & 100.5 & 84.7 & 185.0 & 34.7 & 57.1 & 2.40 & 66.3 & 0.29 \\
CBR & 10/10 & 6/10 & -- & -- & -- & -- & -- & -- & -- & -- & -- \\
QLBWR & 9/10 & 9/10 & 3643 & 159.8 & 86.7 & 227.9 & 34.0 & 54.7 & 2.45 & 82.9 & 0.32 \\
QECV & 7/10 & 6/10 & 4625 & 118.0 & 85.1 & 200.5 & 34.3 & 56.8 & 2.48 & 77.4 & 0.22 \\
BRQ & 9/10 & 6/10 & 3635 & 148.0 & 88.2 & 241.6 & 34.6 & 56.9 & 2.48 & 83.8 & 0.11 \\
NQ & 10/10 & 8/10 & -- & -- & -- & -- & -- & -- & -- & -- & -- \\
DQN & 9/10 & 6/10 & 3635 & 132.2 & 86.9 & 217.7 & 35.2 & 56.8 & 2.41 & 83.6 & 0.35 \\
GDQN & 10/10 & 7/10 & -- & -- & -- & -- & -- & -- & -- & -- & -- \\
MAPPO & 10/10 & 8/10 & -- & -- & -- & -- & -- & -- & -- & -- & -- \\
\bottomrule
\end{tabular}}
\end{table}
\FloatBarrier

\begin{table}[!ht]
\centering
\scriptsize
\setlength{\tabcolsep}{2.1pt}
\renewcommand{\arraystretch}{1.03}
\caption{LARGE 300 under $C_A$. DL is throughput-collapse runs; DE is runs with at least one detector event. Means exclude DL runs.}
\label{tab:app_l300_hold}
\resizebox{\linewidth}{!}{%
\begin{tabular}{lrrrrrrrrrrr}
\toprule
Method & DL & DE & Throughput & Cycle & P50 & P95 & Pickup & Delivery & TTI & Util. & Route ms \\
\midrule
D & 1/10 & 1/10 & 7232 & 112.4 & 90.6 & 241.8 & 41.0 & 61.8 & 2.62 & 69.2 & 0.30 \\
KD & 0/10 & 0/10 & 6983 & 161.2 & 111.8 & 369.3 & 55.2 & 69.8 & 2.81 & 83.5 & 12.09 \\
CD & 0/10 & 0/10 & 7265 & 97.1 & 85.1 & 189.3 & 35.5 & 59.0 & 2.42 & 63.9 & 1.11 \\
PFD & 0/10 & 0/10 & 7265 & 96.5 & 84.8 & 187.3 & 35.4 & 58.6 & 2.43 & 63.5 & 0.02 \\
EDR & 0/10 & 0/10 & 7266 & 94.4 & 84.2 & 179.0 & 34.7 & 57.2 & 2.39 & 62.1 & 0.32 \\
CBR & 1/10 & 1/10 & 7252 & 120.9 & 101.7 & 250.0 & 47.5 & 65.9 & 2.52 & 76.5 & 0.47 \\
QLBWR & 1/10 & 0/10 & 7122 & 96.1 & 84.2 & 186.7 & 34.9 & 58.1 & 2.48 & 63.8 & 0.33 \\
QECV & 0/10 & 0/10 & 7260 & 99.2 & 85.3 & 198.0 & 36.3 & 58.6 & 2.50 & 64.0 & 0.23 \\
BRQ & 0/10 & 1/10 & 6961 & 133.6 & 97.9 & 296.9 & 46.3 & 64.7 & 2.69 & 75.3 & 0.12 \\
NQ & 0/10 & 0/10 & 7264 & 100.0 & 85.8 & 201.6 & 36.2 & 61.2 & 2.47 & 65.8 & 0.56 \\
DQN & 0/10 & 0/10 & 7265 & 97.4 & 84.6 & 192.2 & 35.0 & 59.9 & 2.43 & 64.1 & 0.38 \\
GDQN & 0/10 & 0/10 & 7265 & 96.7 & 84.7 & 188.9 & 35.3 & 58.9 & 2.46 & 63.6 & 0.54 \\
MAPPO & 2/10 & 1/10 & 7219 & 109.4 & 91.9 & 224.6 & 41.2 & 62.8 & 2.53 & 70.4 & 3.73 \\
\bottomrule
\end{tabular}}
\end{table}
\FloatBarrier

\begin{table}[!ht]
\centering
\scriptsize
\setlength{\tabcolsep}{2.1pt}
\renewcommand{\arraystretch}{1.03}
\caption{LARGE 300 under $C_{AR}$. DL is throughput-collapse runs; DE is runs with at least one detector event. Means exclude DL runs.}
\label{tab:app_l300_rebalance}
\resizebox{\linewidth}{!}{%
\begin{tabular}{lrrrrrrrrrrr}
\toprule
Method & DL & DE & Throughput & Cycle & P50 & P95 & Pickup & Delivery & TTI & Util. & Route ms \\
\midrule
D & 0/10 & 0/10 & 7263 & 93.5 & 80.4 & 187.4 & 30.4 & 60.6 & 2.64 & 61.4 & 0.30 \\
KD & 0/10 & 0/10 & 6982 & 108.2 & 88.9 & 228.0 & 36.2 & 64.0 & 2.66 & 68.2 & 10.72 \\
CD & 0/10 & 0/10 & 7267 & 92.9 & 80.5 & 183.9 & 30.3 & 60.1 & 2.54 & 61.1 & 1.13 \\
PFD & 0/10 & 0/10 & 7266 & 92.7 & 80.4 & 182.6 & 30.2 & 59.9 & 2.57 & 60.9 & 0.02 \\
EDR & 0/10 & 0/10 & 7267 & 90.2 & 79.6 & 172.7 & 29.7 & 58.0 & 2.50 & 59.3 & 0.29 \\
CBR & 0/10 & 1/10 & 7011 & 118.8 & 96.7 & 248.3 & 42.2 & 66.3 & 2.59 & 73.7 & 0.43 \\
QLBWR & 1/10 & 0/10 & 7265 & 98.1 & 83.3 & 201.0 & 33.2 & 60.7 & 2.64 & 63.4 & 0.33 \\
QECV & 0/10 & 0/10 & 7267 & 91.5 & 79.6 & 179.8 & 29.8 & 59.2 & 2.61 & 60.1 & 0.23 \\
BRQ & 0/10 & 0/10 & 7251 & 100.9 & 83.6 & 208.7 & 33.2 & 62.3 & 2.66 & 64.4 & 0.11 \\
NQ & 0/10 & 0/10 & 7266 & 95.4 & 81.0 & 194.8 & 30.7 & 62.2 & 2.58 & 62.8 & 0.56 \\
DQN & 0/10 & 0/10 & 7266 & 93.9 & 80.5 & 188.5 & 30.3 & 61.1 & 2.55 & 61.8 & 0.37 \\
GDQN & 0/10 & 0/10 & 7266 & 93.4 & 80.5 & 185.5 & 30.5 & 60.3 & 2.59 & 61.3 & 0.53 \\
MAPPO & 0/10 & 0/10 & 7081 & 98.3 & 83.5 & 200.5 & 32.5 & 62.8 & 2.62 & 65.4 & 3.37 \\
\bottomrule
\end{tabular}}
\end{table}
\FloatBarrier

\subsection{Transfer across Fleet Size and Topology}
\label{app:ood}

The main comparison evaluates each learned method using the checkpoint trained for the corresponding scenario. We assess transfer separately by freezing a checkpoint trained on a source scenario and evaluating it on an unseen target scenario without further adaptation. All transfer experiments use admission control ($C_A$), run for $20{,}000$ simulated seconds with seeds $0$--$9$, and are compared against the same method using the checkpoint trained for the target scenario. Two axes are covered. Cross-fleet transfer keeps the layout and changes fleet size and offered load, and covers all seven learned methods over six ordered pairs, for 420 runs. Cross-topology transfer changes the layout, and covers the four neural methods over six ordered pairs, for 240 runs. Table~\ref{tab:ood_transfer} reports the change in mean cycle time relative to the target scenario's own checkpoint.

\begin{table}[!ht]
    \centering
    \small
    \setlength{\tabcolsep}{4.5pt}
    \caption{Change in mean cycle time when a checkpoint trained on the source scenario is evaluated on the target scenario, in percent, relative to the checkpoint trained for the target scenario. Both sides average non-collapse runs. $^{\dagger d}$ marks $d$ throughput-collapse runs among the ten transfer runs of that cell.}
    \label{tab:ood_transfer}
    \begin{tabular}{lrrrrrrr}
\toprule
\multicolumn{8}{l}{\textit{(a) Cross-fleet transfer: same layout, different fleet size and load}}\\
\midrule
Transfer & QLBWR & QECV & BRQ & NQ & DQN & GDQN & MAPPO \\
        \midrule
        S100 $\rightarrow$ S150 & $+21.9^{\dagger 1}$ & $+3.2$ & $-1.2^{\dagger 1}$ & $+0.9$ & $-2.2$ & $+1.8$ & $+30.5$ \\
        S150 $\rightarrow$ S100 & $-0.8$ & $-0.6$ & $+0.0$ & $-0.6$ & $+0.6$ & $-0.3$ & $-0.6$ \\
        M175 $\rightarrow$ M225 & $+0.0$ & $-0.3^{\dagger 1}$ & $-1.8$ & $+24.5$ & $+0.3$ & $+1.1$ & $-1.2$ \\
        M225 $\rightarrow$ M175 & $+11.4$ & $+0.1$ & $+0.4$ & $-2.9$ & $-0.3$ & $-0.5$ & $+0.9$ \\
        L275 $\rightarrow$ L300 & $+5.2^{\dagger 2}$ & $-4.1$ & $+16.1$ & $-3.7$ & $+3.2$ & $+2.2$ & $-10.8$ \\
        L300 $\rightarrow$ L275 & $+1.1^{\dagger 1}$ & $-0.1$ & $+1.0$ & $+2.7$ & $+0.2$ & $-1.1$ & $+4.7$ \\
\bottomrule
\end{tabular}

\vspace{6pt}

\begin{tabular}{lrrrr}
\toprule
\multicolumn{5}{l}{\textit{(b) Cross-topology transfer: different layout}}\\
\midrule
Transfer & NQ & DQN & GDQN & MAPPO \\
\midrule
S150 $\rightarrow$ M200 & $+1.3$ & $+1.6$ & $+0.5$ & $+0.1$ \\
        S150 $\rightarrow$ L300 & $+0.1^{\dagger 1}$ & $+1.8$ & $+1.0$ & $-10.7$ \\
        M200 $\rightarrow$ S150 & $+0.9$ & $+5.2$ & $+0.1$ & $+38.5^{\dagger 1}$ \\
        M200 $\rightarrow$ L300 & $-2.4$ & $-0.0$ & $+0.0$ & $-10.3$ \\
        L300 $\rightarrow$ S150 & $-2.6$ & $-1.2$ & $-2.3$ & $+20.2^{\dagger 1}$ \\
        L300 $\rightarrow$ M200 & $+2.0$ & $+1.6$ & $-0.6$ & $+1.3$ \\
\bottomrule
\end{tabular}
\end{table}

\paragraph{Transfer does not cost liveness.}
Six of the 420 cross-fleet transfer runs end in throughput collapse, which is exactly the number recorded by the corresponding locally trained checkpoints, and three of the 240 cross-topology runs collapse. Served throughput is likewise unchanged, with a median difference of $0.0\%$ on both axes and a worst case of $-4.8\%$ across fleets and $-10.7\%$ across layouts. Cycle time moves little in most cells: the median change is $+0.2\%$ across fleets and $+0.3\%$ across layouts, and 35 of 42 and 19 of 24 cells stay within $\pm5\%$. A checkpoint taken from another scenario is therefore usable, and the risk of transfer shows up as efficiency loss in specific cells rather than as loss of service.

\paragraph{Direction matters more than distance.}
Across fleets, the transfers that cost something are those into a denser scenario. Moving a checkpoint to a larger fleet gives a median change of $+0.9\%$ and the three largest regressions of panel (a): MAPPO $+30.5\%$ and QLBWR $+21.9\%$ from SMALL 100 to SMALL 150, and NQ $+24.5\%$ from MID 175 to MID 225. Moving to a smaller fleet on the same layout is close to free, with a median of $0.0\%$ and only one cell above $5\%$. This asymmetry is what the underlying decision problem suggests: a policy trained at low density has not met the congestion it will face at high density, while a policy trained at high density is conservative when it is moved to a sparser network.

\paragraph{Layout transfer separates the methods.}
Across layouts, GDQN is the most stable, with a median change of $+0.1\%$ and no cell above $+1.0\%$, consistent with a representation built from aggregated neighborhood traffic rather than from node identities. NQ and DQN, whose features include node indices, nevertheless stay within $+5.2\%$ in every cell. MAPPO carries both large regressions, $+38.5\%$ from MID 200 and $+20.2\%$ from LARGE 300, and both are transfers into SMALL 150; its two transfers into LARGE 300 instead improve on the locally trained checkpoint by about $10\%$. Transfers into MID 200 and LARGE 300 are otherwise uniformly small, so the sensitivity of layout transfer depends on the target rather than on the distance between source and target.

These results give the shipped checkpoints a second use beyond the main comparison: they are a starting point for studying transfer, and the matrix above provides the reference against which a transfer-oriented method can be measured.

\clearpage
\section{Benchmark Availability and Licensing}
\label{app:cards}

We publicly release the packaged \amhslab{} simulation platform,
all benchmark maps and their demand and region configurations,
implementations of the evaluated algorithms, and the experimental
configurations and scripts needed to reproduce the reported experiments.
The materials are available at \url{https://github.com/AMHSTrafficLab/AMHSTrafficLab}.
Industrial information incorporated into the benchmark has been anonymized.
Scenario construction is described in Appendix~\ref{app:environment},
and installation and experiment instructions are provided in
Appendix~\ref{app:reproduction}.

We also provide a project website at
\url{https://amhstrafficlab.github.io} to introduce the benchmark and
showcase the simulation environment. The website provides links to
the released materials and documentation.

The simulation platform and algorithm implementations will be distributed
under the MIT License, and the maps and scenario configurations under
the Creative Commons Attribution 4.0 International License (CC BY 4.0).

The compiled Python package and 49 policy checkpoints are available as separate downloads from \href{https://github.com/AMHSTrafficLab/AMHSTrafficLab/releases/tag/v0.1.2}{release v0.1.2}. The file \path{manifests/release.json} records the package version and checksums for both downloads.

\clearpage
\section{Installation, Platform Use, and Reproduction}
\label{app:reproduction}

\subsection{Installation}
\label{app:g_setup}

Use the repository and release v0.1.2 listed in Appendix~\ref{app:cards}. The public wheel targets Linux x86\_64 with CPython~3.11, glibc~$\geq 2.34$, and a libstdc++ providing \texttt{GLIBCXX\_3.4.30}. The graphical interface also requires a display and OpenGL.

Run the commands below from the repository root. Download the wheel into \path{wheelhouse/} and keep only the v0.1.2 wheel there. Create an environment and install the platform and the additional dependencies for the experiment matrices.
\begin{verbatim}
python3.11 -m venv .venv
. .venv/bin/activate
python -m pip install --only-binary=:all: \
  -c requirements-runtime.lock wheelhouse/amhslab-*.whl
python -m pip install --only-binary=:all: \
  -c requirements-runtime.lock -r requirements-reproduction.lock
python -m pip check
amhslab environment_check
\end{verbatim}
Keep the environment active and retain the wheel archive. The batch runner uses it to verify the installed package.

\subsection{Running the Platform}
\label{app:g_smoke}

The base configuration uses the SMALL~150 scenario. Validate the profile and run a short headless simulation.
\begin{verbatim}
amhslab config_validate --config experiments/base_config.json
amhslab headless --config experiments/base_config.json \
  --until 2 --out outputs/quickstart
\end{verbatim}
Check the reported simulation duration and the files in \path{outputs/quickstart}.

\paragraph{Graphical interface.}
\label{app:g_gui}
In a desktop session, the following commands open the simulator and the map editor, respectively. Close the first window before executing the second command.
\begin{verbatim}
amhslab gui --config experiments/base_config.json
amhslab map_editor --map experiments/maps/small_150.xlsx
\end{verbatim}
Save edited maps separately and update the corresponding profile paths. To test a custom routing strategy, register it and invoke \path{run_simulation} in the same Python process, as illustrated in Appendix~\ref{app:state_and_action}.

\subsection{Paper Scenarios and Batch Evaluation}
\label{app:g_matrix}

The main evaluation covers seven scenarios, three regional control settings, and seeds 0--9. Each formal run lasts 20,000 simulated seconds. The classical matrix contains 1,260 runs and the learned-policy matrix contains 1,470 runs.

\paragraph{Checkpoint loading.}
\label{app:g_learning}
Download \path{learning_checkpoint.tar.gz} from the same release into the repository root. Use a fresh target directory for the 49 checkpoints. Extract the archive, verify the files, and inspect the plan.
\begin{verbatim}
mkdir -p models/routing_final
tar -xzf learning_checkpoint.tar.gz -C models/routing_final \
  --strip-components=1
sha256sum -c manifests/checkpoints.sha256
python reproduce_all.py --mode plan
\end{verbatim}
The plan checks the inputs and enumerates the runs without starting a simulation. The following short test runs 13 selected cases for 20 simulated seconds each.
\begin{verbatim}
python reproduce_all.py --mode smoke \
  --wheel wheelhouse/amhslab-*.whl --workers 2
\end{verbatim}
To run all 2,730 cases, use the full evaluation command below. Adjust the worker count to the available resources. Add \texttt{--resume} to continue an interrupted batch with unchanged inputs.
\begin{verbatim}
python reproduce_all.py --mode full \
  --wheel wheelhouse/amhslab-*.whl --workers 2
\end{verbatim}

\subsection{Checking Generated Results}
\label{app:g_records}

The runner writes a separate \path{result.json} for each run. In the output directory, \path{runs.csv} records the raw metrics, \path{classification.csv} reports DL and DE with the throughput references, and \path{aggregate.csv} reports means and seed counts. Check execution status, simulation duration, seed coverage, and the effective configuration. Record the software versions, hardware, and worker count.

Follow Appendix~\ref{app:aggregation} when comparing new results with the paper. Compute DL and DE over all seeds and apply the collapse filter before averaging the remaining metrics. Release v0.1.2 was checked with short runs. Reproducing the reported tables requires a separate full evaluation and comparison.

\FloatBarrier

\clearpage
\section{Industrial Grounding, Modeling Choices, and Sensitivity Analysis}
\label{app:industrial_grounding}

This appendix explains the industrial basis of the layouts, transport demand,
vehicle-motion parameters, and regional-control configurations in
\amhslab, and reports sensitivity experiments on regional coverage and
water-level thresholds. The original facility maps and equipment information
are commercially sensitive, and the identities of the facilities and equipment
manufacturers cannot be disclosed. We describe the types of source information,
the modeling procedures, and the resulting experimental configurations.
Scenario representations are given in Appendix~\ref{app:environment}, vehicle
motion in Appendix~\ref{app:a_execution}, and admission rules in
Appendix~\ref{app:region_admission}.

\subsection{Layout Provenance and Structural Characteristics}
\label{app:h_layout}

The three layout families are constructed by anonymizing and abstracting
original facility maps available to us. The released scenarios remove
information that could identify specific companies or facilities while
retaining the network structure and service-location relationships needed
to study routing and traffic control. They use a corridor--bay organization
with two-, three-, and four-track intrabay configurations.
Appendix~\ref{app_c_topology} presents the layouts and their structural
statistics.

These structures have precedents in published AMHS designs.
\citet{yang1997spine} study a spine layout with bays arranged along a central
corridor. Figure~23 of \citet{hayashi2012transfer} describes an intrabay segment
with two parallel tracks in the same direction.
\citet{oh2018intrabay} study three-track intrabay patterns, while the second
AMHS design considered by \citet{tung2013optimization} uses four-track
intrabay configurations. These sources provide public precedents for the
structural choices used in our layouts.

Confidentiality restrictions on original layouts also occur in industrial
AMHS studies. For example, \citet{bensalem2017simulation} use real
work-in-process instances to construct a simulation model and explicitly
withhold the shop-floor configuration for confidentiality. We likewise
protect original facility information while providing anonymized benchmark
scenarios and configuration descriptions for reproduction.

\subsection{Industrial Basis and Construction of Transport Demand}
\label{app:h_demand}

Transport demand is constructed from process-route and transportation
information from real industrial settings. A From--To matrix specifies the
task arrival rate for each origin--destination bay pair. Following the
procedure in Appendix~\ref{app_c_workload}, we define process routes and their
mixture proportions, assign processing stages to the bays hosting the
corresponding processes, and aggregate transfers between successive stages.
The resulting matrix represents transfers between process areas, reentrant
flows, and local equipment--buffer transportation.

Constructing From--To demand from production processes is an established
practice in AMHS simulation. \citet{kong2007twostep} use a From--To matrix
generated from production-process simulation to represent hourly interbay
transport demand. \citet{batarseh2010interval} generate a matrix from production
volumes and product process routes in a virtual SEMATECH fab model.
The industrial case study of \citet{tung2013optimization} generates From--To
data from actual fab transportation patterns. These studies support the use
of production information and transportation patterns to construct AMHS
workloads.

\subsection{Vehicle Parameters and Equipment Basis}
\label{app:h_motion}

\paragraph{Equipment parameters.}
Our vehicle-motion parameters are set using actual equipment parameters
provided by commercial manufacturers. Published AMHS testbeds also use
manufacturer-provided specifications. For example, the OHT specifications
used by \citet{lee2022smat2022} include a straight-line speed of
$5.0\,\mathrm{m/s}$, a curve speed of $1.0\,\mathrm{m/s}$, an acceleration
of $2.0\,\mathrm{m/s^2}$, and a deceleration of $3.5\,\mathrm{m/s^2}$.
The parameters used in our experiments are given in
Appendix~\ref{app:a_execution}.

\paragraph{IDM car-following model.}
The IDM-based car-following scheme adopted in our simulator was provided by
an equipment manufacturer. It describes how vehicles adjust acceleration
according to the gap and relative speed to the preceding vehicle. The
manufacturer's identity cannot be disclosed for confidentiality. The model
is detailed in Appendix~\ref{app:a_execution}.

\subsection{Design of Control Regions and Water-Level Thresholds}
\label{app:h_regions}

The use of regional water-level admission control is motivated by industrial
operational experience, but the specific regions and thresholds used in this
benchmark are engineering configurations designed for our network topologies.
The design follows a nested control structure, progressing from local loops
to larger regions. We first limit occupancy within small directed loops to
prevent deadlocks within them, then impose additional thresholds on larger
regions in which a deadlock might occur on a larger loop or as a circular
waiting pattern between multiple loops or subregions at their thresholds.

\begin{figure}[htbp]
    \centering
    \includegraphics[width=0.75\linewidth]{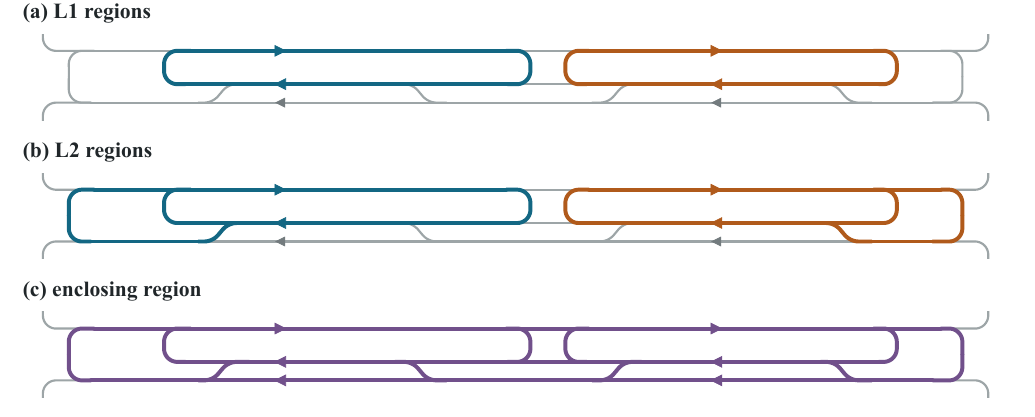}
    \caption{Region selection in bay B06 of LARGE~300. Colored rails belong to the indicated regions. Arrows show the direction of travel.}
    \label{fig:h_region_b06}
\end{figure}

In the map LARGE~300, within a bay, an L1 region follows one small directed loop, while an L2 region covers multiple nearby cycles. Each of its two L2 regions extends one L1 loop to include a second cycle. There might be larger-layered L3, L4, or L5 regions in a bay, depending on its complexity. The enclosing region of a bay covers the entire bay. Figure~\ref{fig:h_region_b06} examples how these controls fit together in a three-track bay. In any of the three interbay backbones (B01--B03), the area configuration follows a similar layered pattern.

\subsubsection{Sensitivity to Regional Configurations and Thresholds}
\label{app:h_region_sensitivity}

We implement a small-scale sensitivity analysis to the original regional configuration using ten alternatives in LARGE~300 under admission control alone (CA, the \texttt{hold} configuration), testing routing algorithms D, EDR, and QLBWR. Each condition uses ten matched random seeds and runs for $20{,}000\,\mathrm{s}$, yielding 330 runs with the same fleet size, demand, and simulation settings.

Starting from the 224-region reference configuration, we decrease or
increase both thresholds by one vehicle for L1 regions alone (L1$-$/L1$+$) or for L1 and L2 regions together (L12$-$/L12$+$). OUT$-$/OUT$+$ applies a two-vehicle shift to the outermost region of each two- or three-track bay and to both outer tiers (L4 and L5) of each four-track bay. S$-$/S$+$ shifts both thresholds in the interbay backbone (B01--B03) by $10\%$ of each region's original admission threshold. LEAVES retains the 74 intrabay regions that contain no smaller configured region and all 53 backbone regions (127 regions in total). UPTO50 removes regions whose original admission threshold exceeds 50 vehicles, leaving 206 regions.

\begin{table}[htbp]
    \centering
    \small
    \setlength{\tabcolsep}{7pt}
    \renewcommand{\arraystretch}{1.08}
    \caption{Throughput sensitivity to regional configurations and thresholds
    in LARGE~300. Each entry gives mean throughput (tasks/h) over non-collapse
    runs. A superscript $^{\dagger d/10}$ denotes $d$ throughput-collapse
    runs. Unmarked entries average all ten runs.}
    \label{tab:h_region_throughput}
    \begin{tabular}{@{}lccc@{}}
        \toprule
        Configuration & D & EDR & QLBWR \\
        \midrule
        Reference & 7232.4$^{\dagger 1/10}$ & 7266.2 & 7122.0$^{\dagger 1/10}$ \\
        L1$-$     & 7119.6 & 7264.4 & 7260.9$^{\dagger 2/10}$ \\
        L1$+$     & 7159.2 & 7265.6 & 6944.1$^{\dagger 3/10}$ \\
        L12$-$    & 7218.0 & 7265.5 & 7261.9$^{\dagger 2/10}$ \\
        L12$+$    & 6949.6 & 7266.5 & 6896.3$^{\dagger 1/10}$ \\
        OUT$-$    & 7207.7 & 6986.8 & 7261.3$^{\dagger 3/10}$ \\
        OUT$+$    & 7191.7 & 7265.8 & 6778.0$^{\dagger 3/10}$ \\
        S$-$      & 7032.9$^{\dagger 1/10}$ & 7266.0 & 7080.5$^{\dagger 1/10}$ \\
        S$+$      & 6972.0 & 7265.9 & 7258.3 \\
        LEAVES    & 6244.4$^{\dagger 4/10}$ & 7265.5 & 6802.8$^{\dagger 3/10}$ \\
        UPTO50    & 6875.1$^{\dagger 2/10}$ & 7266.2 & 6804.3$^{\dagger 1/10}$ \\
        \bottomrule
    \end{tabular}
\end{table}

\begin{table}[htbp]
    \centering
    \small
    \setlength{\tabcolsep}{6pt}
    \renewcommand{\arraystretch}{1.08}
    \caption{Local-deadlock statistics in LARGE~300. We count a detected
    event when its recorded waiting cycle contains fewer than 50 distinct
    OHTs. For each method, we report the total number of events and the
    number of runs with at least one event out of ten.}
    \label{tab:h_region_local_deadlocks}
    \begin{tabular}{@{}lcccccc@{}}
        \toprule
        & \multicolumn{2}{c}{D} & \multicolumn{2}{c}{EDR}
        & \multicolumn{2}{c}{QLBWR} \\
        \cmidrule(lr){2-3}\cmidrule(lr){4-5}\cmidrule(l){6-7}
        Configuration & Events & Runs & Events & Runs & Events & Runs \\
        \midrule
        Reference & 0 & 0/10 & 0 & 0/10 & 0 & 0/10 \\
        L1$-$     & 0 & 0/10 & 0 & 0/10 & 0 & 0/10 \\
        L1$+$     & 0 & 0/10 & 0 & 0/10 & 0 & 0/10 \\
        L12$-$    & 0 & 0/10 & 0 & 0/10 & 0 & 0/10 \\
        L12$+$    & 0 & 0/10 & 0 & 0/10 & 1 & 1/10 \\
        OUT$-$    & 0 & 0/10 & 1 & 1/10 & 0 & 0/10 \\
        OUT$+$    & 0 & 0/10 & 0 & 0/10 & 0 & 0/10 \\
        S$-$      & 0 & 0/10 & 0 & 0/10 & 0 & 0/10 \\
        S$+$      & 0 & 0/10 & 0 & 0/10 & 0 & 0/10 \\
        LEAVES    & 7 & 6/10 & 0 & 0/10 & 6 & 6/10 \\
        UPTO50    & 0 & 0/10 & 0 & 0/10 & 0 & 0/10 \\
        \bottomrule
    \end{tabular}
\end{table}

Under the counting rule of Table~\ref{tab:h_region_local_deadlocks},
the reference configuration yields no local deadlock events with any of
the three routing methods. LEAVES yields seven events in six runs with D
and six events in six runs with QLBWR. Under LEAVES, four of ten runs
collapse with D and three of ten with QLBWR. Relative to the reference,
mean throughput over non-collapse runs falls by $13.7\%$ for D and
$4.5\%$ for QLBWR (Table~\ref{tab:h_region_throughput}). Across the
eight threshold perturbations, only two local events occur, with OUT$-$ and with L12$+$. EDR has no throughput collapse in any of the eleven
configurations, although its mean throughput falls from 7266.2 to
6986.8 tasks/h under OUT$-$. These results support retaining the larger
intrabay controls and evaluating threshold choices together with the
routing method.

\FloatBarrier

\end{document}